%% file: main.tex
\documentclass[10pt,twocolumn,letterpaper]{article}

\usepackage{authblk}

 \usepackage[pagenumbers]{cvpr} 

\input{preamble}

\definecolor{cvprblue}{rgb}{0.21,0.49,0.74}
\usepackage[pagebackref,breaklinks,colorlinks,allcolors=cvprblue]{hyperref}

\def\confName{CVPR}
\def\confYear{2027}

\title{Neural Posterior Inference by Bayesian-Informed Losses}

\author[1,2]{Adrian Schlosser} 
\author[1]{Maximilian Lewald}
\author[4,7]{Adrian P. Schirra}
\author[3,4,5]{Anton Nöbauer}
\author[3,5]{Marie E. Diesenberger}
\author[1]{Lion Niedermeier}
\author[3,4,5,6]{Torsten Ensslin}
\author[1,2]{Sebastian Dorn} 

\affil[1]{\small Technical University of Applied Sciences Augsburg, An der Hochschule 1, 86161 Augsburg, Germany}
\affil[2]{\small Technology Transfer Center (TTC) for Data Science Landsberg am Lech, An d. Schmiede 19, 86899 Landsberg am Lech, Germany}
\affil[3]{\small Max Planck Institute for Astrophysics, Karl-Schwarzschild-Str. 1,	85748 Garching, Germany}
\affil[4]{\small Deutsches Zentrum für Astrophysik, Postplatz 1, 02826 Görlitz, Germany}
\affil[5]{\small Ludwig-Maximilians-Universit\"at M\"unchen, Geschwister-Scholl-Platz 1, 80539 Munich, Germany}
\affil[6]{\small Excellence Cluster ORIGINS, Boltzmannstr. 2, 85748 Garching, Germany}
\affil[7]{\small TUD Dresden University of Technology, 01062 Dresden, Germany}
\affil[ ]{\texttt{adrian.schlosser1@tha.de}}

\begin{document}
\maketitle
\input{sec/0_abstract}  
\input{sec/1_introduction}  
\input{sec/2_related_works}
\input{sec/3_theory}
\input{sec/4_data}

\input{sec/5.1_WF_experiment}

\input{sec/5.2_MAP_experiment}
\input{sec/5.3_Uncertainty_experiment}

\input{sec/6_conclusion}

\input{sec/Acknowledgements}

\paragraph{LLM Usage Statement.} We used ChatGPT (OpenAI) to assist with grammatical and stylistic improvements of the manuscript, including clarity, conciseness, and readability. Additionally, LLMs were used as coding assistants and to support literature searches and the identification of related work. Their use was primarily assistive rather than generative. All scientific contributions, experimental results, and final content were developed, reviewed, and validated by the authors.

{
	\small
	\bibliographystyle{ieeenat_fullname}
	\bibliography{main}
}

\input{sec/supplementary_A}
\input{sec/supplementary_B}
\input{sec/supplementary_C}

\input{sec/supplementary_D}

\end{document}

%% file: preamble.tex
\usepackage{bbm}
\usepackage{amsthm}



%% file: sec/0_abstract.tex
\begin{abstract}
Bayesian inverse problems provide principled image reconstruction together with posterior uncertainty estimates, but accurate inference often requires computationally expensive iterative solvers. We introduce a deterministic deep-learning framework that uses Bayesian-Informed losses during training and does not require precomputed reconstruction targets (ground truth). In the linear-Gaussian setting, our models learn both the Wiener posterior mean and posterior covariance vector actions.
We further extend this principle beyond linear-Gaussian inference to MAP estimation for generic nonlinear inverse problems. Experiments on masking, convolutional responses, and log-normal signals show close agreement with conventional state-of-the-art reference solutions, achieving reconstruction peak signal-to-noise ratios (PSNRs) of approximately \(60\,\mathrm{dB}\), strong Fourier-domain agreement, and over \(95\%\) agreement for covariance-vector products. At \(1024\times1024\) resolution, the learned inference operators provide speed-ups of up to \(1000\) compared with iterative reference inference. These results demonstrate that objective-driven neural networks can provide fast approximations of both Bayesian reconstruction and uncertainty while retaining the structure of the underlying inference problem.
\end{abstract}

%% file: sec/1_introduction.tex
\section{Introduction}
\label{sec:intro}

Reconstructing images from noisy, incomplete, or degraded measurements is a fundamental challenge in computational and scientific imaging~\cite{Ongie_2020,Arridge_2019}.
In medical imaging, computational microscopy, and astronomical imaging, inaccurate reconstructions can obscure clinically or scientifically relevant structures and lead to misleading interpretations.
Reliable methods must therefore not only reconstruct images accurately but also quantify where they remain uncertain and how these uncertainties are spatially correlated~\cite{nehme_2023}.
We model these tasks as inverse problems of the form
\begin{equation}
	d = R(s) + n.
	\label{eq:general-inverse-problem}
\end{equation}
Here, $s$ denotes the unknown image or signal, $d$ the measurements, $n$ the measurement noise, and $R$ the known (non-)linear forward measurement response, which may represent masking, convolutional blur, or spatial sampling. Depending on the forward operator and noise, the inverse problem encompasses imaging tasks such as inpainting, deconvolution, and denoising.
Such inverse problems are often ill-posed, as the underlying signal may not be uniquely or stably recoverable from the measurements.
Bayesian inference incorporates prior knowledge and characterises reconstruction uncertainty through the posterior distribution~\cite{stuart_2010}, whose estimation can require computationally expensive iterative inference, motivating fast and scalable alternatives. 
Deep learning can provide fast image reconstructions, but learned methods often rely on expensive training targets, are sensitive to changes in measurement conditions, or provide limited uncertainty information~\cite{Ongie_2020,Antun_2020}. While existing approaches address some of these challenges, efficiently approximating both Bayesian reconstructions and posterior covariance actions across varying forward operators remains an important challenge.

 We propose a deterministic Bayesian inference framework that accelerates image reconstructions and posterior covariance-vector products.
 Crucially, the networks are trained directly on Bayesian objectives, without precomputed reference solutions, that is, without ground truth data.

\textbf{Our contributions.}
\begin{itemize}[leftmargin=*, nosep]	
	\item We efficiently learn Wiener posterior means and
	covariance-vector products across varying imaging problems,
	including deblurring and inpainting, capturing spatially
	correlated reconstruction uncertainties. Our lightweight
	linear models additionally enable amortised inference
	across varying masks.
	\item We extend our framework beyond linear-Gaussian inference to MAP estimation, demonstrated for nonlinear log-normal models.
	\item We prove close agreement with NIFTy reference solutions, achieving single-instance GPU speed-ups of up to $900$ for Wiener filtering and over $1000$ for covariance-vector products at $1024\times1024$ resolution.
\end{itemize}

%% file: sec/2_related_works.tex
\section{Related Works}

Classical Wiener reconstruction can be accelerated using preconditioned iterative solvers~\cite{seljebotn_2019} or messenger-field methods that avoid preconditioning~\cite{Elsner_2013}.

NIFTy, an established state-of-the-art Bayesian imaging framework, including applications in astronomy, provides numerically optimised conjugate gradient (CG), L-BFGS, and gradient descent methods applicable to Wiener reconstruction and serves as our numerical baseline~\cite{Selig_2013}.

\textbf{Posterior Sampling and Variational Inference.} 
Bayesian inverse imaging problems have also been addressed through generative sampling and variational inference.
Diffusion-based methods perform approximate posterior sampling for image reconstruction~\cite{kawar_2022,zhang_2025}, with comprehensive overview provided by~\cite{Chung_2025}. In contrast, Metric Gaussian Variational Inference (MGVI) approximates the posterior using a Gaussian distribution with an implicit covariance derived from the local Fisher information metric~\cite{knollmuller_2019}.
Amortised variational inference instead learns observation-dependent Gaussian or flow-based posterior approximations~\cite{Karumuri_2024}.
While diffusion-based sampling and iterative variational inference can be computationally expensive, amortised approaches reduce inference costs at the expense of approximating the posterior within a chosen distribution family.

\textbf{Learned Wiener Filtering.} 
Neural approaches to Wiener filtering have demonstrated that Bayesian reconstructions can be approximated without precomputed reference solutions.
WienerNet learns Wiener filtering of cosmic microwave background (CMB) maps with fixed masks using a tailored Bayesian objective and a network linear in the observations~\cite{Munchmeyer_2019}. In~\cite{Constanza_2024,Constanza_2025} this approach is extended to CMB temperature and polarisation reconstruction with spatially inhomogeneous, uncorrelated Gaussian noise, incorporating noise-variance maps as additional network inputs.
In computer vision, Deep Wiener deconvolution combines classical Wiener Deconvolution with learned features for image deblurring, using supervised training with sharp reference images~\cite{dong_2020}. 
These approaches either focus on specific CMB measurement settings or rely on supervised training with reference images.
In contrast, our framework efficiently approximates Wiener posterior means for different forward operators, as demonstrated through amortised inference across varying masks and reconstruction with fixed convolutional responses.

\textbf{Posterior Uncertainty.}
Low-rank methods approximate posterior means and covariances using dominant eigendirections~\cite{spantini_2015}. In computer vision, structured uncertainty networks model spatially correlated reconstruction residuals~\cite{dorta_2018}, while other learning-based approaches predict the leading principal components of posterior uncertainty~\cite{nehme_2023}.
However, low-rank methods rely on exploitable low-dimensional structure, principal-component approaches capture only a subset of posterior uncertainty directions, and residual-based models do not directly approximate the covariance defined by a specified Bayesian measurement model.
In contrast, our framework directly learns covariance-vector products for the 
specified linear-Gaussian Bayesian model, without sampling the posterior or iteratively solving for the covariance at inference time.

\textbf{Non-Gaussian MAP Inference.} 
Log-normal priors are used in Bayesian inverse problems to model strictly positive signals, including radio-interferometric imaging with RESOLVE~\cite{Junklewitz_2016}, astronomical tomography~\cite{bohm_2017,greiner_2016}, and electrical impedance tomography with applications in medical imaging~\cite{borcea_2011}. 
Our nonlinear extension instead learns to approximate MAP estimates directly from observations, avoiding iterative optimisation at inference time.

%% file: sec/3_theory.tex
\section{Theoretical background}
\label{sec:theory}

We introduce the Bayesian formulation of inverse problems and derive training objectives for MAP and posterior covariance estimation in linear and nonlinear settings.

Bayesian inference addresses the ill-posedness of inverse problems by incorporating a signal prior $p(s)$ and a noise model $p_n(n)$, while quantifying reconstruction uncertainty through the posterior distribution~\cite{stuart_2010} 
\begin{equation}
	p(s \, | \, d)
	\propto p(d \, | \, s) \, p(s).
	\label{eq:bayes}
\end{equation}
Assuming additive noise $n$ with probability density $p_n$, independent of the signal $s$, the likelihood follows by marginalising over $n$ 
\begin{align}\label{eq:likelihood}
	p(d\,|\,s) 
	&= \int p(d \,|\, n, s) p_n( n \,|\, s) \, \mathrm{d} n \nonumber \\
	&= p_n(d-R(s)),
\end{align}
where we used $p(d \,|\, n, s) = \delta (d - R(s) - n)$ due to \eqref{eq:general-inverse-problem}.

We train a neural network $f_\theta$ to learn the MAP reconstruction directly from noisy observations $d$ and fixed response operator $R$.
With model outputs $y = f_\theta(d)$, the natural Bayesian-informed loss is defined by the negative log-posterior, yielding
\begin{align}\label{eq:loss_posterior_general}
	\mathcal{L}_{\mathrm{MAP}}(d,y) 
	\simeq - \log p_n(d-R(y)) - \log p_s(y) 
\end{align}
where both Bayes' theorem \eqref{eq:bayes} and the likelihood from \eqref{eq:likelihood} were used. 
We assume differentiable prior and noise densities and a differentiable forward model for gradient-based optimisation.
The sign $\simeq$ denotes that constants independent of $y$ are neglected.  
Assuming Gaussian noise, $n \sim \mathcal{N}(0,N)$, one of the most commonly employed noise models in inverse problems, we obtain the MAP objective
\begin{align}\label{eq:loss_posterior}
		\mathcal{L}_{\mathrm{MAP}}(d,y) 
		&\simeq \frac{1}{2} \left (R(y)-d\right )^\top N^{-1} \left (R(y)-d\right ) \nonumber \\ 
		&\quad - \log p_s(y).
\end{align}
For a linear response $R$, changing the observation model \eqref{eq:general-inverse-problem} to $d = Rs+n$, and assuming independent Gaussian signal and noise, $ s \sim \mathcal{N}(0,S)$ and $n\sim\mathcal{N}(0,N)$, the posterior is also Gaussian. Consequently, the MAP estimate coincides with the posterior mean, which can be obtained by the Wiener filter
\begin{align}\label{eq:Wiener_Filter}
	F_W = \left (S^{-1} + R^\top N^{-1}R \right )^{-1} R^\top N^{-1},
\end{align}
that is $\mathbb{E}_{p(s\,|\,d)} [s]  = F_W d$, see~\cite[Sec.~6.4]{stuart_2010}.
For positive-definite $S$ and $N$, the expectation of the loss \eqref{eq:loss_posterior} over the data distribution is uniquely minimised by the Wiener estimator $f^*(d)=F_Wd$ as proved in \Cref{sec:app_viable_losses}.
We extend this approach to amortised inference by training a single network $f_\theta(d,R)$ across response operators $R\sim p_R$.
The expectation value of the loss \eqref{eq:loss_posterior} over the joint distribution of $(d,R)$ retains the unique minimiser $f^*(d,R)=F_W(R)d$, as shown in \Cref{sec:app_viable_losses}.
  
Beyond the posterior mean, the covariance $D$ provides pixel-wise uncertainty and spatial correlation. 
Explicitly computing the full posterior covariance for an $n_\mathrm{pix} \times n_\mathrm{pix}$ image requires inverting an $n_\mathrm{pix}^2\times n_\mathrm{pix}^2$ precision matrix, making direct computation prohibitively expensive at high resolutions.
To avoid expensive storing of $D$, we train a network $ f_\theta$ to infer covariance-vector products $y = f_\theta(v)$, where $v\in \mathbb{R}^{n_\mathrm{pix}^2}$ is an arbitrary input vector. 
This avoids explicitly computing or storing $D$, while enabling the fast estimation of pixel-wise standard deviations $\sigma_i= (\mathrm{diag}(D)_{i} ) ^{1/2} = (e_i^\top De_i ) ^{1/2}$ and covariance maps $c_i=D e_i$ with the standard basis vectors $e_i$ at the pixel location $i \in \{1,\ldots,n_\mathrm{pix}^2\}$ as network inputs.
We train covariance-vector products using the quadratic objective
\begin{align}\label{eq:loss_covariance}
	\mathcal{L}_{\mathrm{Cov}}(v,y) 
	= \frac{1}{2} y^\top D^{-1} y - v^\top y.
\end{align}
For positive-definite $D$, the unique minimiser is $f^*(v)=Dv$, with the proof and response-conditioned extension given in \Cref{sec:app_viable_losses}.
Substituting the linear-Gaussian posterior precision $D^{-1}=S^{-1}+R^\top N^{-1}R$ yields
\begin{align}
	\mathcal{L}_{\mathrm{Cov}}(v,y) 
	=  \frac{1}{2} y^\top R^\top N^{-1} Ry - v^\top y + \frac{1}{2} y^\top S^{-1} y.
\end{align}
For non-Gaussian posteriors, the Laplace approximation provides a local Gaussian approximation of the posterior around the MAP estimate, see~\cite[Sec.~4.4]{bishop_2006}.
With \mbox{$\delta s=s-s_{\mathrm{MAP}}$}, a Taylor expansion of the log-posterior around the MAP gives
\begin{align}
	\log p(s \,|\, d) = \log p(s_{\text{MAP}} \,|\, d) 
	- \frac{1}{2}  \delta s^\top \hat{D}^{-1} \delta s + \mathcal{O}(\lVert \delta s \rVert^3).
\end{align}
The first-order term vanishes at the MAP estimate, and the Laplace precision is the negative log-posterior Hessian
\begin{align}\label{eq:Laplace_covariance}
	\hat{D}^{-1}_{ij} = -\frac{\partial^2}{\partial s_i \partial s_j} \log p(s \,|\, d)  \rvert_{s=s_{\text{MAP}}}.
\end{align}
For a positive-definite negative Hessian, the Laplace approximation yields $p(s \,| \, d)\approx\mathcal N(s_{\mathrm{MAP}},\hat D)$.
We condition the covariance estimator on the MAP estimate $s_{\mathrm{MAP}}=f_\theta^\mathrm{MAP}(d)$ obtained from the separately trained reconstruction network. The negative Hessian of the log-posterior is evaluated at \(\hat s_{\mathrm{MAP}}\) according to \eqref{eq:Laplace_covariance} and used in the covariance loss \eqref{eq:loss_covariance} to learn the corresponding covariance-vector products.

%% file: sec/4_data.tex
\section{Synthetic data}\label{sec:data}

We generate synthetic 2D datasets for training linear posterior mean and covariance estimators, as well as nonlinear MAP estimators.

We draw Gaussian prior samples $s\sim \mathcal{N}(0,S)$ using NIFTy~\cite{Selig_2013}.
Assuming statistical homogeneity and isotropy, the covariance $S$ can be alternatively expressed by use of the isotropic power spectrum $P$, due to the Wiener–Khinchin theorem~\cite{Khintchine_1934}.
Based on applications in radio astronomy
\cite{oppermann_2013}, cosmology \cite{paykari_2014}, and
natural image statistics \cite{zoran_2009},
we adopt Gaussian noise and the regularised power-law model
\begin{equation}\label{eq:power_spectrum}
	P(k) 
	= P_0 \Big (1 +\big (\tfrac{k}{k_0} \big)^2 \Big)^{-\gamma/2},
\end{equation}
with set parameters $k_0 = 5$, $\gamma = 4$, $P_0 = 2 \cdot 10^4$ for our linear applications.
We use additive white Gaussian noise $n\sim \mathcal{N}(0,\sigma_n^2 \mathbbm{1})$ throughout all experiments with 
 $\sigma_n = 0.1 \cdot \sqrt{\mathbb{E} [s^2]}$.
For the linear experiments, we consider sample-dependent masking operators and a fixed convolution operator.
\begin{table*}[t]
	\caption{Image-space reconstruction metrics for a fixed Gaussian convolution, reported as mean ± SEM over 100 test samples.}
	\label{tab:convolution_WF_evaluation_metrics}
	\centering
	\begin{tabular}{
			l
			r@{\,$\pm$\,}l
			r@{\,$\pm$\,}l
			r@{\,$\pm$\,}l
		}
		\toprule
		Metric
		& \multicolumn{2}{c}{Model vs. GT} 
		& \multicolumn{2}{c}{NIFTy vs. GT}
		& \multicolumn{2}{c}{Model vs. NIFTy} \\
		\midrule
		
		RMSE 
		& $(16.00$ & $0.02) \times 10^{-3}$
		& $(16.00$ & $0.02) \times 10^{-3}$ 
		& $(0.32$ & $0.02) \times 10^{-3}$ \\
		
		PSNR 
		& $24.90$ & $0.07$
		& $24.91$ & $0.07$
		& $60.5$ & $0.7$ \\
		
		SSIM 
		& $0.90184$ & $0.00026$
		& $0.90189$ & $0.00027$
		& $0.999937$ & $0.000008$ \\
		
		\bottomrule
	\end{tabular}
\end{table*}
\begin{figure}[t]
	\centering
	\begin{subfigure}{0.49\linewidth}
		\makebox[\linewidth][l]{%
			\hspace*{0.45\linewidth}%
			\makebox[0pt][c]{\footnotesize Data}%
		}
		
		\includegraphics[width=\linewidth]{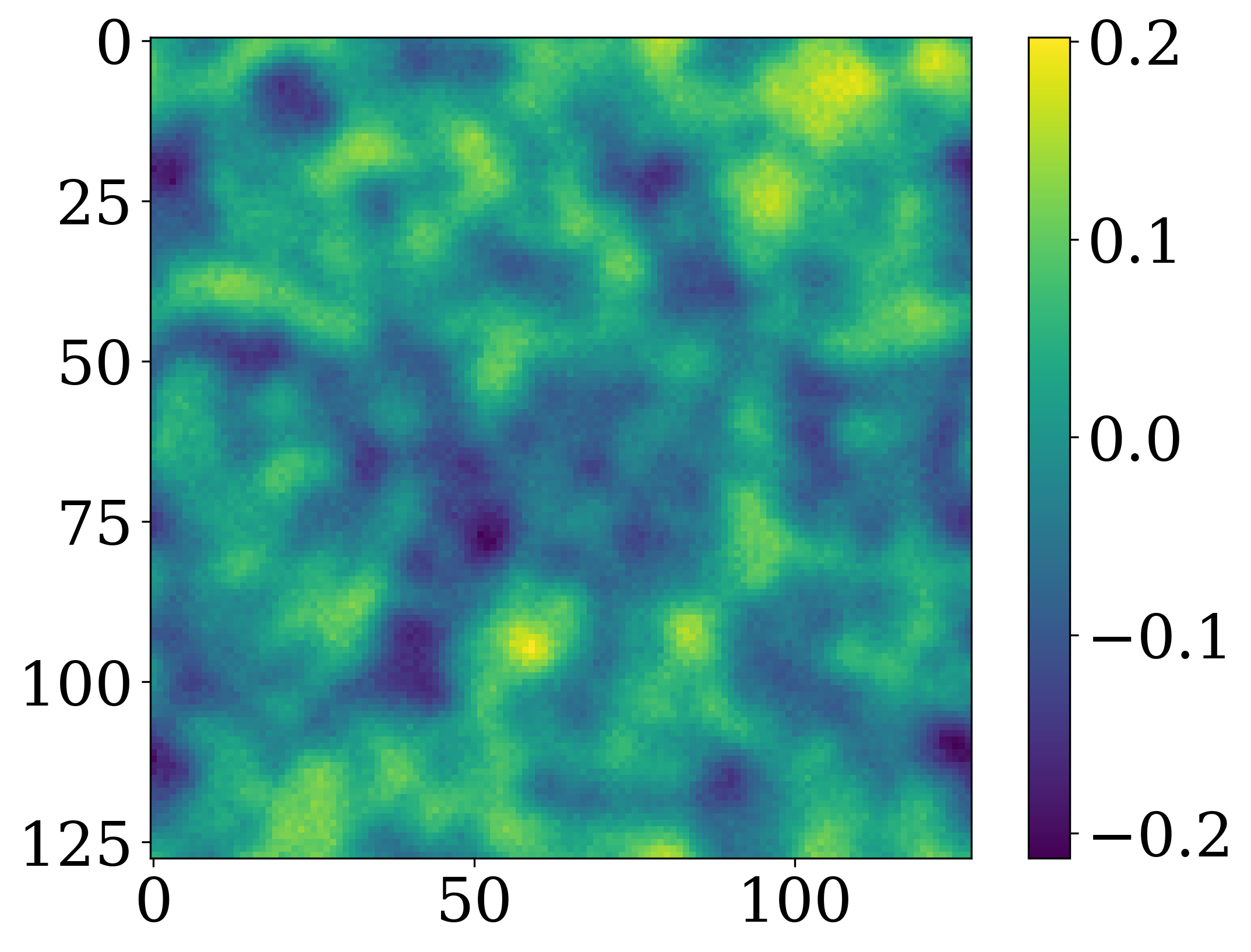}
		\label{subfig:convolution_WF_data}
	\end{subfigure}
	\hfill
	\begin{subfigure}{0.49\linewidth}
		\makebox[\linewidth][l]{%
			\hspace*{0.45\linewidth}%
			\makebox[0pt][c]{\footnotesize Ground truth}%
		}
		\includegraphics[width=\linewidth]{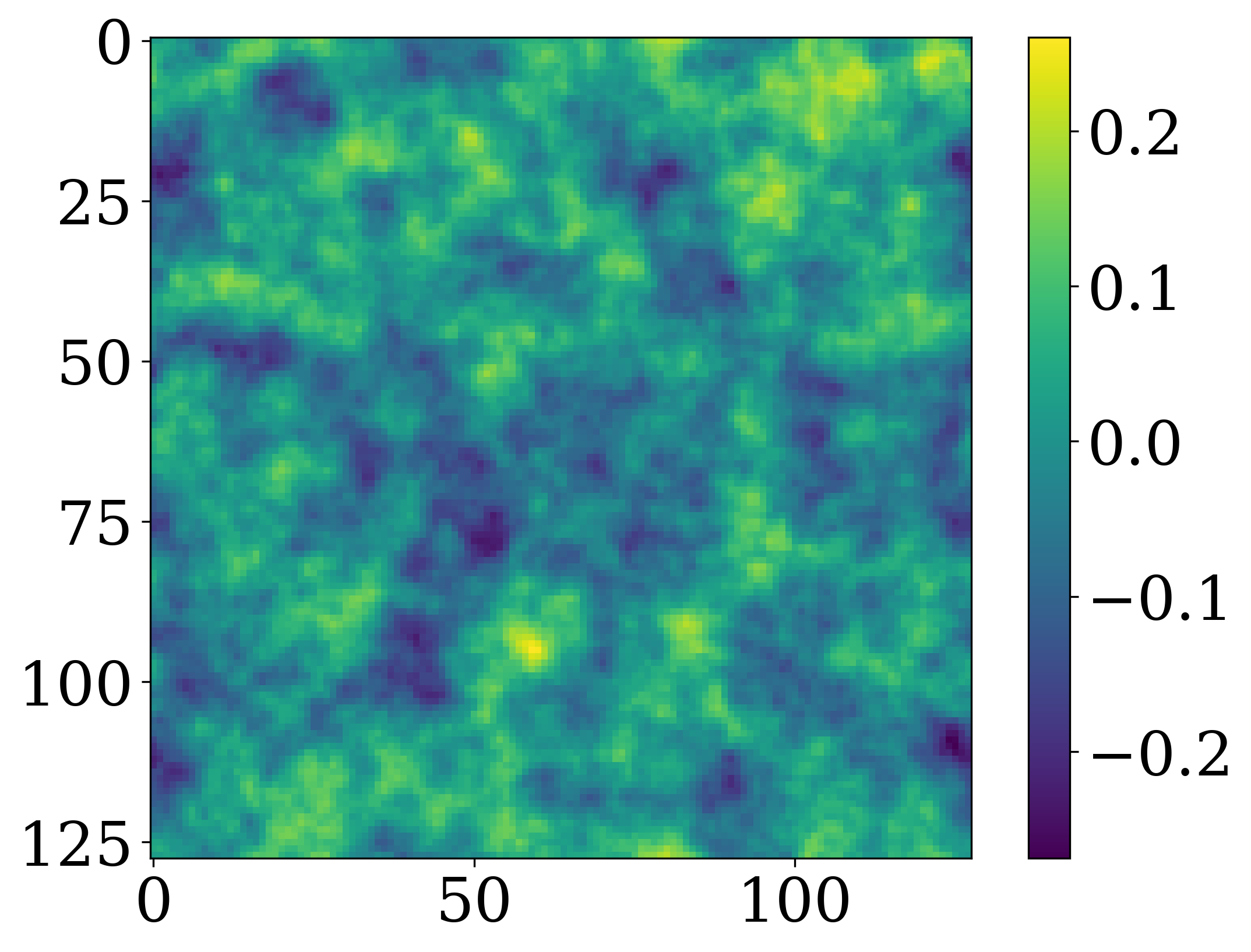}
		\label{subfig:convolution_WF_signal}
	\end{subfigure}
	
	\par
	\vspace{-8pt}
	
	\begin{subfigure}{0.49\linewidth}
		\makebox[\linewidth][l]{%
			\hspace*{0.45\linewidth}%
			\makebox[0pt][c]{\footnotesize Model}%
		}
		\includegraphics[width=\linewidth]{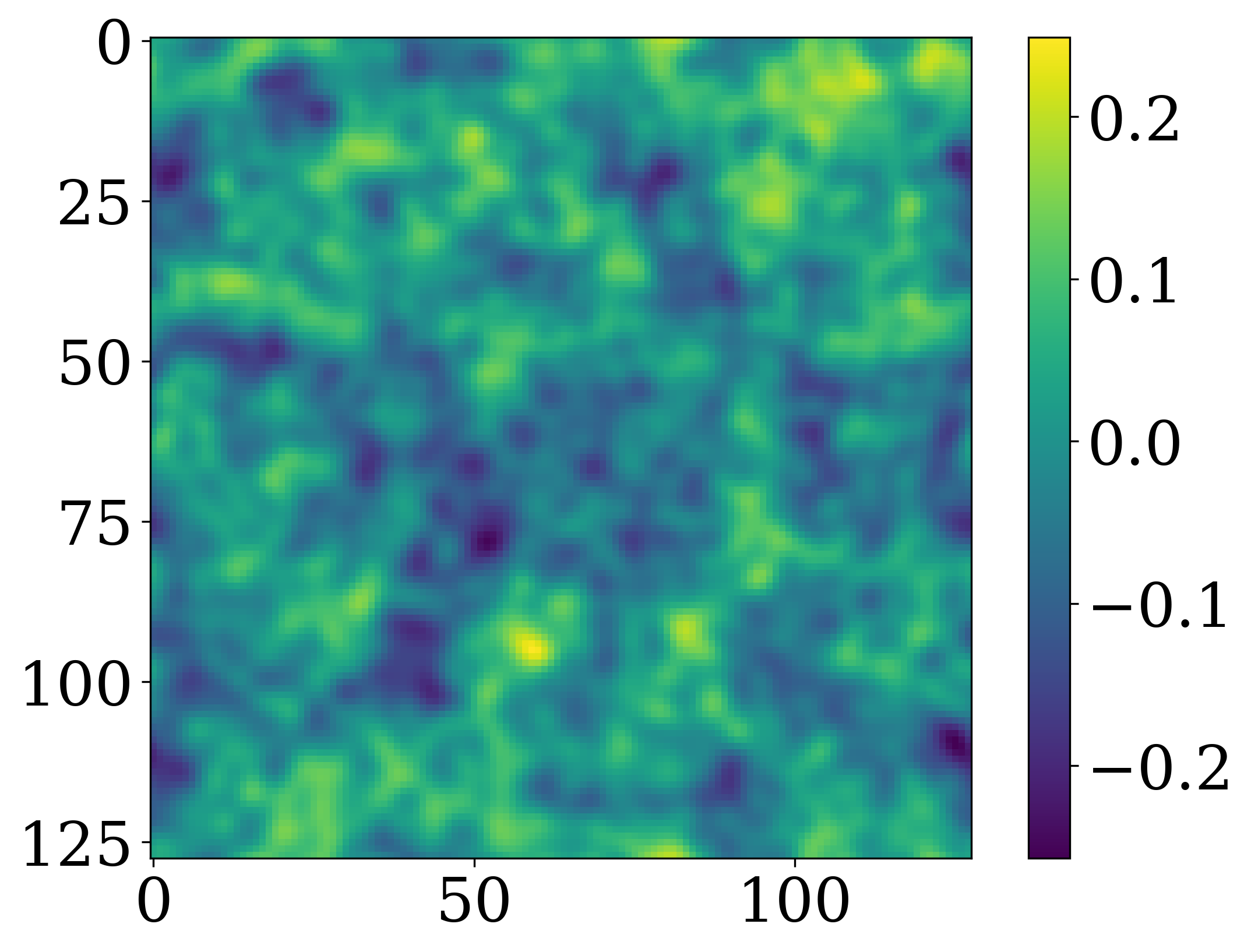}
		\label{subfig:convolution_WF_model}

	\end{subfigure}
	\hfill
	\begin{subfigure}{0.49\linewidth}
		\makebox[\linewidth][l]{%
			\hspace*{0.45\linewidth}%
			\makebox[0pt][c]{\footnotesize NIFTy}%
		}
		\includegraphics[width=\linewidth]{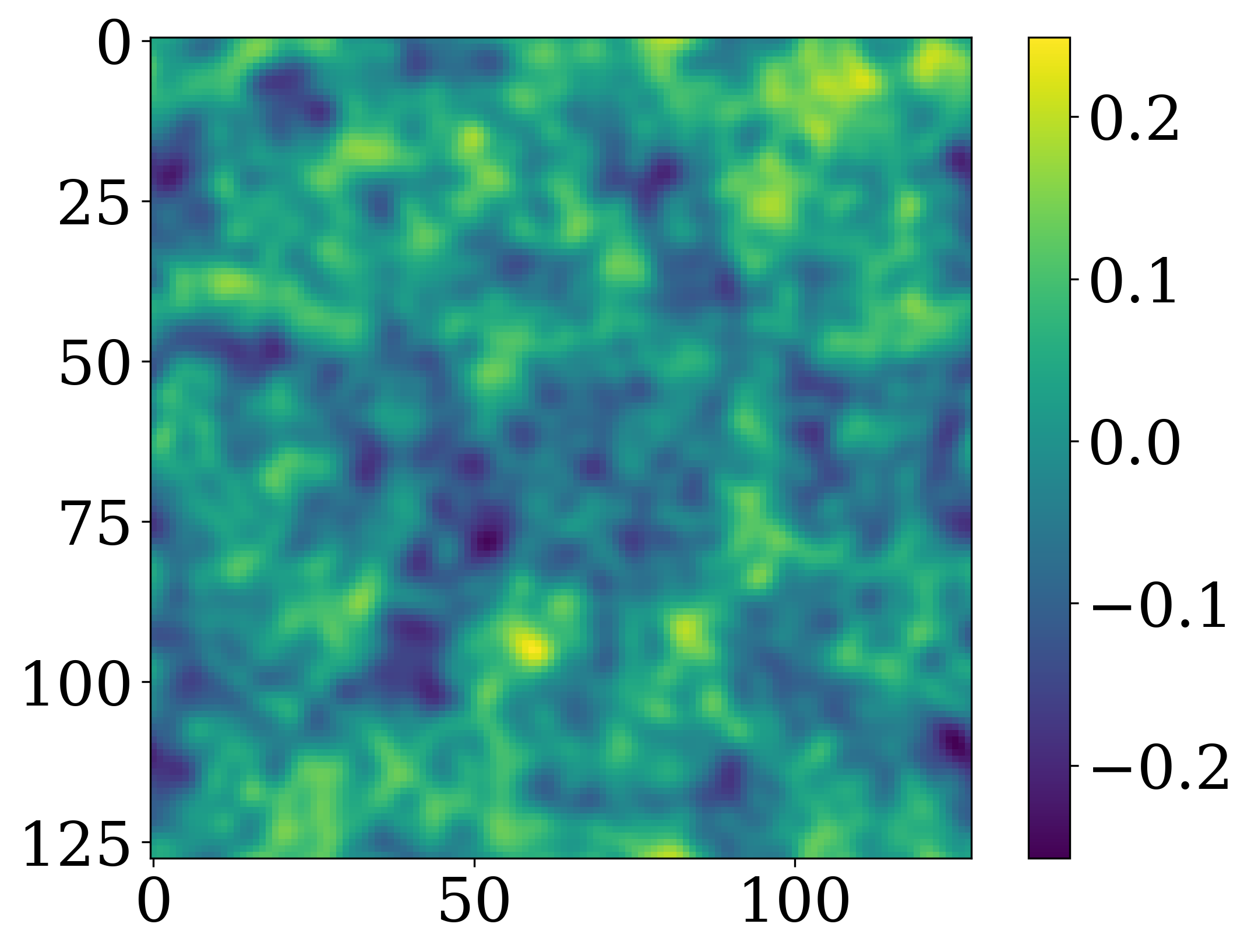}
		\label{subfig:convolution_WF_NIFTy}
	
	\end{subfigure}
	\caption{
		Comparison of noisy Gaussian-convolved data, ground truth, and Wiener posterior mean reconstructions by our model and NIFTy. One randomly selected example from 100 test images.
	}
	\label{fig:WF_reconstruction_example}
\end{figure}
\begin{figure}[t]
	\centering
	\begin{subfigure}{0.49\linewidth}
		\makebox[\linewidth][l]{%
			\hspace*{0.45\linewidth}%
			\makebox[0pt][c]{\footnotesize NIFTy-to-GT}%
		}
		\includegraphics[width=\linewidth]{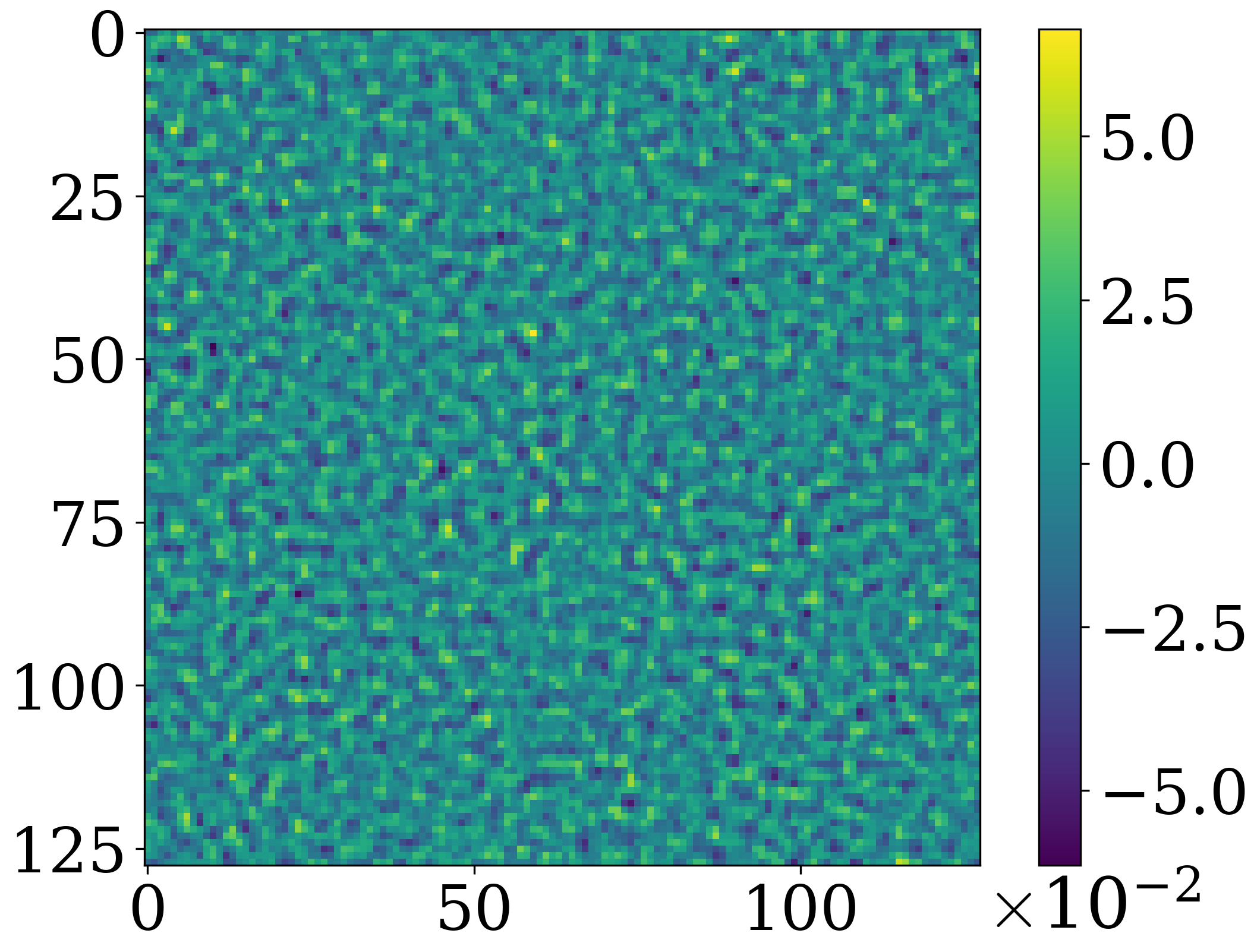}
		\label{subfig:convolution_WF_residual_NIFTy_signal}
	\end{subfigure}
	\hfill
	\begin{subfigure}{0.49\linewidth}
		\makebox[\linewidth][l]{%
			\hspace*{0.45\linewidth}%
			\makebox[0pt][c]{\footnotesize Model-to-GT}%
		}
		\includegraphics[width=\linewidth]{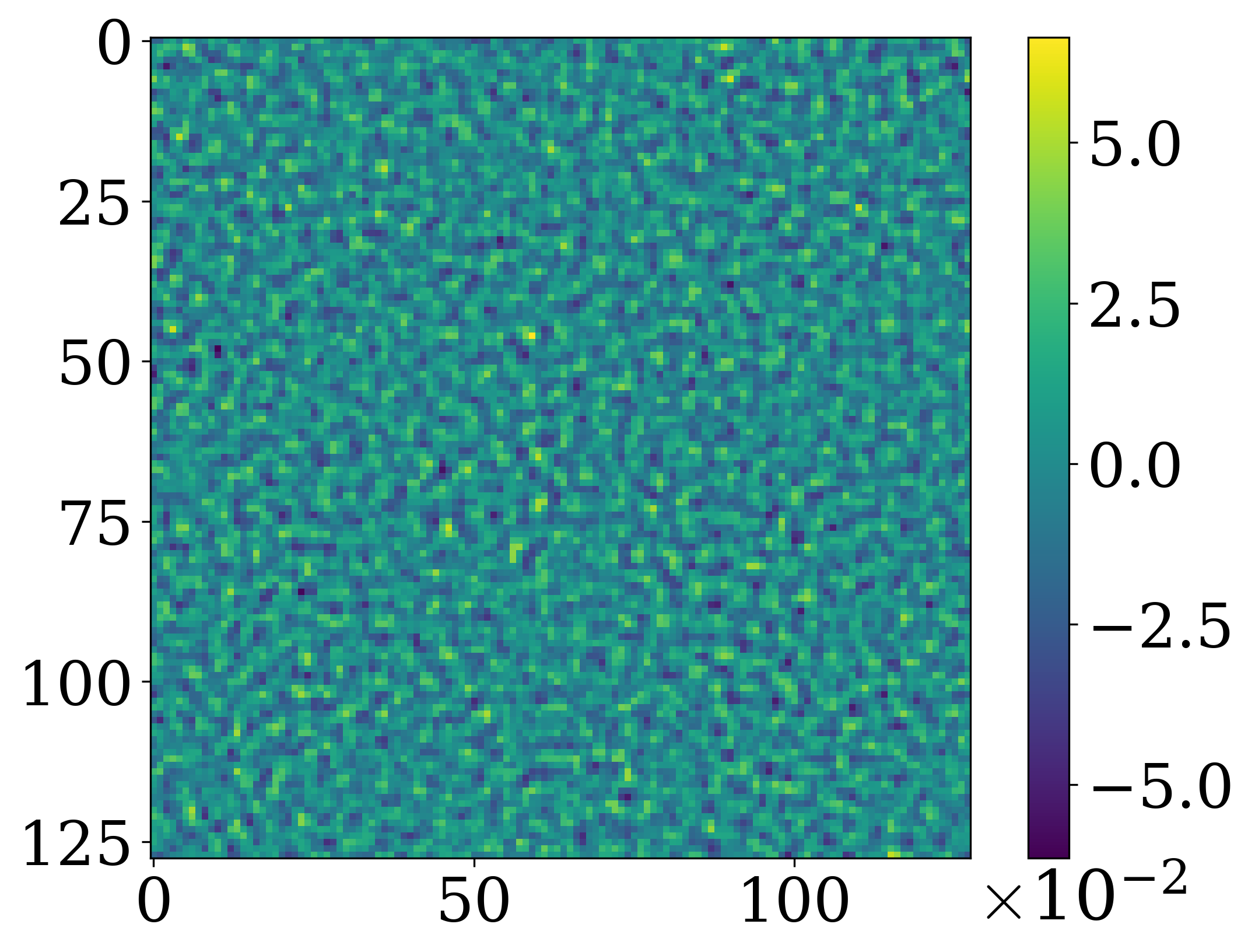}
		\label{subfig:convolution_WF_residual_model_signal}
	\end{subfigure}
	
	\par
	\vspace{-8pt}
	
	\begin{subfigure}{0.49\linewidth}
		\makebox[\linewidth][l]{%
			\hspace*{0.45\linewidth}%
			\makebox[0pt][c]{\footnotesize Model-to-NIFTy}%
		}
		\includegraphics[width=\linewidth]{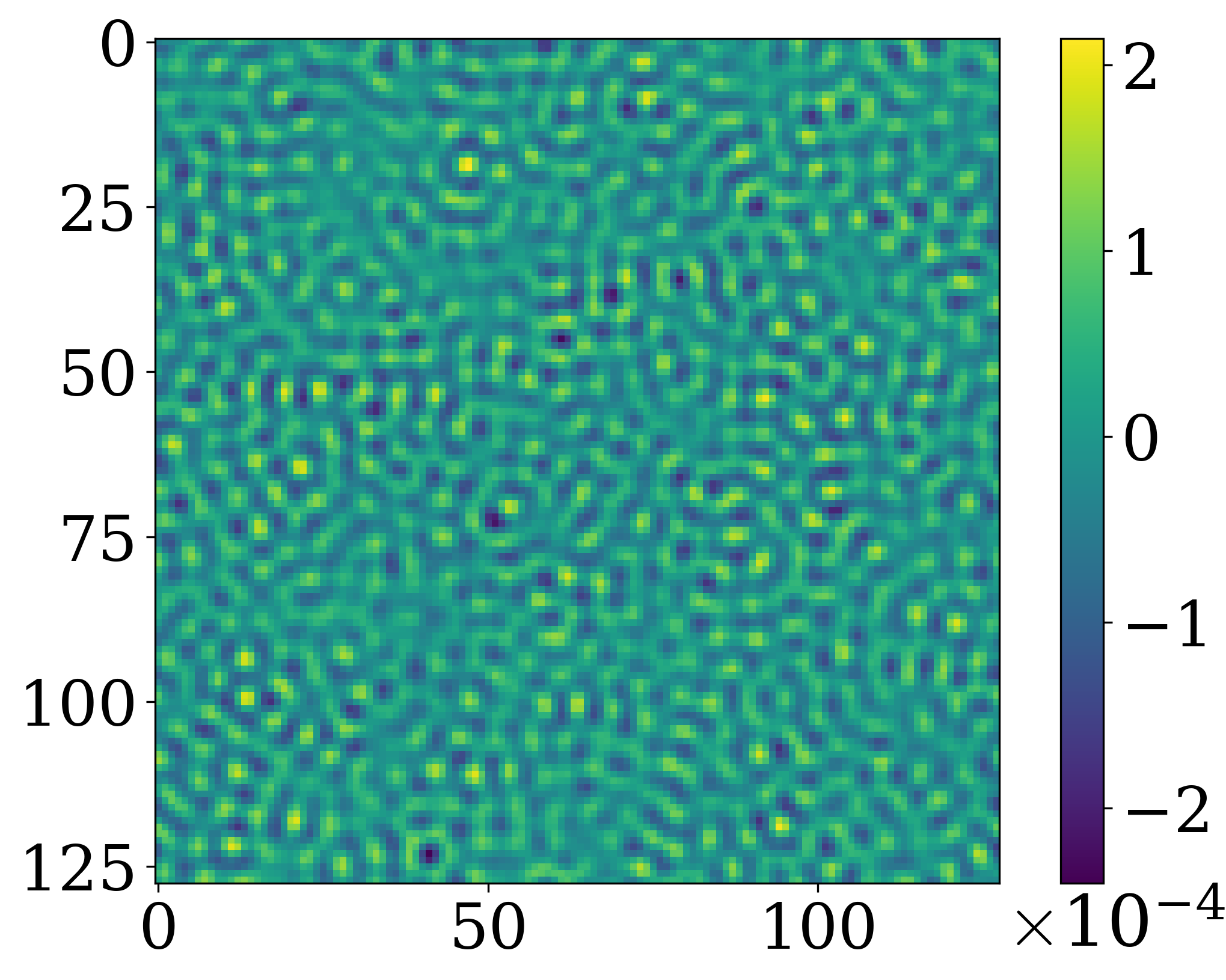}
		\label{subfig:convolution_WF_residual_model_NIFTy}
	\end{subfigure}
	
	\caption{Reconstruction residuals relative to the ground truth latent signal and differences between the model and NIFTy reconstructions.}
	\label{fig:convolution_WF_residuals}
\end{figure}
As the mask varies between samples, both the Wiener filter and posterior covariance become mask-dependent. We therefore condition the network on the corresponding masks, with architectural details provided in \Cref{subsec:app_model_architecture}.
Each mask contains 1–9 randomly positioned rectangular regions with side lengths of  2--4$\%$ of the image dimensions, and optionally one circular region with a radius of 8--10$\%$ of the image width.
For the convolution we use a Gaussian point-spread function (PSF) with a FWHM of four pixels. 
All images have a resolution of $128\times128$ pixels.
For the nonlinear experiment, we consider a log-normal signal $s_{\mathrm{log}}=e^s$, where $s\sim\mathcal{N}(0,S)$, yielding the nonlinear observation model $d=e^s+n$. Our model thus estimates the MAP of the latent signal $s$.
We increase the power-spectrum amplitude to $P_0=60\times10^4$, resulting in greater signal variation after exponentiation.
For covariance estimation, we sample three types of probe vectors $v\in \mathbb{R}^{n_\mathrm{pix}^2}$ in each training batch.
We sample 40$\%$ Rademacher vectors, 30$\%$ randomly selected standard basis vectors scaled by $\pm n$, and 30$\%$ Gaussian vectors $v \sim \mathcal{N} \big (0,\mathbbm{1}_{n_\mathrm{pix}^2}\big )$.
Gaussian and Rademacher vectors probe all pixel positions simultaneously, while standard basis vectors target individual covariance columns.

%% file: sec/5.1_WF_experiment.tex
\section{Experiments}

\begin{figure*}[t]
	\centering
	\includegraphics[width=0.49\linewidth]{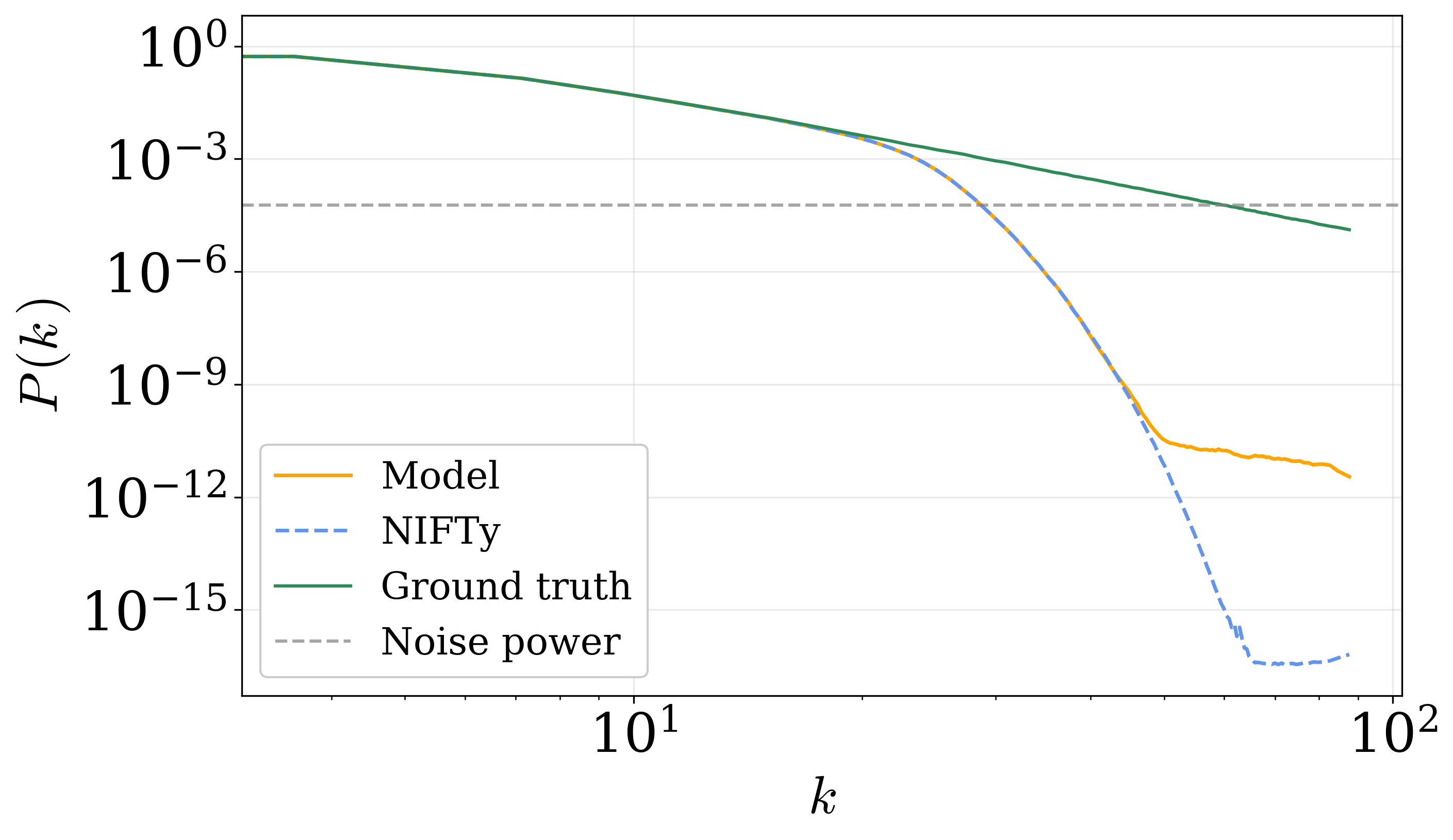}
	\hfill
	\includegraphics[width=0.49\linewidth]{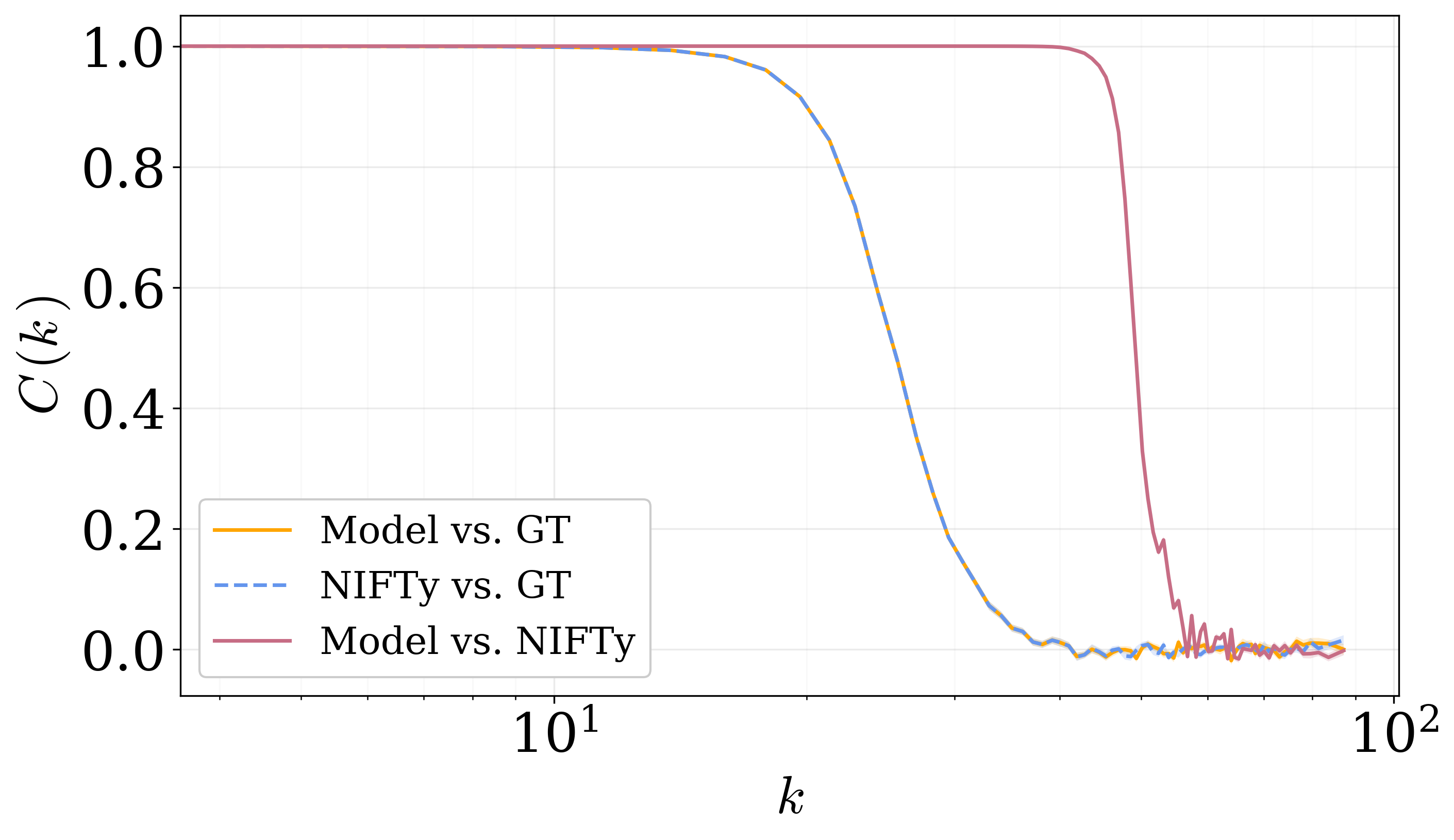}

	\caption{Fourier-space comparison of the model and NIFTy Wiener reconstructions for a fixed Gaussian convolutional response, showing power spectra (left) and spectral cross-correlations (right). Both figures are plotted against absolute wave numbers $k$ given by $k = \sqrt{k_x^2 + k_y^2}$ with $k_x,k_y \in \{ -64, \ldots, 0, \ldots63 \}$ and are averaged over 100 test images.}
	\label{fig:convolution_WF_fourier_plots}
\end{figure*}

\subsection{Wiener Filter estimation}\label{subsec:experiment_WF}

We evaluate a Bayesian-informed linear U-Net~\cite{Ronneberger_2015} trained with the posterior loss \eqref{eq:loss_posterior} to approximate the Wiener posterior mean for a Gaussian convolutional response. All metrics and images are compared to NIFTy~\cite{Selig_2013}
using conjugate gradients (CG) to solve the corresponding linear system.

\Cref{tab:convolution_WF_evaluation_metrics} shows the performance of NIFTy and the trained model in image space, by the computation of the RMSE, peak signal-to-noise ratio (PSNR) and structural similarity index (SSIM), see~\cite{Sara_2019, Wang_2004}.
The model closely matches the numerical Wiener reconstruction, achieving a mean PSNR of $60.5$ dB and SSIM of $0.99994$.
Both methods achieve nearly identical reconstruction quality relative to the ground truth.

\Cref{fig:WF_reconstruction_example} illustrates the close agreement between both reconstructions, which suppress measurement noise and partially recover structures blurred by the Gaussian PSF.
The Gaussian PSF visibly blurs the measurements, while additive white noise introduces a granular appearance.
A plot of the residuals depicted in \Cref{fig:convolution_WF_residuals} additionally highlights that the model reconstruction performs similarly well as the NIFTy reconstruction.
The residuals show no apparent systematic structure, with nearly indistinguishable reconstruction errors for both methods.

Image-space metrics alone cannot assess reconstruction fidelity across spatial scales. We therefore compare radially averaged power spectra $P(k)$ and spectral cross-correlations $C(k)$ defined as
\begin{align}\label{eq:spectral_cross_correlation}
	C(k) = \mathbb{E}_i \left [\frac{\operatorname{Re} (P_{X_iY_i} (k)) }{\sqrt{P_{X_i} (k) P_{Y_i} (k) }} \right ],
\end{align}
where $P_{X_iY_i}$ denotes the radially averaged cross-power spectrum and $P_{X_i}, P_{Y_i}$ the corresponding auto-power spectra of test images $X_i$ and $Y_i$, respectively.
In \Cref{fig:convolution_WF_fourier_plots} both the power spectrum as well as the spectral cross-correlation are plotted for our specific example. The power spectrum on the left of \Cref{fig:convolution_WF_fourier_plots} shows that up to a wave number of $50$ both the model as well as the NIFTy reconstructions perfectly align with each other. 
Beyond $k\approx50$, small deviations arise between both reconstructions, reflecting numerical inaccuracies.
Furthermore, one can see that both reconstructions deviate simultaneously from the signal power at a wave number of about $20$. 
The decreasing reconstruction power at higher wave numbers results from the small-scale attenuation introduced by the convolutional response. Consequently, the Wiener filter reduces these poorly constrained modes, yielding a posterior mean with lower power than individual ground-truth realisations, even when the original signal power remains above the noise power.
Similar results can be seen for the spectral cross-correlation on the right of \Cref{fig:convolution_WF_fourier_plots}. The cross-correlation both for the model and NIFTy compared to the ground truth signal agree to each other for the whole spectrum. 
One can see a sharp drop starting at a wave number of $k \approx 20$ reaching zero correlation at about $k \approx 30$. 
This corresponds to a spatial wavelength of $\ell=128/k \approx 4.3$ pixels, close to the chosen PSF FWHM. At this scale, the Gaussian PSF strongly suppresses the signal, explaining the observed loss of correlation.
The cross-correlation between the NIFTy and model reconstruction decreases at $k\approx50-60$, where both reconstructions contain little spectral power.
At these small spatial scales, the model and NIFTy reconstructions exhibit little correlated structure, consistent with the small-scale fluctuations visible in their residuals.

\begin{figure}[b]
	\centering
	\includegraphics[width=\linewidth]{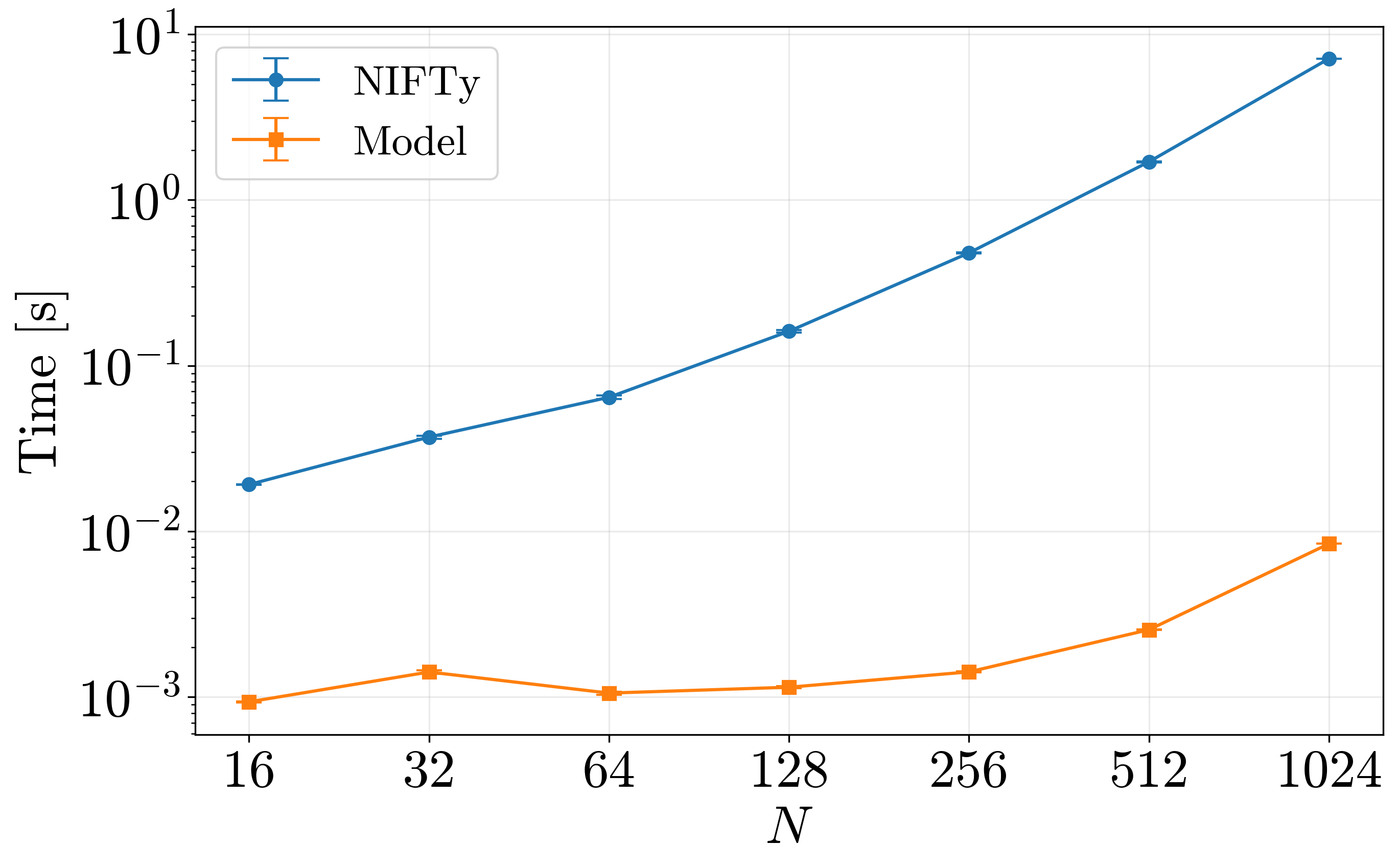}
	\caption{GPU reconstruction runtime comparison between the model and NIFTy CG across different image resolutions. Timing statistics are computed from 100 repeated reconstructions of a randomly selected test sample.}
	\label{fig:convolution_WF_resolution_study}
\end{figure}

\begin{table*}[t]
	\caption{Image-space reconstruction metrics for MAP estimation of a log-normal field, reported as mean ± SEM over 100 test samples.}
	\label{tab:lognormal_MAP_evaluation_metrics}
	\centering
	\begin{tabular}{
			l
			r@{\,$\pm$\,}l
			r@{\,$\pm$\,}l
			r@{\,$\pm$\,}l
		}
		\toprule
		Metric
		& \multicolumn{2}{c}{Model vs. GT} 
		& \multicolumn{2}{c}{NIFTy vs. GT}
		& \multicolumn{2}{c}{Model vs. NIFTy} \\
		\midrule
		
		RMSE 
		& $(36.57$ & $0.18) \times 10^{-3}$
		& $(36.48$ & $0.18) \times 10^{-3}$ 
		& $(2.05$ & $0.03) \times 10^{-3}$ \\
		
		PSNR 
		& $32.78$ & $0.09$
		& $32.80$ & $0.09$
		& $57.74$ & $0.13$ \\
		
		SSIM 
		& $0.96628$ & $0.00025$
		& $0.96652$ & $0.00025$
		& $0.999863$ & $0.000003$ \\
		
		\bottomrule
	\end{tabular}
\end{table*}
\begin{figure}[t]
	\centering
	\begin{subfigure}[t]{0.49\linewidth}
		\makebox[\linewidth][l]{%
			\hspace*{0.45\linewidth}%
			\makebox[0pt][c]{\footnotesize Data}%
		}
		\includegraphics[width=0.92\linewidth]{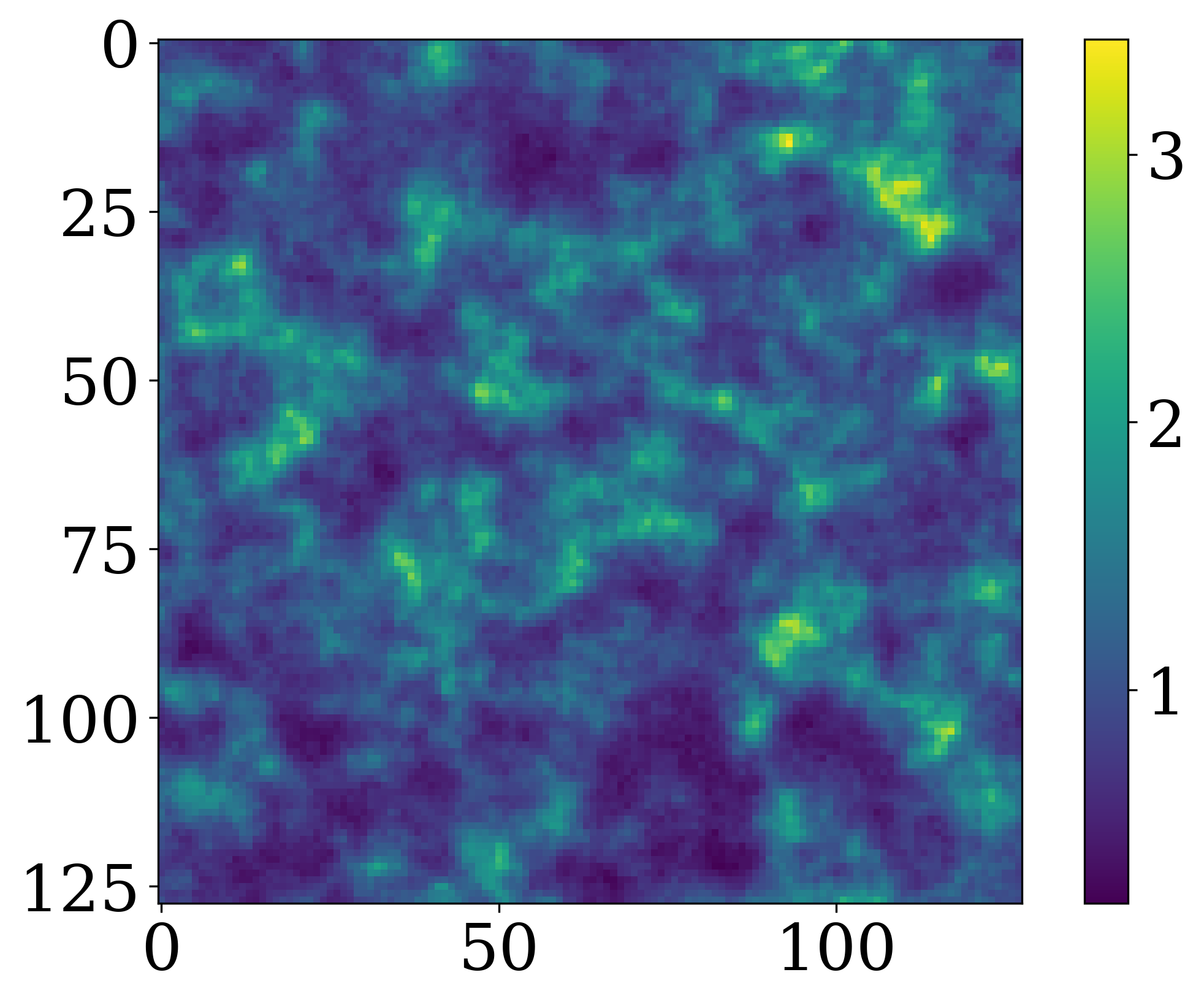}
		\label{subfig:unity_MAP_data}
	\end{subfigure}
	\hfill
	\begin{subfigure}[t]{0.49\linewidth}
		\makebox[\linewidth][l]{%
			\hspace*{0.45\linewidth}%
			\makebox[0pt][c]{\footnotesize Ground truth}%
		}
		\includegraphics[width=\linewidth]{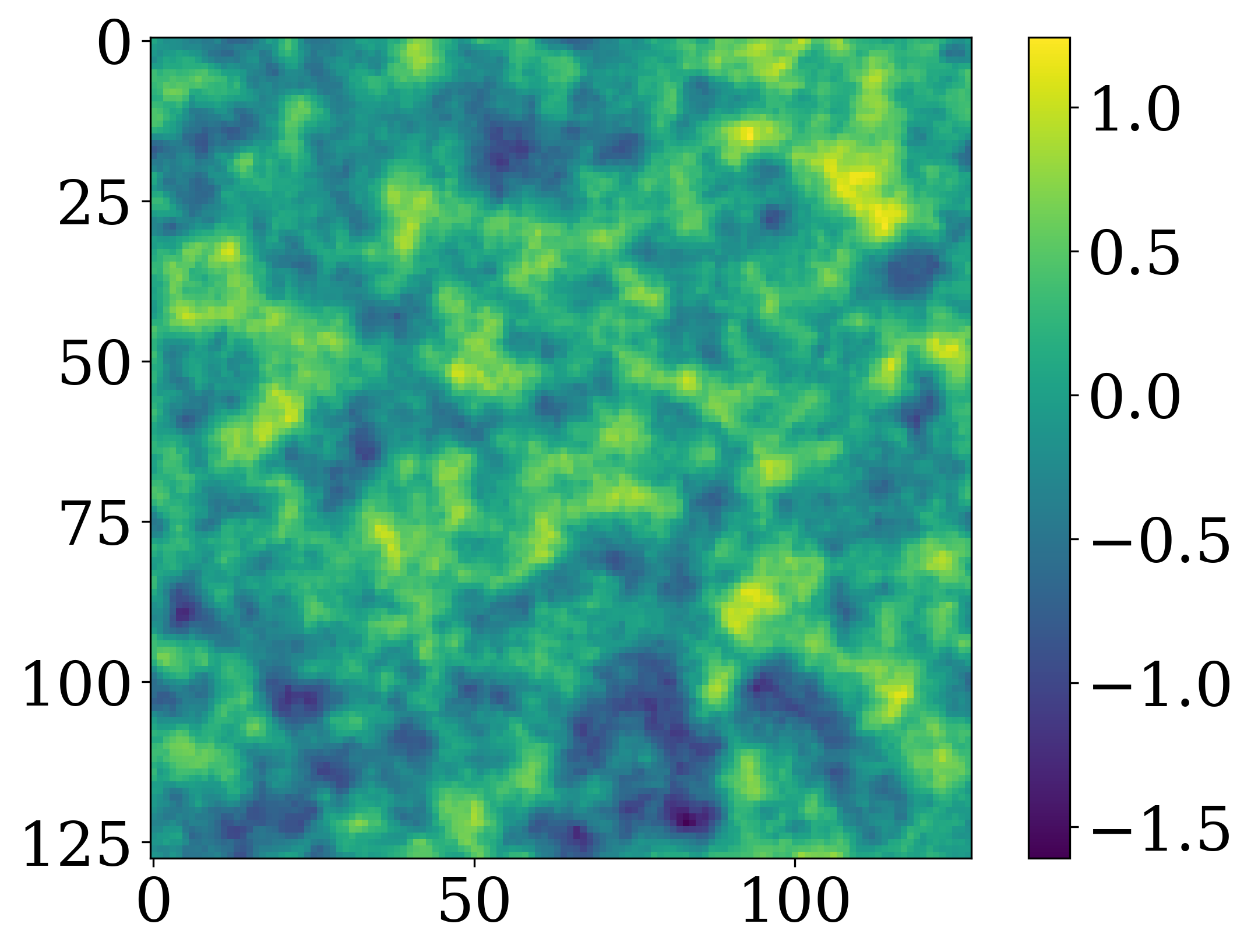}
		\label{subfig:unity_MAP_signal}
	\end{subfigure}
	
	\par
	\vspace{-8pt}
	
	\begin{subfigure}{0.49\linewidth}
		\makebox[\linewidth][l]{%
			\hspace*{0.45\linewidth}%
			\makebox[0pt][c]{\footnotesize Model}%
		}
		
		\includegraphics[width=\linewidth]{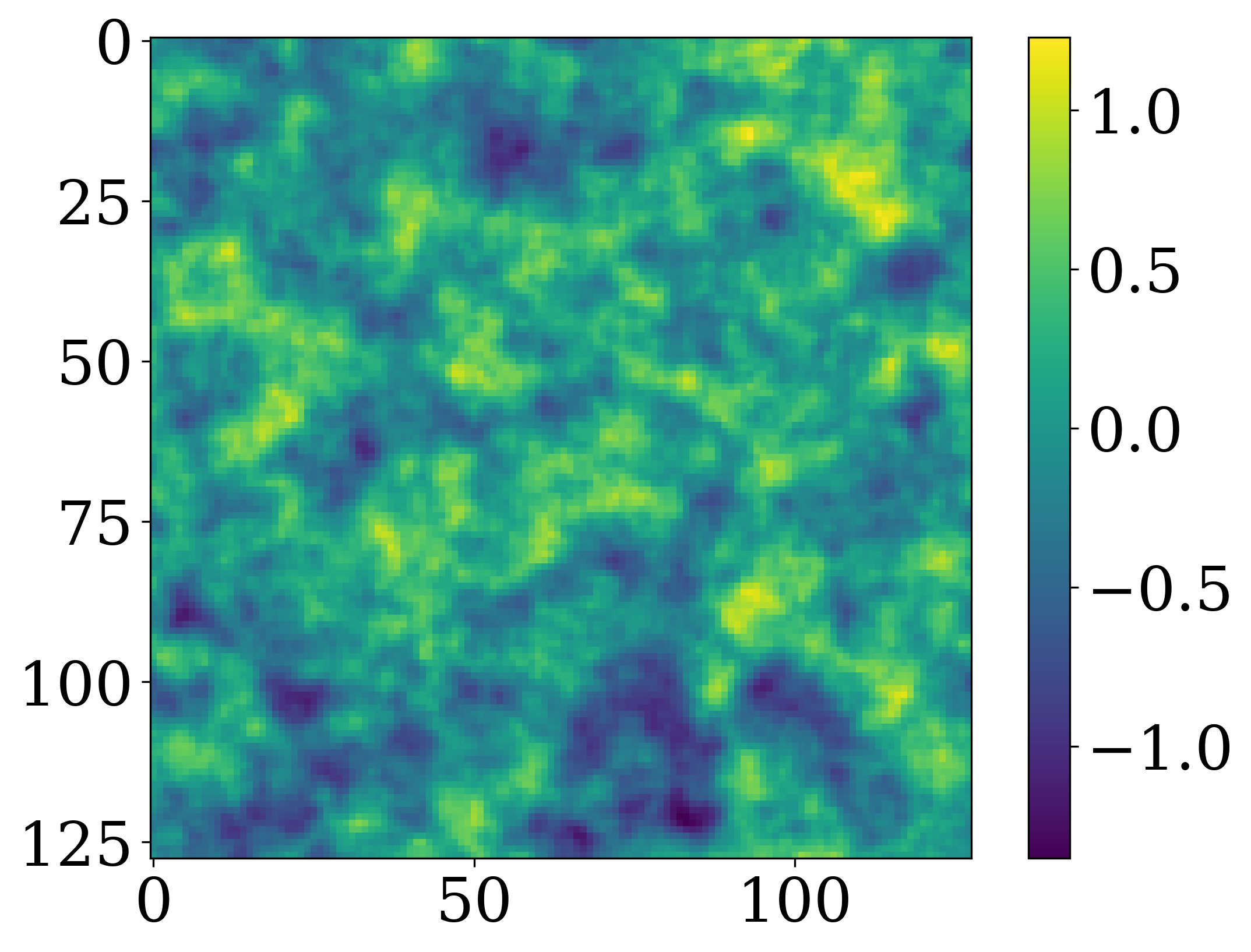}
		\label{subfig:unity_MAP_model}
	\end{subfigure}
	\hfill
	\begin{subfigure}{0.49\linewidth}
		\makebox[\linewidth][l]{%
			\hspace*{0.45\linewidth}%
			\makebox[0pt][c]{\footnotesize NIFTy}%
		}
		\includegraphics[width=\linewidth]{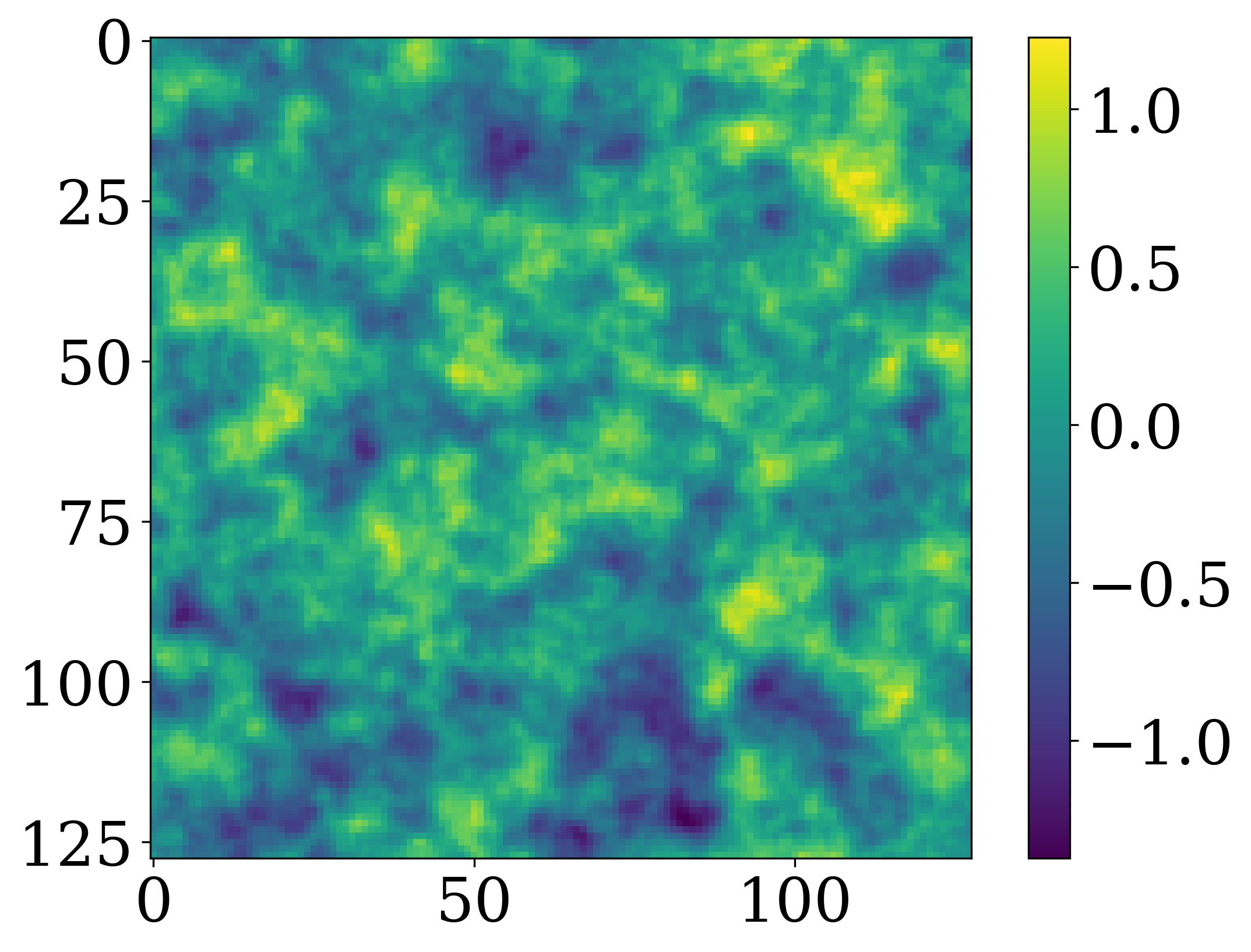}
		\label{subfig:unity_MAP_NIFTy}
	\end{subfigure}	
	\caption{
		Comparison of noisy measurements of a log-normal image, latent ground truth, and MAP reconstructions by our model and NIFTy. One randomly selected example from 100 test images.
	}
	\label{fig:MAP_reconstruction_example}
\end{figure}

\Cref{fig:convolution_WF_resolution_study} compares single-image GPU reconstruction times of our model and a NIFTy-based CG solver across different image resolutions.
The speed-up increases with image resolution, reaching approximately $900$ at \(1024\times1024\).
We scale the PSF FWHM with image resolution to preserve the relative blur scale. At resolutions of 16 and 32 pixels per axis, the FWHM is at most one pixel, making the response nearly an identity operator and the corresponding speed-ups less representative.
At higher resolutions (above $256$ pixels), model inference time increases more rapidly due to the growing computational cost, slowing but not reversing the increase in speed-up.
The corresponding speed-up factors are presented in \Cref{subfig:convolution_WF_speed_up} in \Cref{sec:speed_up_analysis}.
For resolutions up to $128$ pixels per axis, NIFTy runs faster on the CPU, reducing our model's speed-up from $(140.6 \pm 1.0)$ to $(97.3 \pm 0.5)$ at $128\times128$. At higher resolutions, NIFTy benefits from GPU execution.
Batched GPU reconstruction further increases the model's throughput over NIFTy to approximately $(508 \pm 17)$ at $128\times 128$ for a batch size of $100$, highlighting its advantage when processing multiple images.

\begin{figure}[t]
	\centering
	\begin{subfigure}{0.49\linewidth}
		\makebox[\linewidth][l]{%
			\hspace*{0.45\linewidth}%
			\makebox[0pt][c]{\footnotesize NIFTy-to-GT}%
		}
		\includegraphics[width=\linewidth]{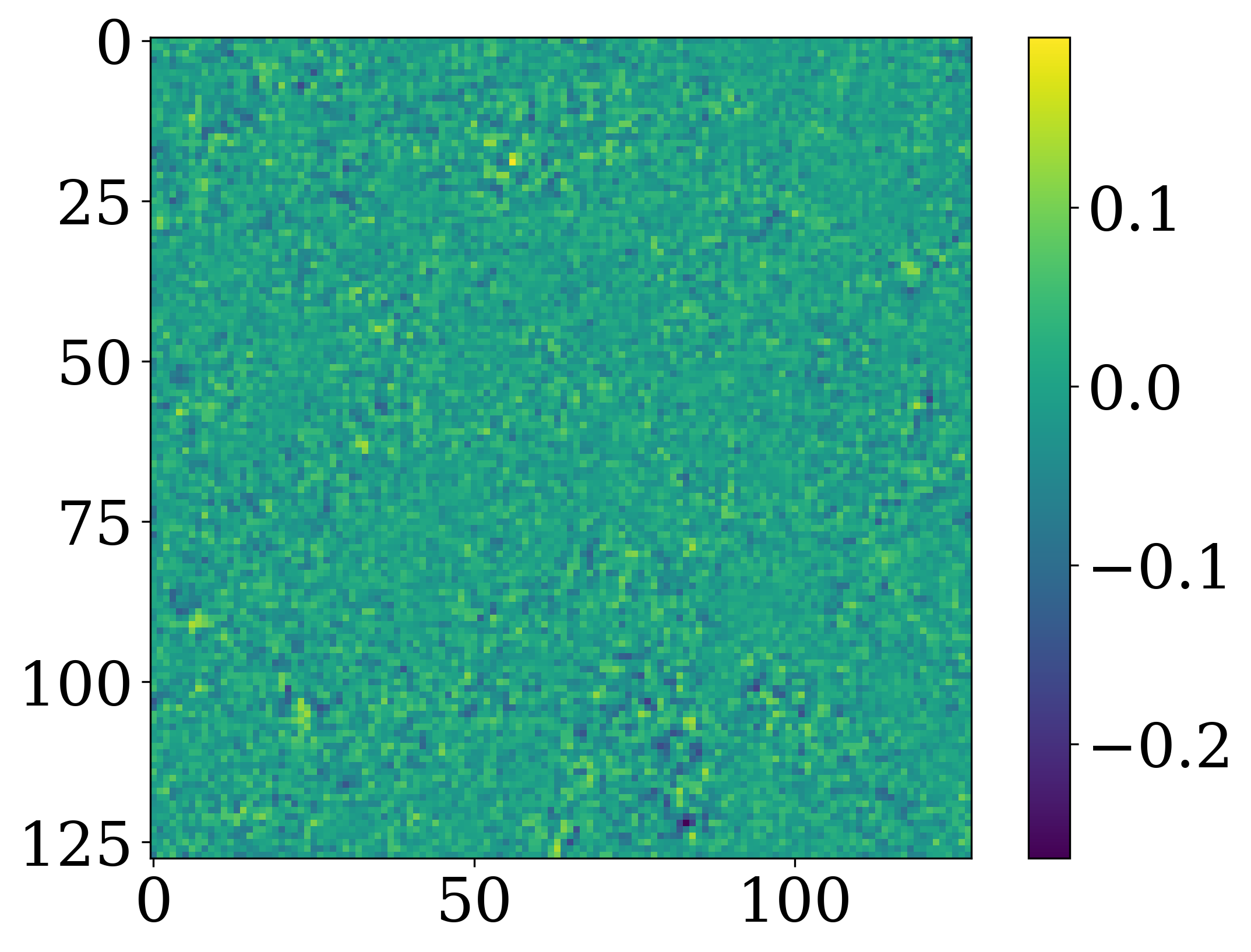}
		\label{subfig:unity_MAP_residual_NIFTy_signal}
	\end{subfigure}
	\hfill
	\begin{subfigure}{0.49\linewidth}
		\makebox[\linewidth][l]{%
			\hspace*{0.45\linewidth}%
			\makebox[0pt][c]{\footnotesize Model-to-GT}%
		}
		\includegraphics[width=\linewidth]{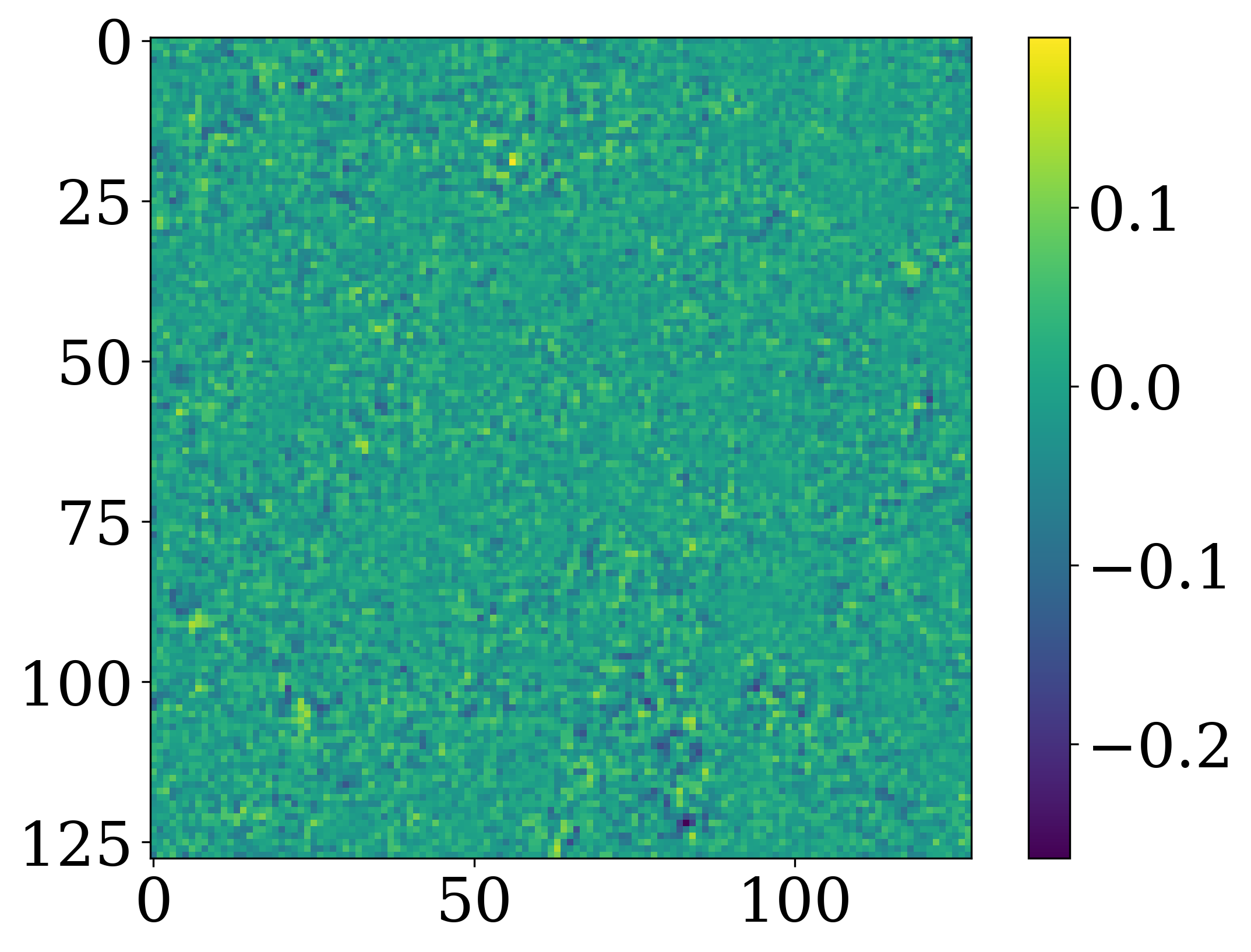}
		\label{subfig:unity_MAP_residual_model_signal}
	\end{subfigure}
	
	\par
	\vspace{-8pt}
	
	\begin{subfigure}{0.49\linewidth}
		\makebox[\linewidth][l]{%
			\hspace*{0.45\linewidth}%
			\makebox[0pt][c]{\footnotesize Model-to-NIFTy}%
		}
		\includegraphics[width=\linewidth]{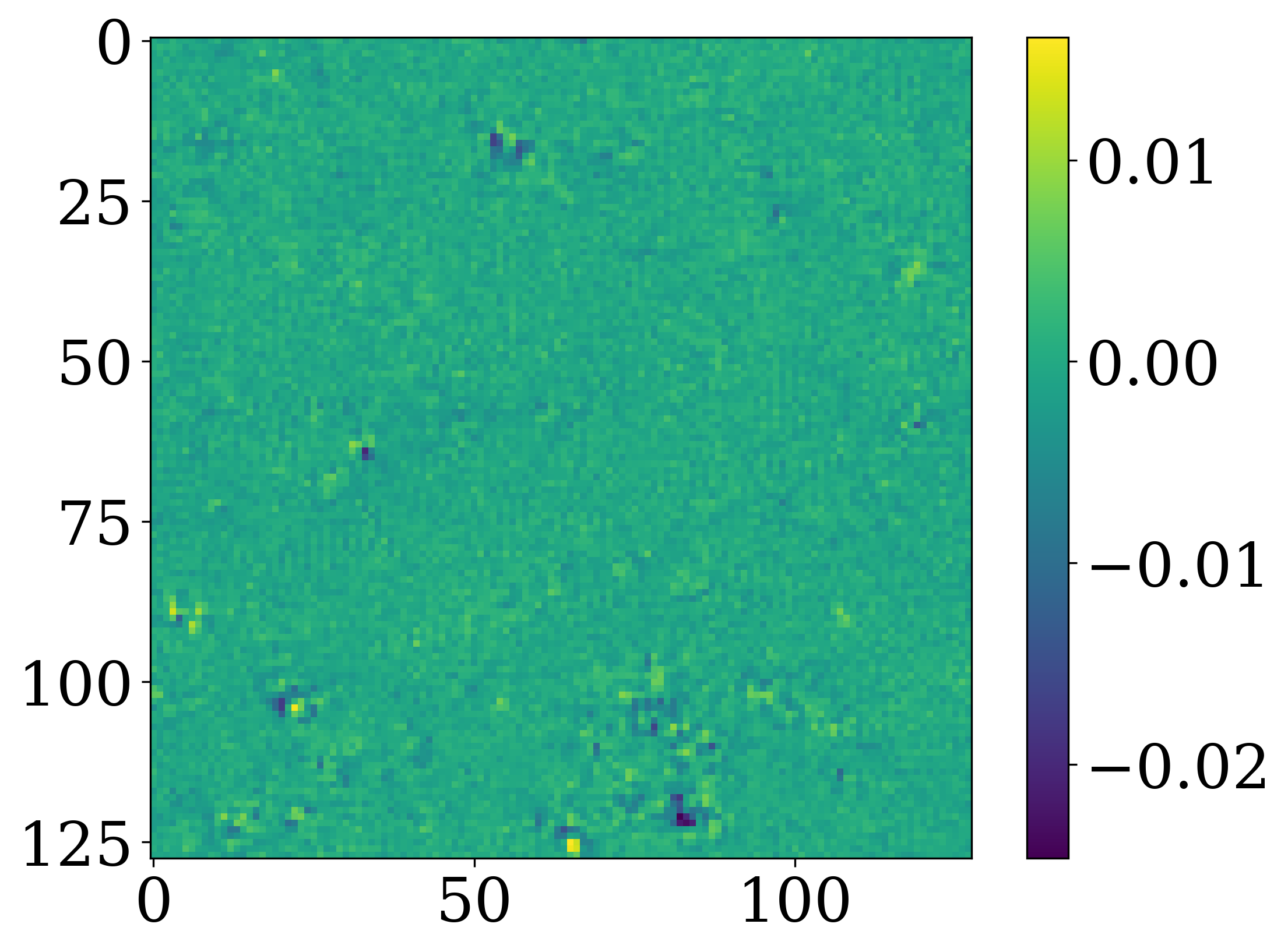}
		\label{subfig:unity_MAP_residual_model_NIFTy}
	\end{subfigure}
	\caption{Reconstruction residuals relative to the ground truth latent signal and differences between the model and NIFTy reconstructions.}
	\label{fig:unity_MAP_residuals}
\end{figure}

%% file: sec/5.2_MAP_experiment.tex
\begin{figure*}[t]
	\centering
	\includegraphics[width=0.49\linewidth]{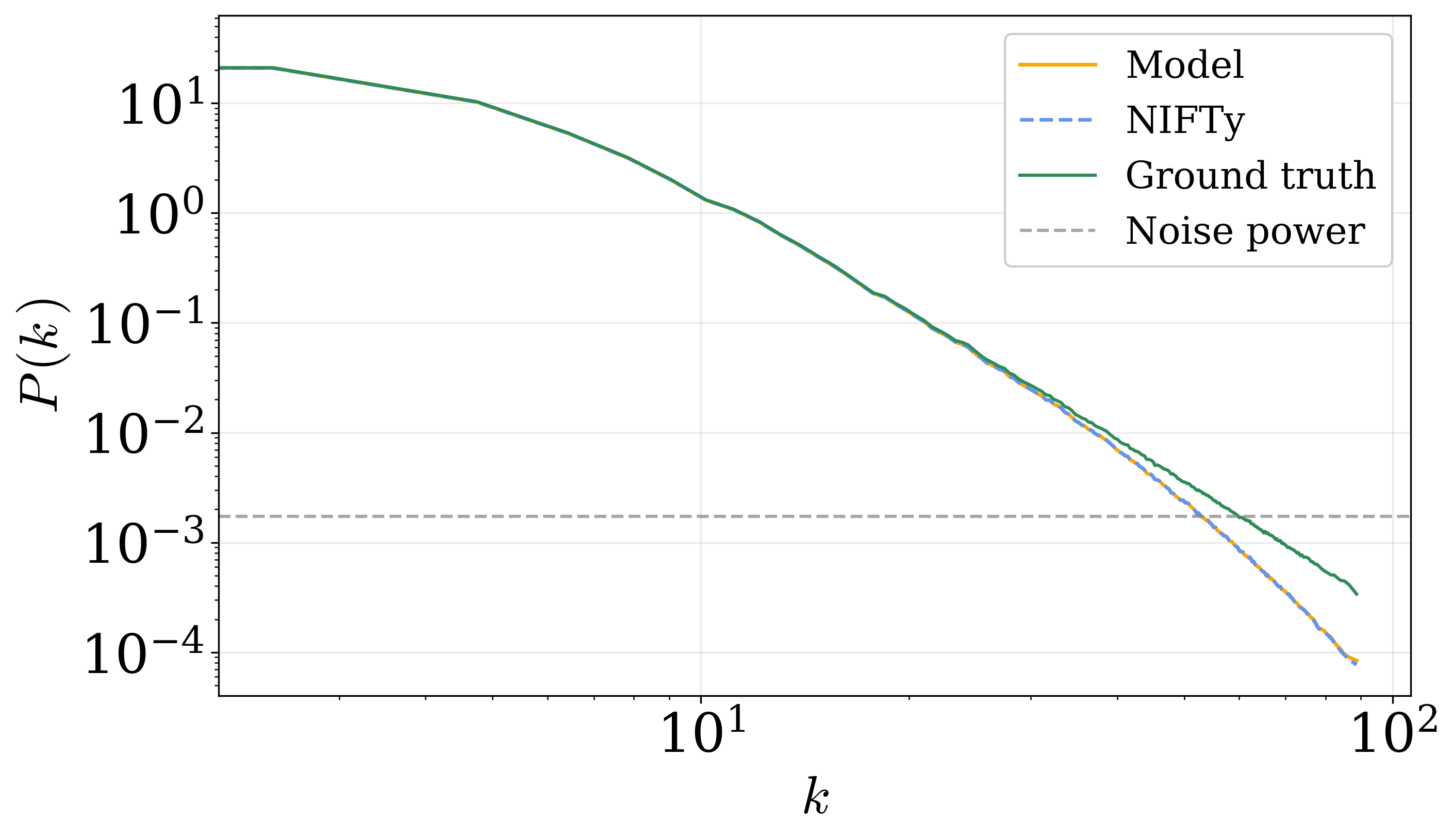}
	%
	\hfill
	%
	\includegraphics[width=0.49\linewidth]{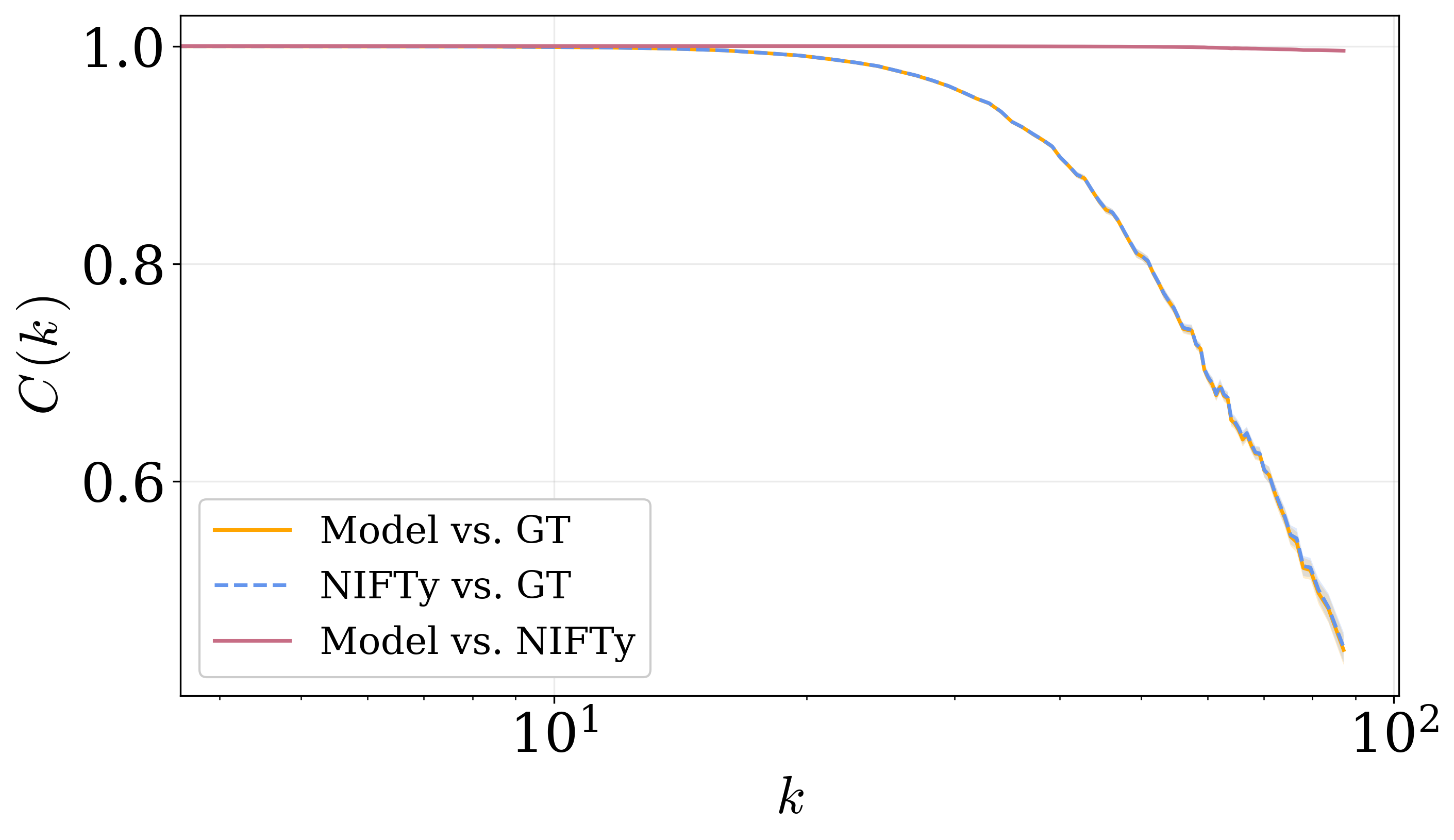}
	\caption{Fourier-space comparison of the model and NIFTy MAP reconstructions for a log-normal experiment, showing power spectra (left) and spectral cross-correlations (right). 
		All results are averaged over 100 test images.}
	\label{fig:unity_MAP_fourier_plots}
\end{figure*}

\subsection{MAP estimation}
\label{subsec:MAP_estimation}

We extend the Bayesian-informed U-Net from \Cref{subsec:experiment_WF} with nonlinear activation functions (ReLU's) to estimate the MAP solution for a latent Gaussian field observed through an exponential transformation, see \Cref{sec:data}. Again, training can be performed without the need of precomputed ground truth data.	
We compare the resulting reconstructions with numerical MAP estimates obtained using NIFTy in both image and Fourier space.

\Cref{tab:lognormal_MAP_evaluation_metrics} shows the performance of NIFTy and the trained model in image space, by the computation of the RMSE, PSNR and SSIM. 
The model and NIFTy achieve nearly identical reconstruction relative to the ground truth, with differences smaller than their reported standard errors of the mean. The high agreement between both reconstructions is further reflected in a PSNR of $57.74$ dB and SSIM of $0.999863$.

\Cref{fig:MAP_reconstruction_example,fig:unity_MAP_residuals} further demonstrate the close agreement between both MAP reconstructions. Reconstruction errors are predominantly concentrated in regions of strongly negative latent values, where the exponential transformation reduces measurement sensitivity and increases susceptibility to noise. Compared with the Wiener filter experiment, the residuals exhibit finer-scale noise-like fluctuations.
\Cref{fig:unity_MAP_fourier_plots} shows that the model and NIFTy yield nearly identical power spectra and cross correlations across all evaluated wave numbers. 
Similarly, both methods exhibit almost identical spectral cross-correlations with the ground truth.
The decline in power and spectral cross-correlation for the reconstructions at increasing wave numbers may be attributed to the reduced ability of the measurements to constrain small-scale fluctuations. 
In low-intensity regions, the exponential transformation reduces the sensitivity of the measurements to latent-field fluctuations, making them difficult to distinguish from additive noise. Consequently, prior regularisation can suppress small-scale power and reduce the reconstruction's correlation with the ground truth.
For single-image MAP reconstruction, our model achieves speed-ups of $(464\pm26)$ and $(329\pm10)$ over NIFTy on GPU and CPU, respectively. For batches of $100$ images, the speed-up further increases to $(1884\pm19)$.
The higher speed-ups compared to Wiener filtering can be attributed to NIFTy's more costly Newton-CG optimisation with inner CG solves. 
Thus, our model offers an even greater computational advantage over NIFTy for nonlinear MAP estimation.

%% file: sec/5.3_Uncertainty_experiment.tex
\subsection{Posterior Covariance estimation}\label{subsec:Covariance_estimation}

\begin{table}[t]
	\caption{Quantitative agreement between the model and NIFTy for nine spatially distributed posterior correlation maps, reported as mean ± SEM.}
	\label{tab:convolution_Uncertainty_evaluation_metrics}
	\centering
	\begin{tabular}{
			l
			r@{\,$\pm$\,}l
		}
		\toprule
		Metric
		& \multicolumn{2}{c}{Model vs. NIFTy}  \\
		\midrule
		
		RMSE 
		& $(36.69$ & $0.16) \times 10^{-5}$ \\

		PSNR 
		& $68.71$ & $0.04$ \\
		
		SSIM 
		& $0.9999551$ & $0.0000003$ \\
		\bottomrule
	\end{tabular}	
\end{table}

We evaluate a linear U-Net trained with the covariance loss \eqref{eq:loss_covariance} to estimate vector applications of the posterior covariance operator, using NIFTy's CG solver as reference.
We consider the same fixed Gaussian convolutional response as in \Cref{subsec:experiment_WF}.

\begin{figure}[b]
	\centering
	\begin{subfigure}{0.49\linewidth}
		\makebox[\linewidth][l]{%
			\hspace*{0.45\linewidth}%
			\makebox[0pt][c]{\footnotesize Model}%
		}
		\includegraphics[width=\linewidth]{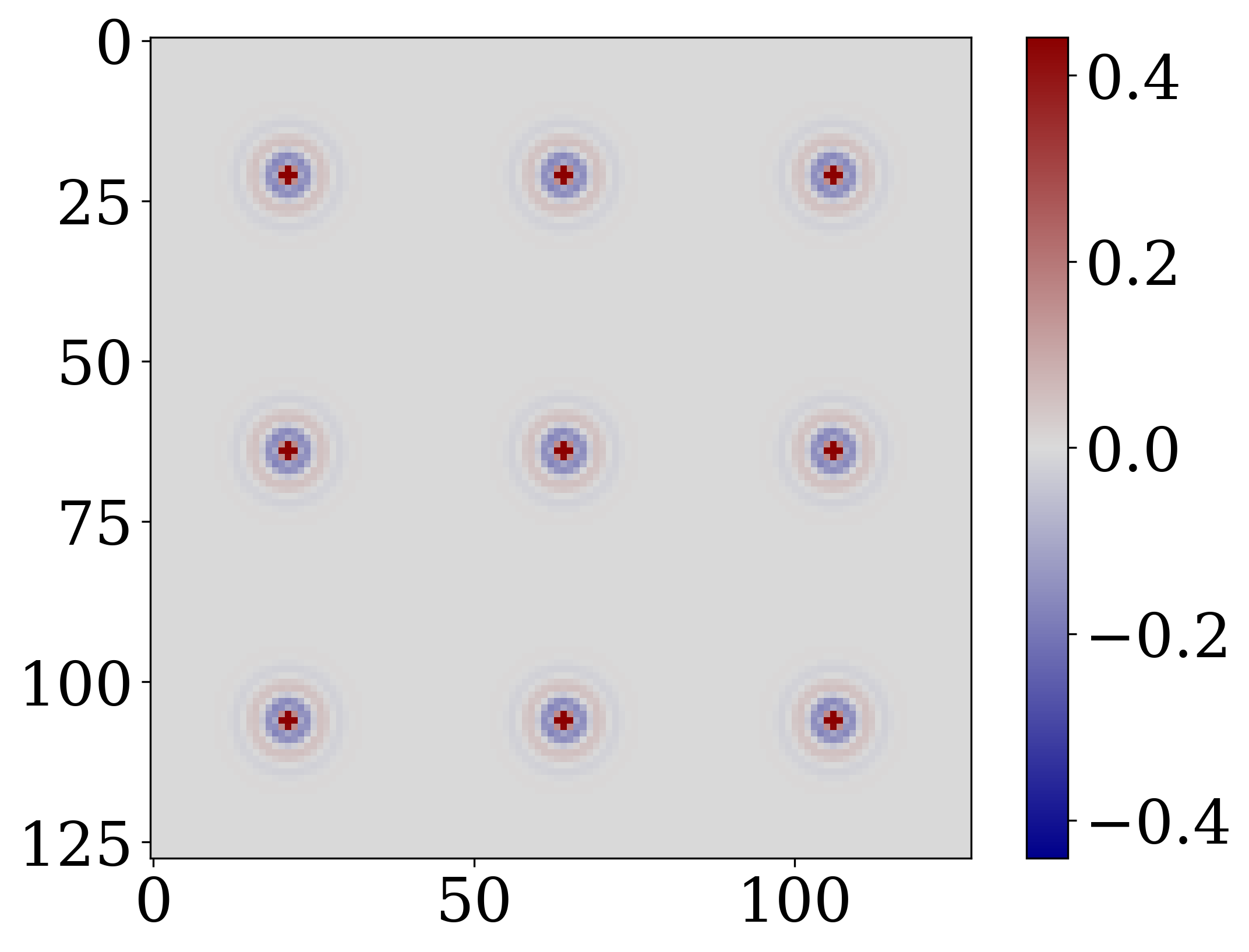}
		\label{subfig:convolution_Uncertainty_correlation_map_model}
	\end{subfigure}
	\hfill
	\begin{subfigure}{0.49\linewidth}
		\makebox[\linewidth][l]{%
			\hspace*{0.45\linewidth}%
			\makebox[0pt][c]{\footnotesize NIFTy}%
		}
		\includegraphics[width=\linewidth]{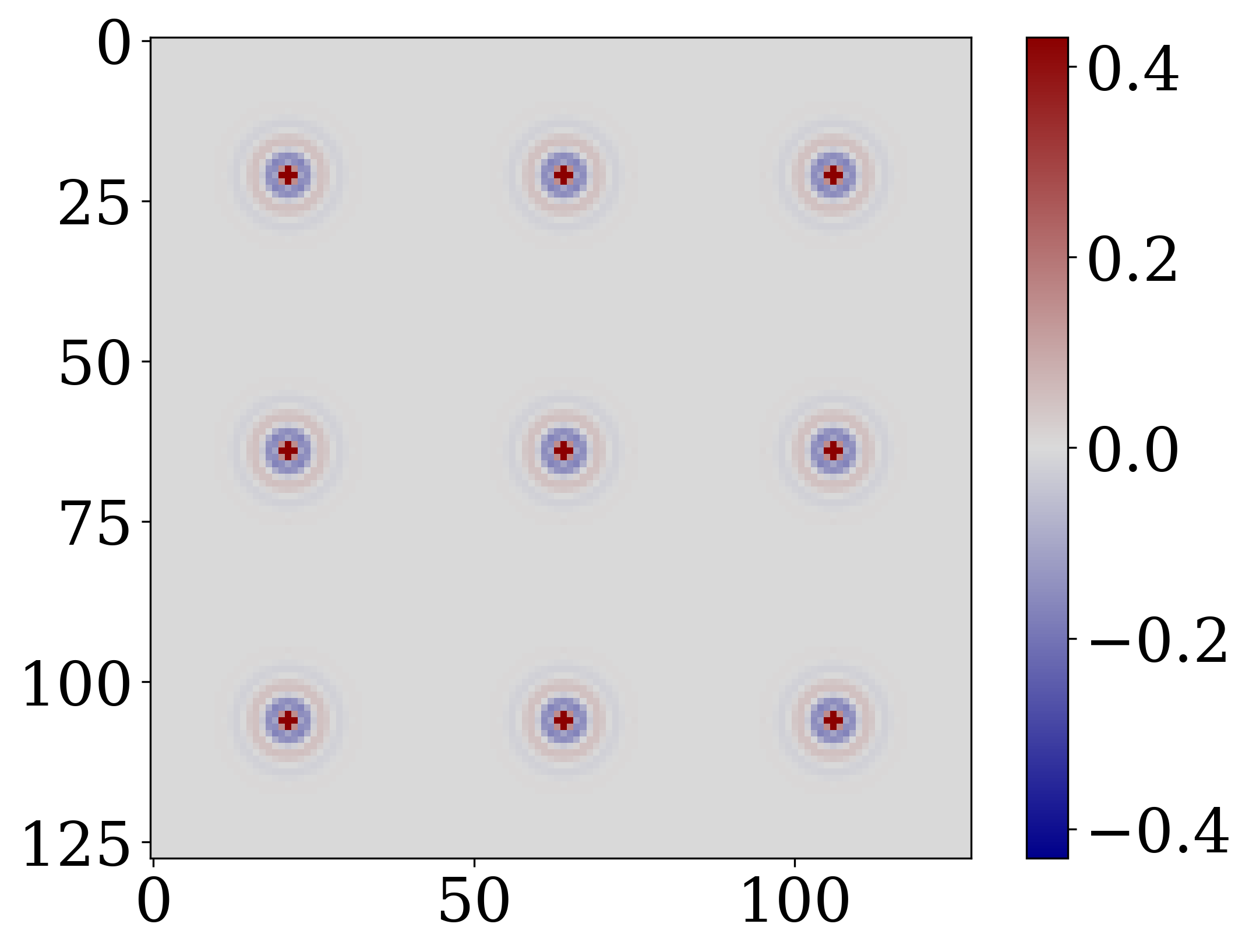}
		\label{subfig:convolution_Uncertainty_correlation_map_NIFTy}
	\end{subfigure}
	
	\par
	\vspace{-8pt}
	\begin{subfigure}{0.49\linewidth}
		\makebox[\linewidth][l]{%
			\hspace*{0.45\linewidth}%
			\makebox[0pt][c]{\footnotesize Model-to-NIFTy Residual}%
		}
		\includegraphics[width=\linewidth]{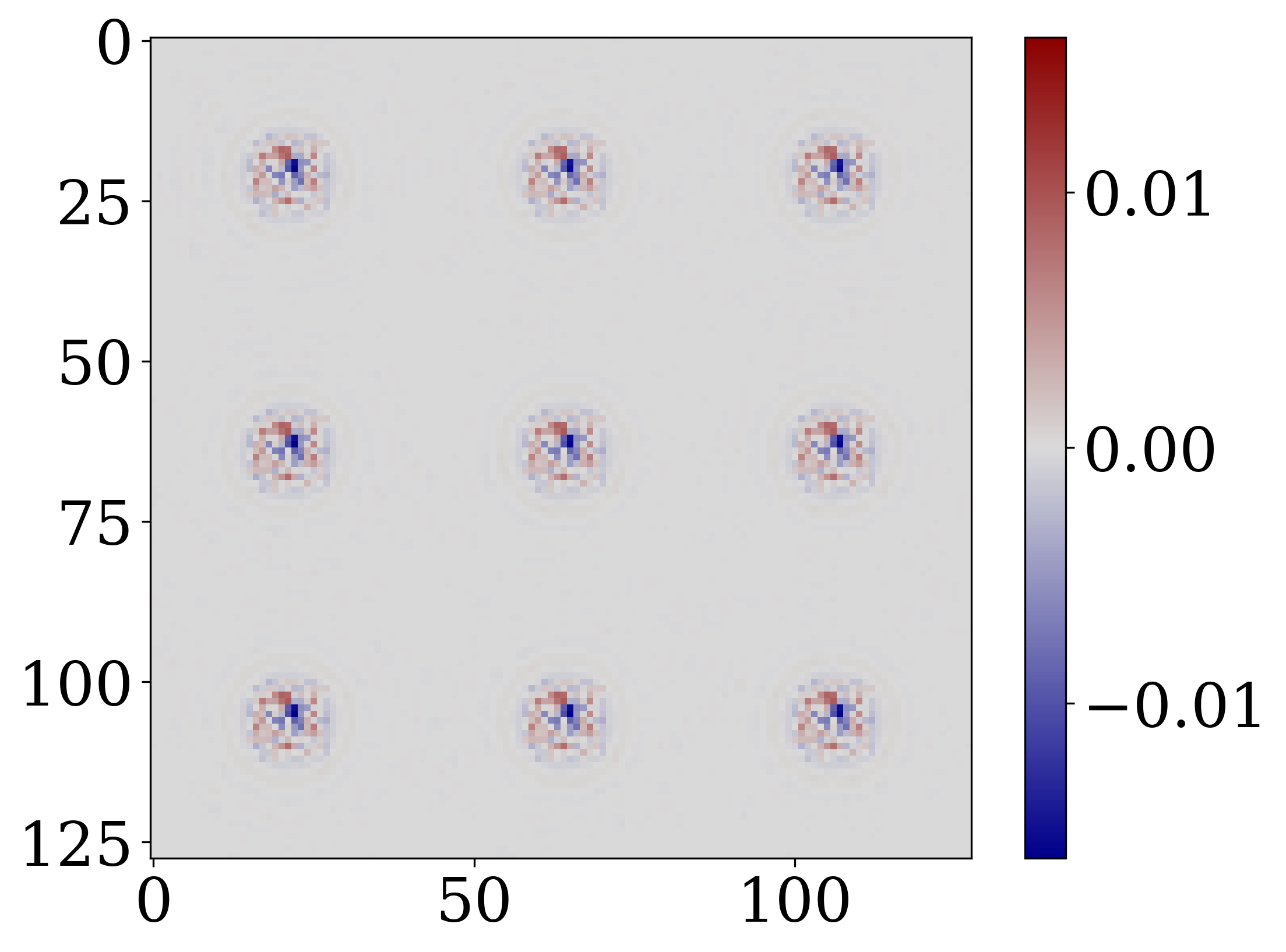}
		\label{subfig:convolution_Uncertainty_correlation_map_residual}
	\end{subfigure}	
	\caption{Comparison of posterior correlation maps for nine uniformly distributed reference pixels, computed using the model and NIFTy, together with their residuals.}
	\label{fig:convolution_Uncertainty_correlation_maps}
\end{figure}
To evaluate the learned covariance operator, we compute nine pixel-wise covariance maps $ c_i=De_i$, where $e_i$ denotes a unit vector corresponding to pixel position $i \in \{ 1, \ldots, n_\mathrm{pix}^2\}$ and subsequently normalise them to obtain the pixel-wise correlation map.
The nine reference pixels are uniformly distributed across the image grid.
These maps reveal the spatial dependencies of posterior uncertainty relative to selected reference pixels and are relevant to applications such as cosmology~\cite{vansyngel_2016}, seismic tomography~\cite{thurin_2019}, and MRI reconstruction~\cite{deveney_2025}.
In \Cref{fig:convolution_Uncertainty_correlation_maps} the combined correlation maps both for the model and NIFTy as well as the corresponding residual between both are depicted. 
The nine covariance maps exhibit similar spatial patterns due to the translational invariance of the prior, noise covariance, and convolutional response.
The model closely reproduces the NIFTy covariance maps, with only small deviations near the reference pixels.
\Cref{tab:convolution_Uncertainty_evaluation_metrics} further confirms the agreement, with a PSNR of $68.71$ dB and a SSIM value close to unity, indicating strong structural agreement for the correlation maps.
Using both methods, we further estimate the pixel-wise posterior standard deviation, which is for this experiment spatially constant across the image, $\sigma = \sigma_i=\sqrt{D_{ii}}$ for all pixels $i \in \{1,\ldots,n_\mathrm{pix}\}$.
The model estimates a posterior standard deviation of $\sigma = 0.0161$, closely matching the NIFTy reference value of $\sigma = 0.0160$, with a relative difference of only $0.63\%$.
The estimated standard deviation is consistent with the ground-truth reconstruction errors observed in the Wiener filter experiment, both for the RMSE as well as for the residuals.
Finally, we evaluate the learned covariance operator on $100$ independent Gaussian test vectors $v \sim \mathcal{N}(0,\mathbbm{1}_{n_{pix}^2})$ by comparing its outputs with the corresponding NIFTy results. The model achieves a mean relative error of $(4.439\pm0.005)\%$ defined as 
\begin{align}\label{eq:mean_relative_error_formula}
	\Delta_\mathrm{rel.} = \frac{\lVert D_\mathrm{model}v - D_\mathrm{NIFTy}v \rVert_2}{\lVert D_\mathrm{NIFTy}v \rVert_2},
\end{align}
where the reported uncertainty denotes the standard error of the mean across the $100$ test vectors.
This demonstrates generalisation beyond the selected reference pixels.

\begin{figure}[t]
	\centering
	\includegraphics[width=\linewidth]{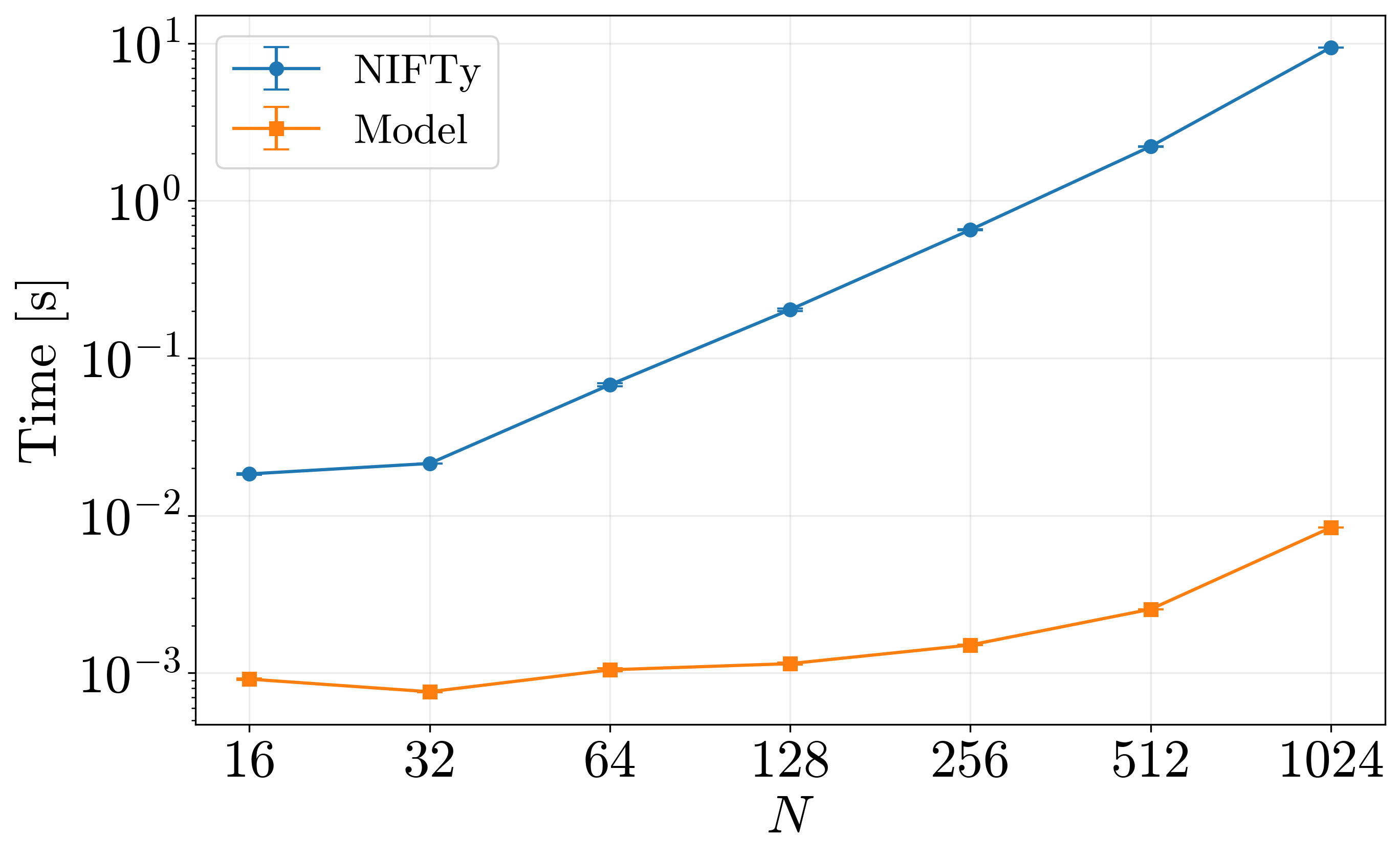}
	\caption{GPU runtime comparison of a single posterior covariance vector application using the model and NIFTy CG across different image resolutions. Timing statistics are computed from 100 repeated reconstructions of a randomly selected Gaussian vector.}
	\label{fig:convolution_Uncertainty_resolution_study}
\end{figure}

\Cref{fig:convolution_Uncertainty_resolution_study} compares GPU runtimes of our model and NIFTy CG for single Gaussian random vectors.
The speed-up exceeds $1000$ at $1024 \times 1024$ pixels, with resolution-dependent behaviour analogous to \Cref{subsec:experiment_WF}, see also \Cref{subfig:convolution_Uncertainty_speed_up} in \Cref{sec:speed_up_analysis}. 
At $128 \times 128$, batched GPU inference achieves a throughput speed-up of $(560 \pm 50)$ for 100 vectors. Running NIFTy on the CPU reduces the single-vector speed-up from $(177.3 \pm 0.9)$ to $(125.7 \pm 0.7)$, while GPU execution becomes faster for NIFTy at higher resolutions.

\paragraph{Implementation and Additional Experiments.}
All models are lightweight, comprising only a few hundred thousand trainable parameters.
The supplementary material presents additional experiments on amortised Wiener filtering and posterior covariance-vector products across varying spatial masks in \Cref{sec:app_amortised_mask_experiment}. It also provides details on model architectures in \Cref{subsec:app_model_architecture}, training configurations in \Cref{subsec:app_training_configurations}, hardware specifications for runtime benchmarks, and evaluation settings in \Cref{subsec:app_evaluation_hardware_setup}.

%% file: sec/6_conclusion.tex
\section{Conclusion}
\label{sec:conclusion}

In this work, we introduced a general framework for Bayesian-informed U-Nets trained through direct optimisation of posterior objectives, without requiring precomputed reference reconstructions. For linear-Gaussian inverse problems, the framework enables estimation of both the posterior mean and covariance, while extending to nonlinear problems through MAP estimation and a theoretical formulation of the Laplace covariance approximation. We validated the linear approach using convolutional and masking response operators, including varying random masks, and demonstrated nonlinear MAP estimation on log-normal fields. Our results show close agreement with conjugate-gradient-based NIFTy reference solutions, achieving computational speed-ups of over $1000$ at a resolution of $1024 \times 1024$.

Potential directions for future research includes posterior mean estimation for nonlinear problems with asymmetric posteriors, evaluation across additional application domains and response types, and robustness analysis under distribution shifts. Extending the double U-Net architecture could further enable amortised inference across broader families of response operators. 
Overall, our findings highlight the potential of objective-driven neural networks to combine computational efficiency with principled Bayesian reconstruction and uncertainty quantification, making them particularly useful in scientific machine learning, where reliable estimates and meaningful uncertainty assessments are essential.

%% file: sec/acknowledgements.tex
\section*{Acknowledgements}

This research was funded by the Free State of Bavaria, Germany, through the Hightech Agenda Bayern and from the German Federal Ministry of Research, Technology and Space (BMFTR) through the ErUM-IFT2 project (grant 05D25WG1).
T. Ensslin, A. Noebauer and A. P. Schirra acknowledge financial support from BMFTR through the StStG–DZA project (grant 03WSP1746). 
We thank Vincent Eberle for helpful discussions and assistance with NIFTy.


%% file: sec/supplementary_A.tex
\clearpage

\appendix

\setcounter{page}{1}
\maketitlesupplementary

\begin{figure*}[t]
	\centering
	\includegraphics[width=\linewidth]{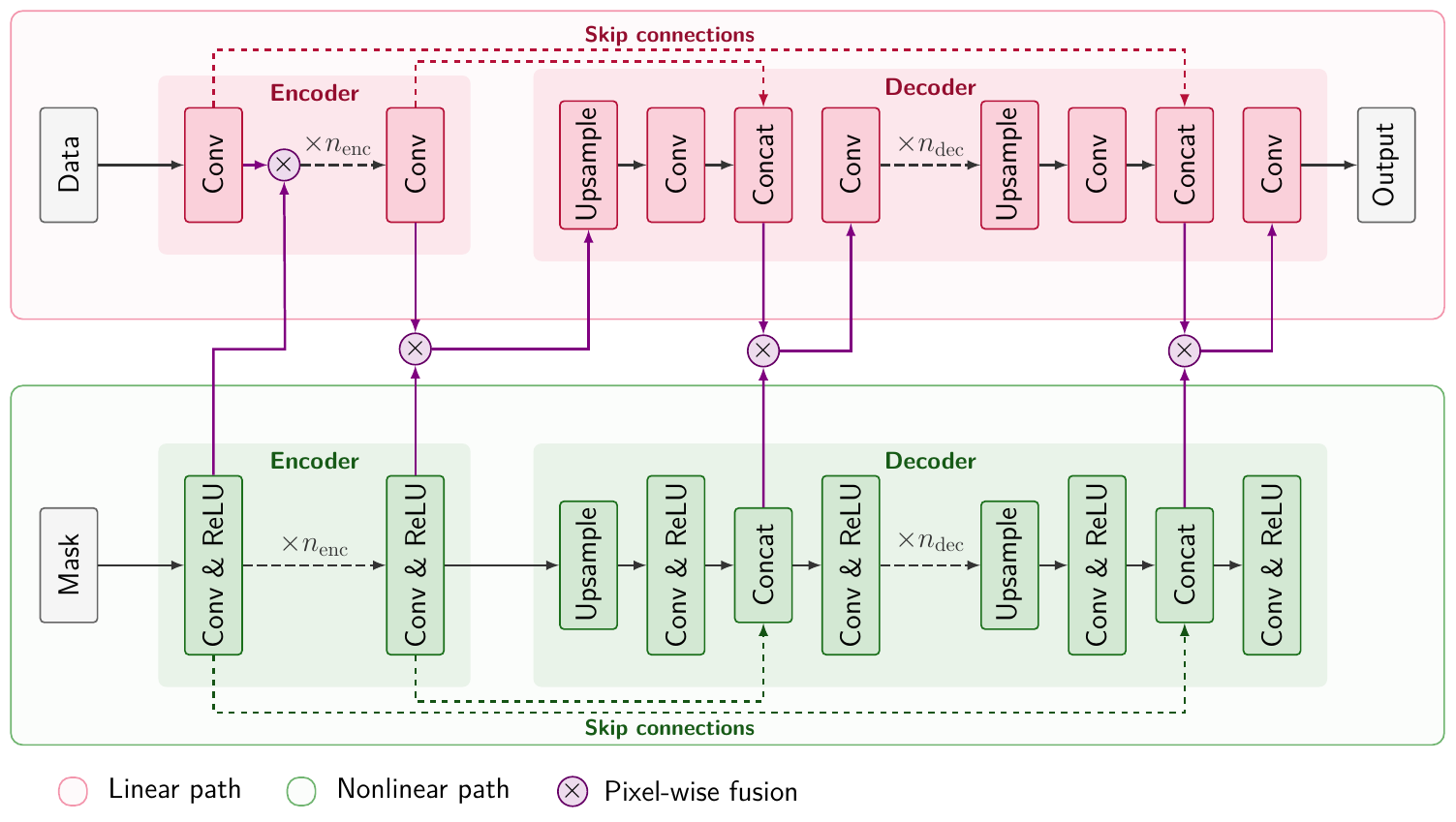}
	
	\caption{U-Net architecture used across experiments, adapted and extended from WienerNet~\cite{Munchmeyer_2019}. For fixed convolutional responses, only the upper linear branch is used. Log-normal MAP estimation employs the same architecture with ReLU activations and biases (not explicitly shown). For varying masks, the nonlinear lower branch processes the mask and modulates the linear upper branch through the highlighted pixel-wise bilinear fusions $\otimes$. The parameters $n_{\mathrm{enc}}$ and $n_{\mathrm{dec}}$ denote the numbers of encoder and decoder blocks, respectively.
	}
	\label{fig:model_architecture}
\end{figure*}

\section{Implementation Details}
\label{sec:app_implementation details}

\subsection{Model architecture}
\label{subsec:app_model_architecture}

We describe U-Net architectures employed to approximate Wiener posterior means, covariance–vector products, and nonlinear MAP estimates. 

Originally introduced for biomedical image segmentation~\cite{Ronneberger_2015}, U-Nets have since also been adopted for image reconstruction tasks~\cite{lehtinen_2018}.
The layers of the encoders and decoders consist of convolutions and up- or downsampling operations, respectively. Skip connections concatenate corresponding encoder and decoder features to preserve spatial information.

For fixed convolutional responses, we employ linear \mbox{U-Nets} without biases or activation functions to approximate the Wiener estimate and posterior covariance–vector products from inputs $d$ and $v$, respectively, since the corresponding operators are inherently linear in their inputs. For log-normal MAP estimation, we use the same architecture with ReLU activations and biases. For varying masks $m$, we adopt a WienerNet-inspired architecture~\cite{Munchmeyer_2019}, where a nonlinear mask-processing branch modulates the linear branch through pixel-wise bilinear fusion. This allows the network to approximate mask-dependent operators $F_W(m)$ and $D(m)$ while preserving linearity in their respective inputs. 
As shown in \Cref{fig:model_architecture}, the fixed-convolution experiments use only the linear upper branch, whereas log-normal MAP estimation employs the same architecture with ReLU activations and biases. Amortised mask-dependent learning employs both branches.

The encoder consists of $n_{\mathrm{enc}}$ convolutions, with a stride of two, each halving the spatial resolution.
Each decoder block uses nearest-neighbour upsampling followed by two stride one convolutions.
All convolutions use circular padding to respect the statistical homogeneity and periodic boundary conditions of the simulated signals, consistent with the NIFTy reference implementation.
Skip connections and, where applicable, mask-conditioned pixel-wise fusions are applied between the decoder convolutions. 
After $n_{\mathrm{dec}}$ decoder blocks, a final convolution produces the output.
For an $n\times n$ input image, we set $n_{\mathrm{enc}}=n_{\mathrm{dec}}=\log_2 n-1$, resulting in six blocks at $128\times128$ pixels and three to nine blocks across the resolution study ($16\times16$ to $1024\times1024$) done in \Cref{subsec:experiment_WF,subsec:Covariance_estimation}.
For fixed-convolution Wiener and covariance estimation, as well as log-normal MAP estimation, we use 20 channels, $5\times5$ convolutional kernels, and a padding width of two pixels for the convolutional building blocks. The mask-conditioned Wiener and covariance models instead use 15 channels, $3\times3$ kernels, and a padding width of one pixel.

The two branches are connected through the operation
\begin{align} \label{eq:pixelwise_multiplication}
	Z^k = \sum_{ij} M_{ij}^k X^i_{\mathrm{lin}} Y^j_{\mathrm{nonlin}} +  \sum_i c_i^k X^i_{\mathrm{lin}},
\end{align}
denoted by $\otimes$ in \Cref{fig:model_architecture}, where $X^i_{\mathrm{lin}}$ and $Y^j_{\mathrm{nonlin}}$ denote feature maps of the linear and nonlinear branches, respectively, and $Z^k$ the fused output feature map. The indices $i,j \in \{1,\ldots,n_{\mathrm{input}}\}$ and $k \in \{1,\ldots,n_{\mathrm{output}}\}$ denote input and output channels, with learnable weights $M_{ij}^k$ and $c_i^k$.
The first term combines both branches through weighted pixel-wise products, whereas the second corresponds to a bias-free $1\times1$ convolution of the linear features.
Since the nonlinear features depend only on the mask, the network remains linear in its data input for any given mask, while allowing nonlinear dependence on the mask itself.

\paragraph{Loss computation}
To retain automatic differentiation in PyTorch, we implement the posterior and uncertainty loss directly using differentiable PyTorch operations.
For masked responses, we follow the loss formulation of~\cite{Munchmeyer_2019}.
With the assumption of white noise $N = \sigma_n^2 \mathbbm{1}$, we use pixel-wise division by $\sigma_n^2$.
Further, we define the auxiliary variable
\begin{align}\label{eq:R_precise_experiments}
	\tilde{y} = Ry =
	\begin{cases}
		y & \mathrm{if } R = \mathbbm{1}, \\
		m \odot y  & \text{if } R = M_m, \\
		(h \ast y)  & \text{if } R = H_h,
	\end{cases}
\end{align}
where $M_m$ denotes the element-wise multiplication operator with mask $m$, and $H_h$ the convolution with point-spread function $h$, as defined in \Cref{sec:data}.
For log-normal MAP estimation, the predicted observation is instead computed as $\tilde{y}=R(e^y)$, with $R$ from \eqref{eq:R_precise_experiments}.
The corresponding loss term then changes to
\begin{align}\label{eq:first_loss_term_precise}
	\frac{1}{2} (Ry-d)^\top N^{-1} (Ry-d) 
	= \frac{1}{2}  \sum_{i= 1}^{n_{\mathrm{pix}}} \frac{(\tilde{y}_i - d_i)^2}{\sigma_n^2}.
\end{align}
Since the signal covariance is diagonal in Fourier space, represented by the power spectrum \eqref{eq:power_spectrum}, we evaluate
\begin{align}\label{eq:second_loss_term_precise}
	\frac{1}{2} y^\top S^{-1} y
	= \frac{1}{2}\sum_{k} \frac{ \lvert \hat{y}_k \rvert ^2}{P_k},
\end{align}
where $\hat{y}$ is the Fourier transformed network output.
Combining both \eqref{eq:first_loss_term_precise} and \eqref{eq:second_loss_term_precise}, the posterior loss \eqref{eq:loss_posterior} becomes
\begin{align}\label{eq:loss_posterior_computation}
	\mathcal{L}_\text{MAP}(d,y) = \frac{1}{2}  \sum_{i= 1}^{n_{\mathrm{pix}}} \frac{(\tilde{y}_i - d_i)^2}{\sigma_n^2} + \frac{1}{2}\sum_{k} \frac{\lvert \hat{y}_k \rvert^2}{P_k}.
\end{align}

Similarly, the posterior covariance loss \eqref{eq:loss_covariance}
can be evaluated in the linear-Gaussian setting as
\begin{align}
	\mathcal{L}_\mathrm{Cov}(v,y) 
	&= \sum_{i= 1}^{n_{\mathrm{pix}}} \left (\frac{\tilde{y}_i^2}{2 \sigma_n^2} - v_i y_i \right ) + \frac{1}{2}\sum_{k} \frac{\lvert\hat{y}_k\rvert^2 }{P_k},
\end{align}
where $v$ denotes the network input and $y$ its prediction
of the covariance--vector product $Dv$, with
$\tilde{y}=Ry$ as defined in \eqref{eq:R_precise_experiments}.

\subsection{Training Configurations}
\label{subsec:app_training_configurations}

All models were trained for 250 epochs using a 90 to 10 training-validation split and the Adam optimiser. 
Batch sizes of 16 were used for WF and MAP estimation, and 32 for posterior covariance estimation. The initial learning rates were $10^{-4}$ for WF and MAP estimation and $5\times10^{-4}$ for covariance estimation. 
The learning rate was halved after 20 epochs without improvement in the validation loss, down to a minimum of $10^{-6}$.
Fixed random seeds were used during preliminary experiments, whereas the final training runs employed randomly sampled seeds.

For the $128\times128$ experiments, the convolutional and MAP models comprised 201,320 trainable parameters each, compared to 162,630 for the random-mask model.
Within these experiments the complete datasets were loaded into GPU memory. In the resolution studies however, lazy loading with eight workers was employed whenever twice the estimated dataset size exceeded $90\%$ of the available GPU memory.
Automatic mixed precision (AMP) was enabled for the resolution studies, whereas the standalone $128\times128$ experiments used FP32.
For the latter, training required approximately 50 minutes for the convolutional and MAP models and 100 minutes for the random-mask model.
Training time and model size increased with resolution, reaching approximately 33 hours and 320,000 trainable parameters at $1024\times1024$.

\subsection{Evaluation and Hardware Setup}
\label{subsec:app_evaluation_hardware_setup}

\begin{table*}[t]
	\caption{Image-space reconstruction metrics in masked and unmasked regions, reported as mean $\pm$ SEM over the test set.}
	\label{tab:masked_unmasked_evaluation_metrics}
	\centering
	\begin{tabular}{
			l
			r@{\,$\pm$\,}l
			r@{\,$\pm$\,}l
			r@{\,$\pm$\,}l
		}
		\toprule
		Metric
		& \multicolumn{2}{c}{Model vs. GT}
		& \multicolumn{2}{c}{NIFTy vs. GT}
		& \multicolumn{2}{c}{Model vs. NIFTy} \\
		\midrule
		
		RMSE (masked)
		& $(4.2$ & $0.4) \times 10^{-3}$
		& $(4.2$ & $0.4) \times 10^{-3}$
		& $(0.27$ & $0.03) \times 10^{-3}$ \\
		
		RMSE (unmasked)
		& $(6.17$ & $0.02) \times 10^{-3}$
		& $(6.17$ & $0.02) \times 10^{-3}$
		& $(0.20$ & $0.01) \times 10^{-3}$ \\
		
		\addlinespace
		
		PSNR (masked)
		& $36.9$ & $0.9$
		& $36.9$ & $0.9$
		& $60.3$ & $1.0$ \\
		
		PSNR (unmasked)
		& $33.38$ & $0.08$
		& $33.38$ & $0.08$
		& $65.7$ & $0.7$ \\
		
		\addlinespace
		
		SSIM (masked)
		& $0.9926$ & $0.0008$
		& $0.9926$ & $0.0008$
		& $0.99981$ & $0.00005$ \\
		
		SSIM (unmasked)
		& $0.98548$ & $0.00009$
		& $0.98549$ & $0.00009$
		& $0.999981$ & $0.000002$ \\
		
		\bottomrule
	\end{tabular}
\end{table*}

\begin{figure}[t]
	\centering
	\begin{subfigure}{0.49\linewidth}
		\makebox[\linewidth][l]{%
			\hspace*{0.45\linewidth}%
			\makebox[0pt][c]{\footnotesize Data}%
		}
		\includegraphics[width=\linewidth]{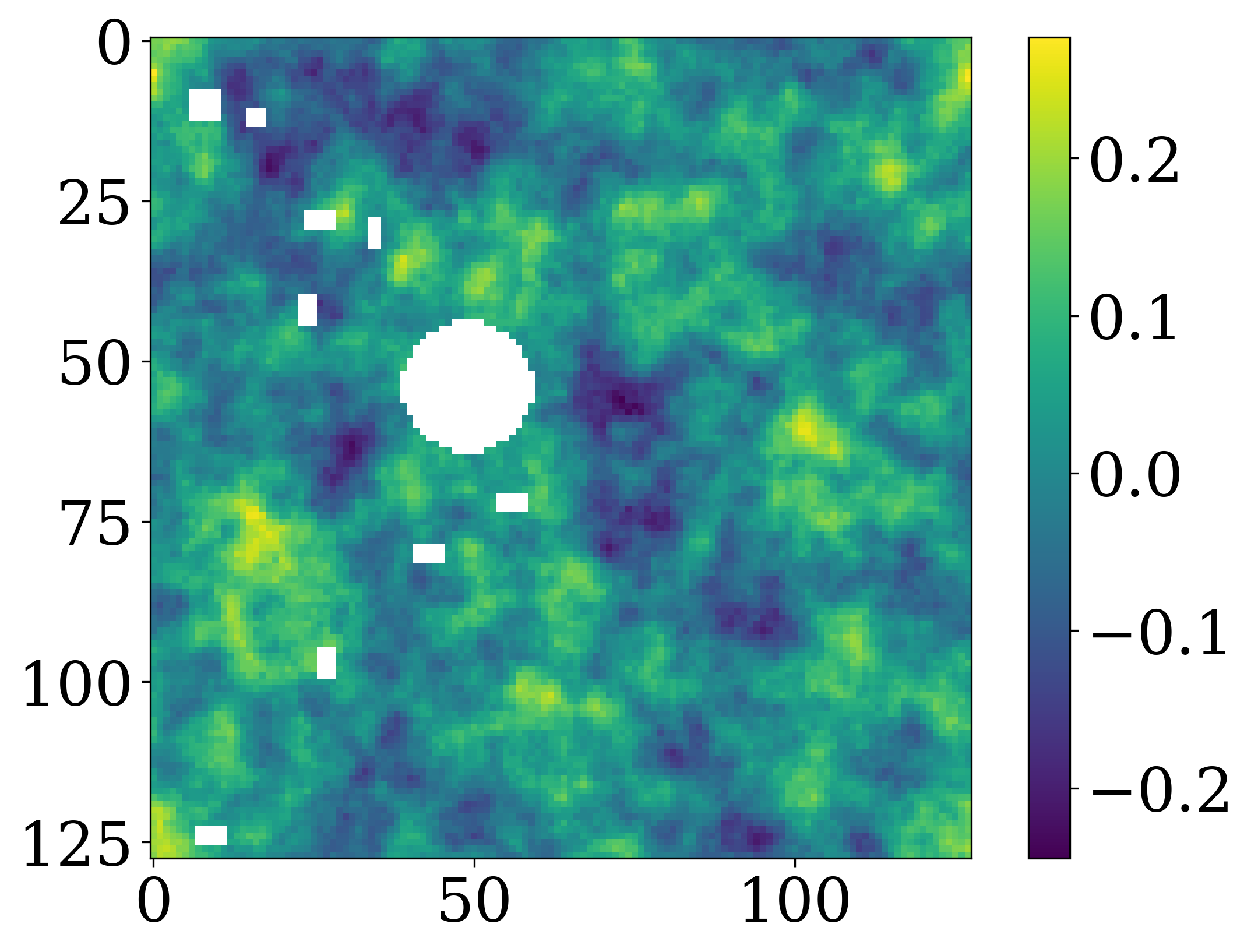}
		\label{subfig:mask_random_WF_data}
	\end{subfigure}
	\hfill
	\begin{subfigure}{0.49\linewidth}
		\makebox[\linewidth][l]{%
			\hspace*{0.45\linewidth}%
			\makebox[0pt][c]{\footnotesize Ground truth}%
		}
		\includegraphics[width=\linewidth]{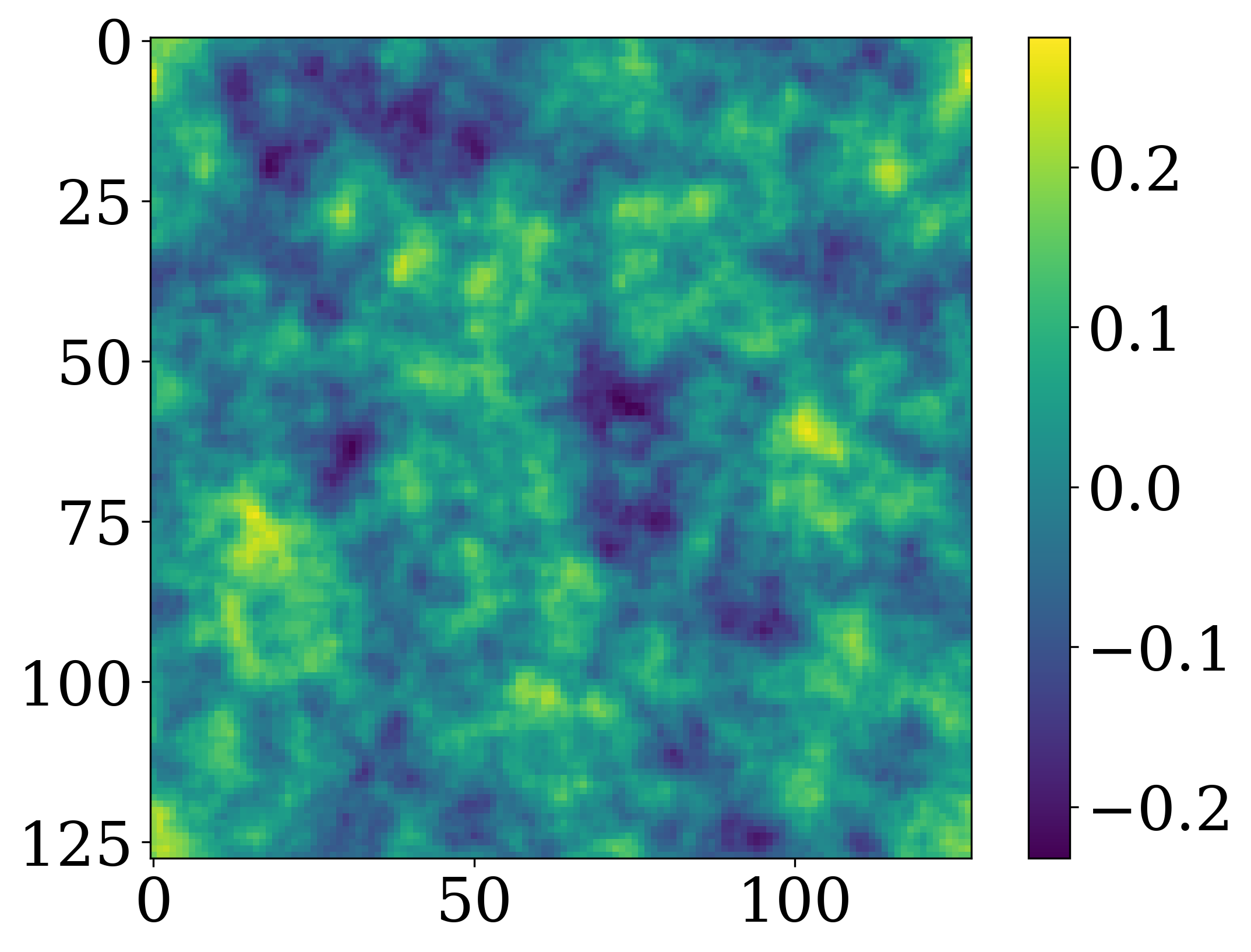}
		\label{subfig:mask_random_WF_signal}
	\end{subfigure}
	
	\par
	\vspace{-8pt}
	
	\begin{subfigure}{0.49\linewidth}
		\makebox[\linewidth][l]{
			\hspace*{0.45\linewidth}
			\makebox[0pt][c]{\footnotesize Model}
		}
		\includegraphics[width=\linewidth]{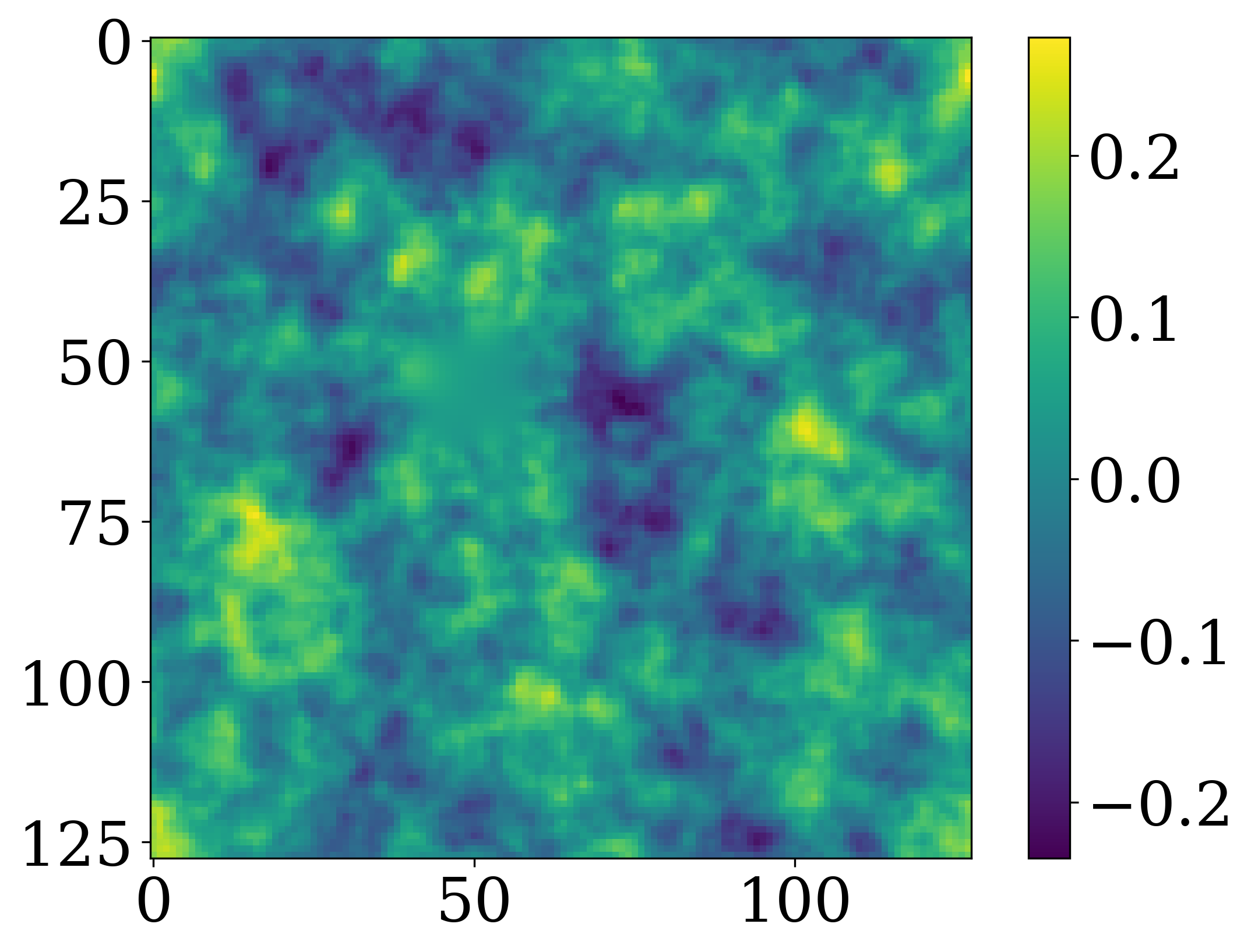}
		\label{subfig:mask_random_WF_model}
	\end{subfigure}
	\hfill
	\begin{subfigure}{0.49\linewidth}
		\makebox[\linewidth][l]{%
			\hspace*{0.45\linewidth}%
			\makebox[0pt][c]{\footnotesize NIFTy}%
		}
		\includegraphics[width=\linewidth]{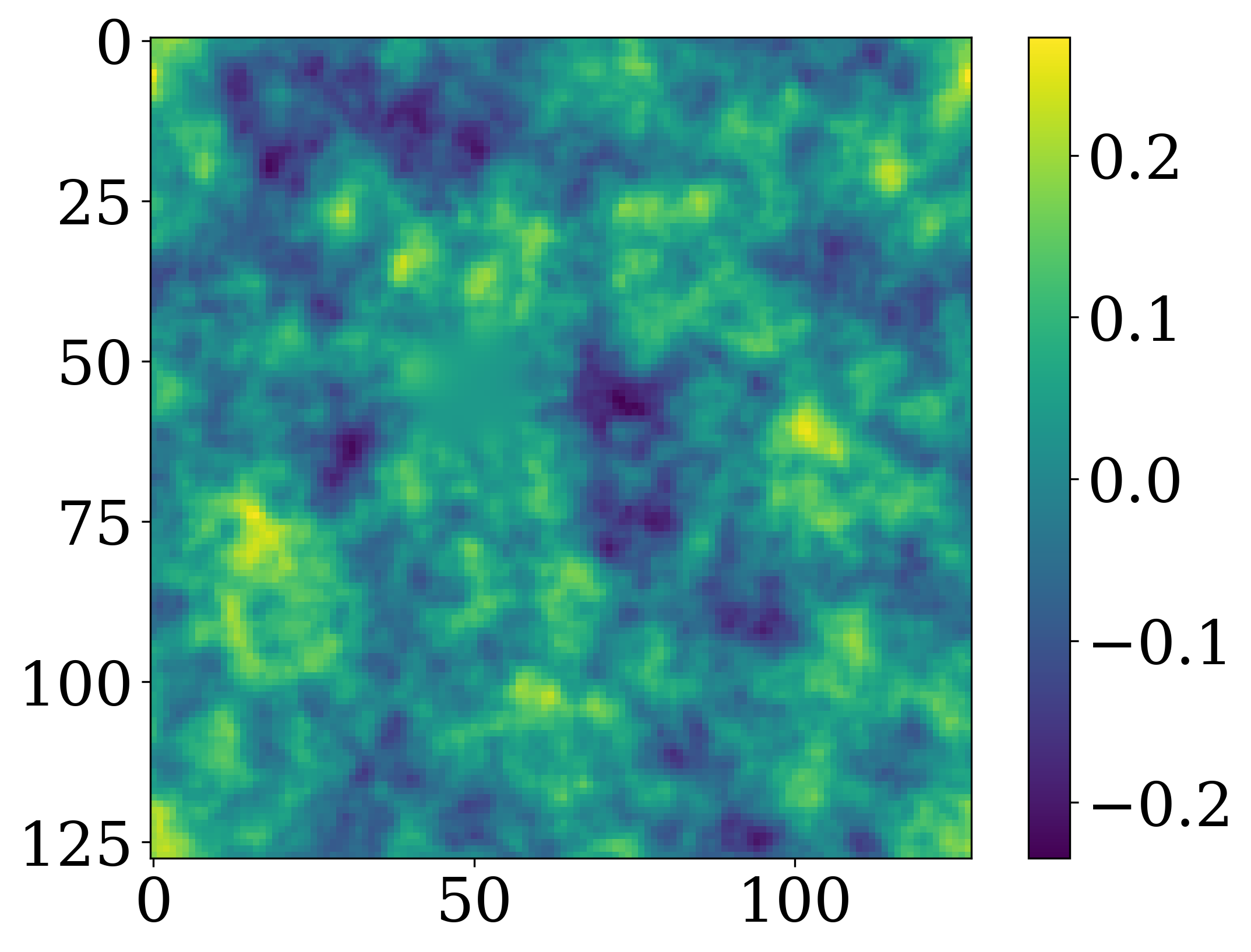}
		\label{subfig:mask_random_WF_NIFTy}
	\end{subfigure}
	\caption{
		Comparison of randomly masked and noisy data, ground truth, and Wiener posterior mean reconstructions by our model and NIFTy. One randomly selected example from 100 test images, containing one large mask.
	}
	\label{fig:mask_random_WF_reconstruction_example}
\end{figure}
\begin{figure}[t]
	\centering
	\begin{subfigure}{0.49\linewidth}
		\makebox[\linewidth][l]{%
			\hspace*{0.45\linewidth}%
			\makebox[0pt][c]{\footnotesize NIFTy-to-GT}%
		}
		\includegraphics[width=\linewidth]{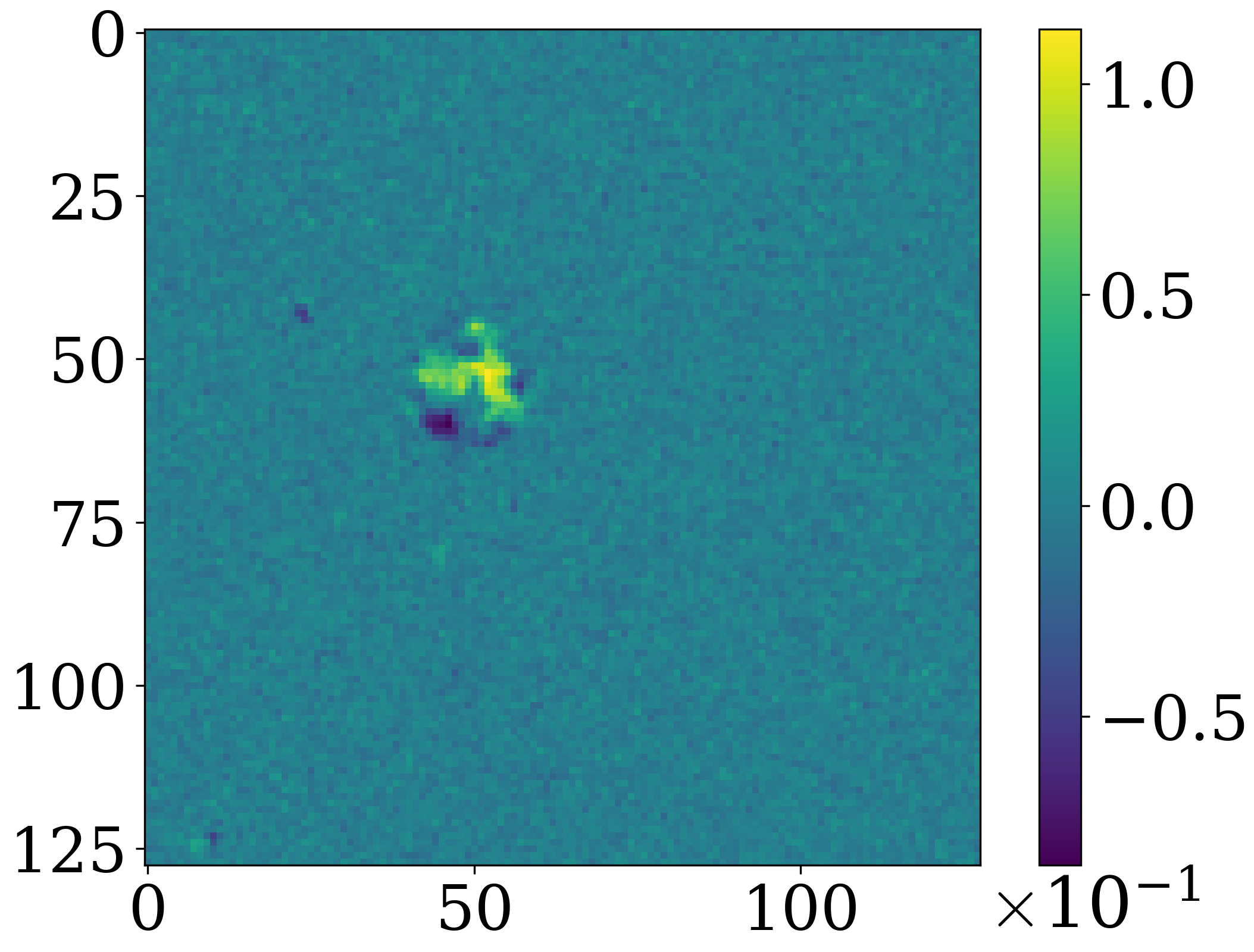}
		\label{subfig:mask_random_WF_residual_NIFTy_signal}
	\end{subfigure}
	\hfill
	\begin{subfigure}{0.49\linewidth}
		\makebox[\linewidth][l]{%
			\hspace*{0.45\linewidth}%
			\makebox[0pt][c]{\footnotesize Model-to-GT}%
		}
		\includegraphics[width=\linewidth]{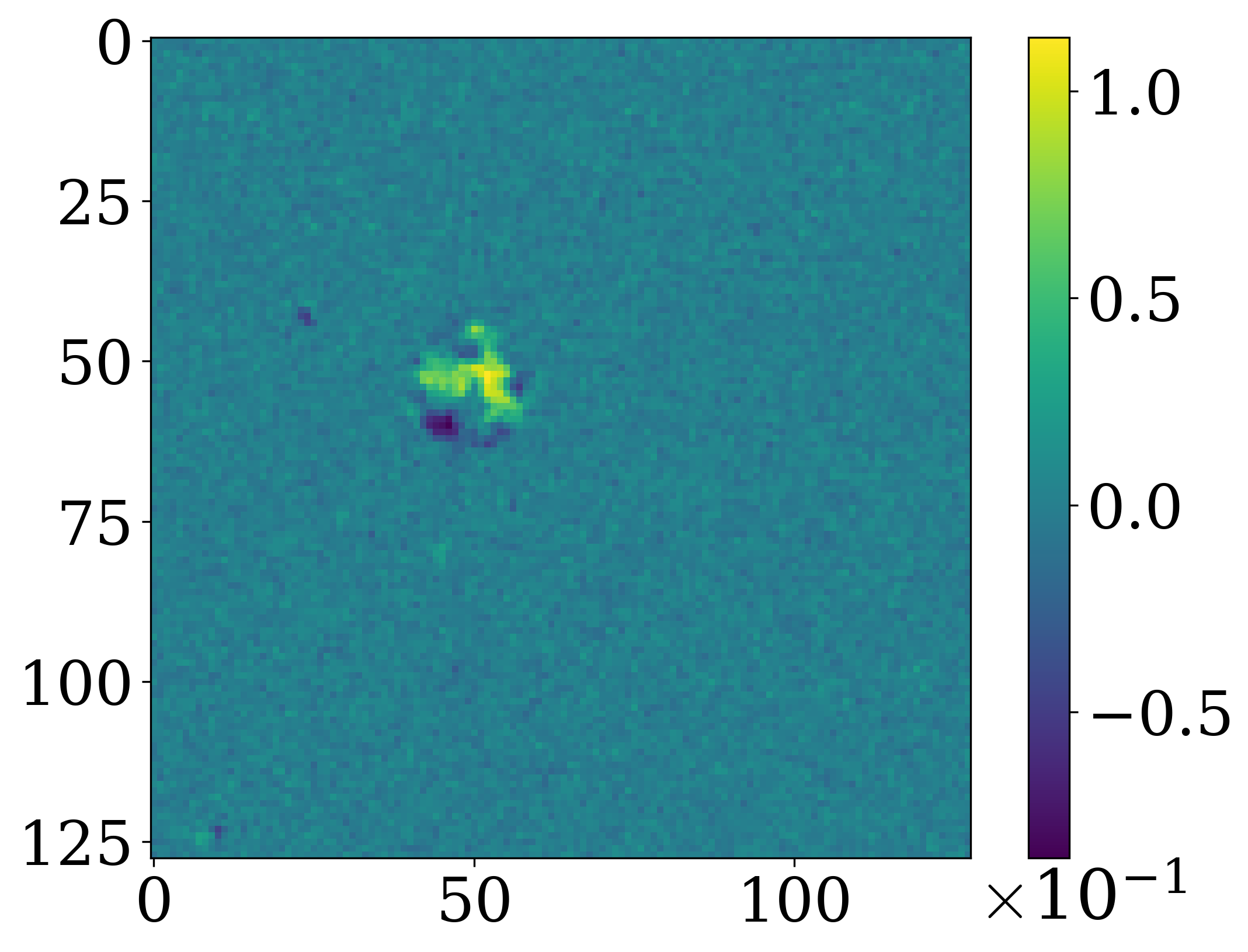}
		\label{subfig:mask_random_WF_residual_model_signal}
	\end{subfigure}
	
	\par
	\vspace{-8pt}
	
	\begin{subfigure}{0.49\linewidth}
		\makebox[\linewidth][l]{%
			\hspace*{0.45\linewidth}%
			\makebox[0pt][c]{\footnotesize Model-to-NIFTy}%
		}
		\includegraphics[width=\linewidth]{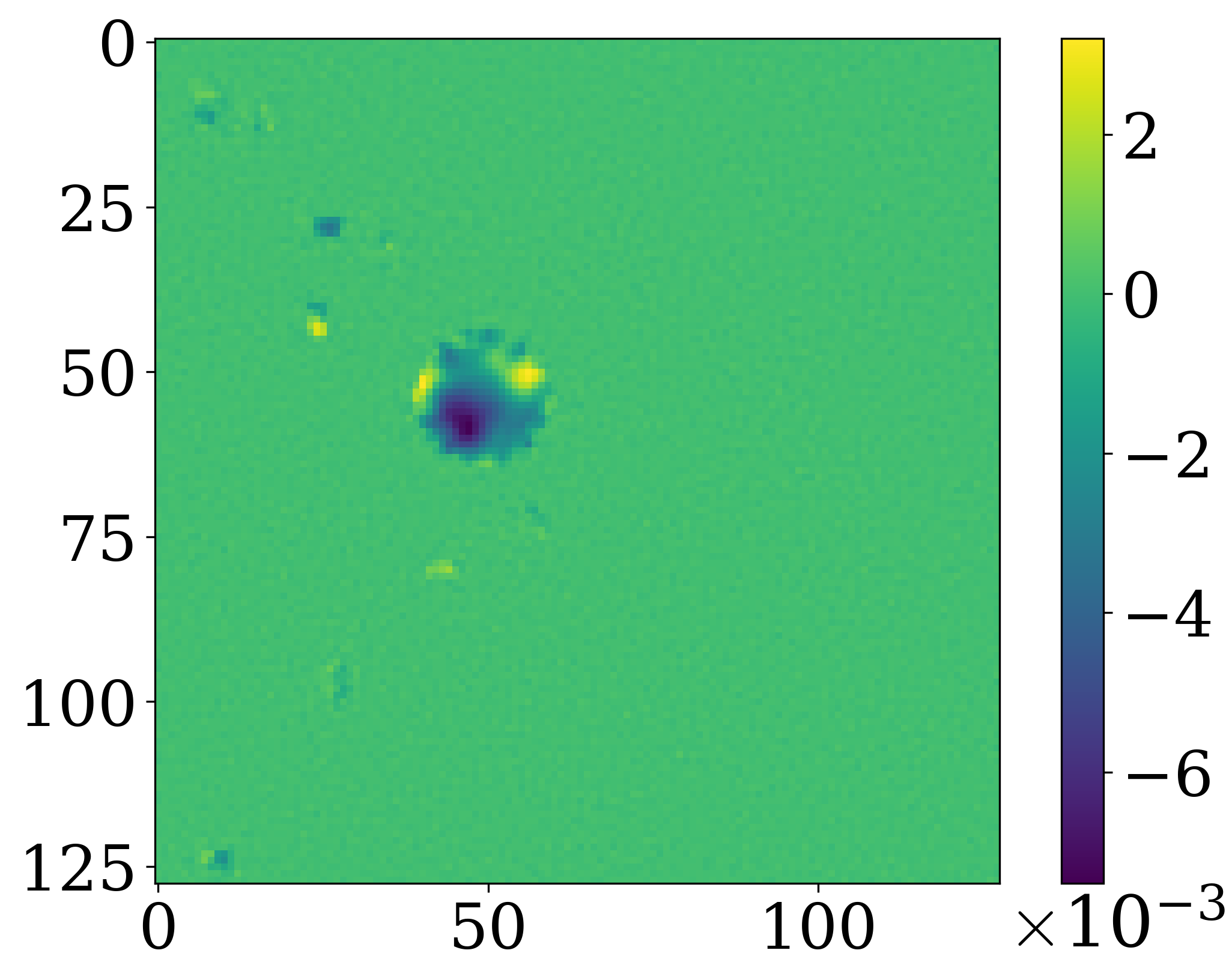}
		\label{subfig:mask_random_WF_residual_model_NIFTy}
	\end{subfigure}
	
	\caption{
		Reconstruction residuals of the model and NIFTy relative to the ground-truth signal, together with their mutual difference.
	}
	\label{fig:mask_random_WF_residuals}
\end{figure}

Reference WF reconstructions and posterior covariance-vector products were computed using NIFTy with a relative gradient-norm tolerance of $10^{-10}$. 
Numerical consistency was verified for both WF reconstructions and posterior covariance-vector products. For the latter, applying the CG approximation $D$ to the precision-operator product $D^{-1}v$ yielded residuals $\lVert D(D^{-1}v)-v \rVert_2$ of approximately $10^{-8}$.
For MAP estimation, a relative energy-change tolerance of $10^{-8}$ was used.

Power spectra and cross-correlations were radially averaged by grouping Fourier modes according to their wavenumber magnitudes. 
The radial wave numbers $k = \sqrt{k_x^2+k_y^2}$ were partitioned for power spectra and cross-correlations into 200 and 75 quantile-based bins, respectively. The spectral values were then averaged over all Fourier modes within each bin.
Only the real component of the radially averaged cross-spectrum was considered in \eqref{eq:spectral_cross_correlation}, as imaginary contributions cancel under radial averaging up to numerical precision.

All experiments were conducted using PyTorch 2.9.1, CUDA 12.8, cuDNN 9.10.2, and NIFTy 9.10 on a virtualised Intel Xeon Platinum 8470Q CPU with 12 vCPUs, 24 GB RAM, and a virtualised NVIDIA L40S GPU with 16 GB of its 48 GB VRAM allocated (driver 580.126.09).
For the GPU runtime measurements in the resolution studies, CUDA synchronisation was performed before and after inference to ensure accurate timing.

%% file: sec/supplementary_B.tex
\begin{figure*}[t]
	\centering
		\includegraphics[width=0.49\linewidth]{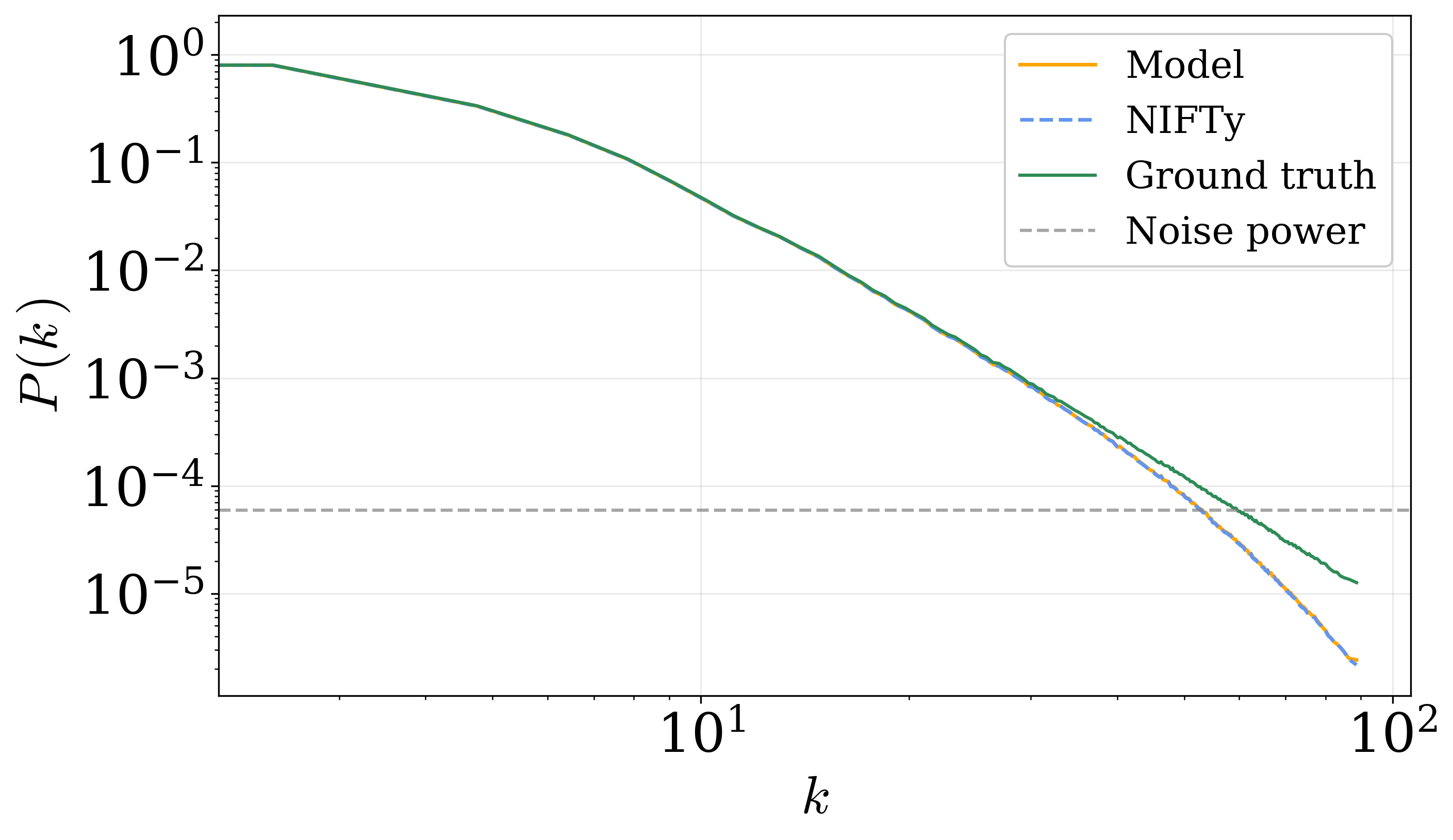}
	%
	\hfill
	%
		\includegraphics[width=0.49\linewidth]{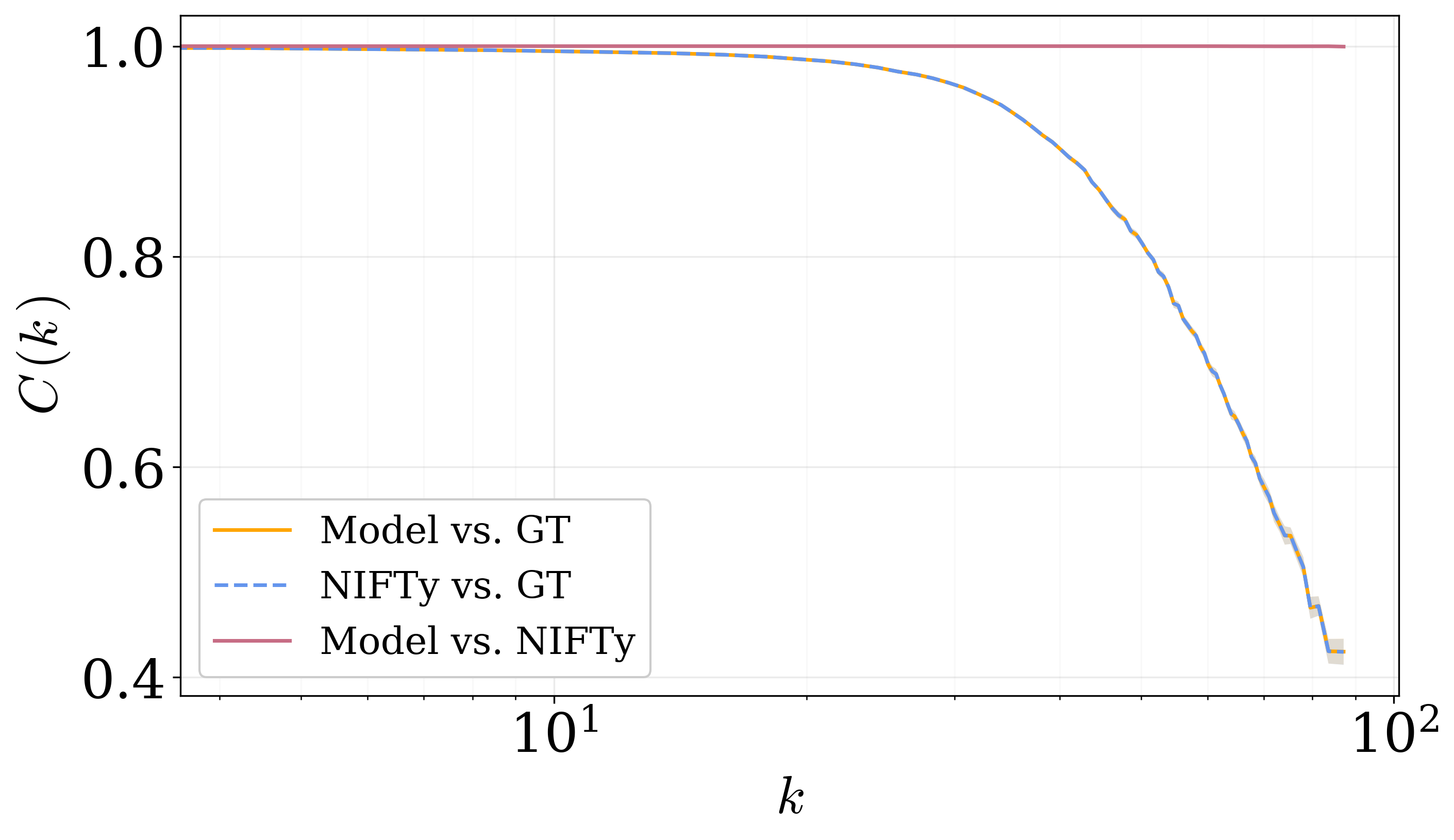}
	\caption{Fourier-space comparison of the model and NIFTy posterior mean reconstructions for random mask response operators, showing power spectra (left) and spectral cross-correlations (right). All spectra and spectral cross-correlations are averaged over 100 test images with independently sampled masks.}
	\label{fig:mask_random_fourier_plots}
\end{figure*}

\section{Amortised Inference with Random Masks}
\label{sec:app_amortised_mask_experiment}

We use the two-pathed network shown in~\Cref{fig:model_architecture}  to approximate the Wiener posterior mean and posterior covariance-vector products for randomly sampled masking operators, as described in~\Cref{sec:data}. As in the previous experiments, we compare our results with NIFTy-based reference solutions obtained using CG.

\subsection{Wiener Filter estimation}
\label{subsec:app_amortised_mask_experiment_WF}

\Cref{tab:masked_unmasked_evaluation_metrics} presents image-space reconstruction metrics separately for masked and unmasked regions.
The model and NIFTy achieve nearly identical reconstruction accuracy relative to the ground truth in both masked and unmasked regions.
Agreement between the model and NIFTy is higher in unmasked regions, with a PSNR of $(65.7\pm0.7)$ dB and an SSIM of $0.9999$, compared with $(60.3\pm1.0)$ dB and $0.9998$ in masked regions.
As shown in \Cref{fig:mask_random_WF_reconstruction_example}, the model and NIFTy reconstructions are visually almost indistinguishable.
Within masked regions, the absence of direct observations results in blurred reconstructions, whereas both methods closely recover the ground-truth structure in unmasked regions.
The residuals in \Cref{fig:mask_random_WF_residuals} show predominantly noise-like differences relative to the ground truth in unmasked regions, whereas structured residuals are visible within the masks, where the Wiener reconstruction relies more strongly on prior information and neighbouring observations.
Small structured differences between the model and NIFTy are visible around the masked regions, but remain low in amplitude.
The power spectra of the model and NIFTy reconstructions on the left of \Cref{fig:mask_random_fourier_plots} closely overlap across the evaluated wave numbers. Both deviate from the ground-truth power, even in regions where the signal power exceeds the noise power, consistent with the behaviour discussed in \Cref{subsec:experiment_WF}.
The model-to-NIFTy spectral cross-correlation on the right of \Cref{fig:mask_random_fourier_plots} remains close to unity across all evaluated wave numbers.
The cross-correlations of the reconstructions with the ground truth exhibit a similar decline at higher wave numbers, coherent with the observations in \Cref{subsec:MAP_estimation}.

For the illustrated test sample, the model achieves a single-image speed-up of $(239.4\pm1.8)$ over NIFTy when both methods run on GPU, decreasing to $(114.7\pm0.4)$ when NIFTy runs on CPU.
Batched inference over the full test set achieves a throughput speed-up of $(521\pm16)$.
Since the mask configuration affects the difficulty of the linear system, single-image speed-ups vary substantially between samples, particularly for masks covering only a small fraction of the image.
The NIFTy timings exclude the per-mask setup overhead, making the reported speed-ups conservative with respect to end-to-end execution time.

\subsection{Posterior Covariance Estimation}
\label{subsec:app_amortised_mask_experiment_Uncertainty}

\begin{table}[b]
	\caption{
		Model-to-NIFTy agreement for posterior correlation maps associated with nine spatially distributed reference pixels and one reference pixel inside a masked region. Results are reported as mean ± SEM over the test set.
	}
	\label{tab:mask_random_Uncertainty_evaluation_metrics}
	\centering
	\begin{tabular}{
			l
			r@{\,$\pm$\,}l
			r@{\,$\pm$\,}l
		}
		\toprule
		Metric
		& \multicolumn{2}{c}{Distributed pixels}
		& \multicolumn{2}{c}{Masked pixel} \\
		\midrule
		
		RMSE 
		& $(28.4$ & $0.8) \times 10^{-5}$
		& $(69$ & $7) \times 10^{-5}$ \\

		PSNR 
		& $71.2$ & $0.2$
		& $64.3$ & $0.3$  \\
		
		SSIM 
		& $0.99995$ & $0.00001$
		& $0.9998$ & $0.0002$ \\
		\bottomrule
	\end{tabular}	
\end{table}

\begin{figure}[t]
	\centering
	
	 \begin{tabular}{@{}ccc@{}}
		
		& \begin{minipage}{0.45\linewidth}
			\makebox[\linewidth][l]{%
				\hspace*{0.45\linewidth}%
				\makebox[0pt][c]{\footnotesize Distributed Pixels}%
			}
		\end{minipage}
		& \begin{minipage}{0.45\linewidth}
			\makebox[\linewidth][l]{%
				\hspace*{0.45\linewidth}%
				\makebox[0pt][c]{\footnotesize Masked Pixel}%
			}
		\end{minipage} 
		\\
		
		\raisebox{\dimexpr+1.5\height+0.02\linewidth\relax}{%
			\rotatebox{90}{\footnotesize Model}%
		}
		&
		\begin{subfigure}{0.47\linewidth}
		\includegraphics[width=\linewidth]{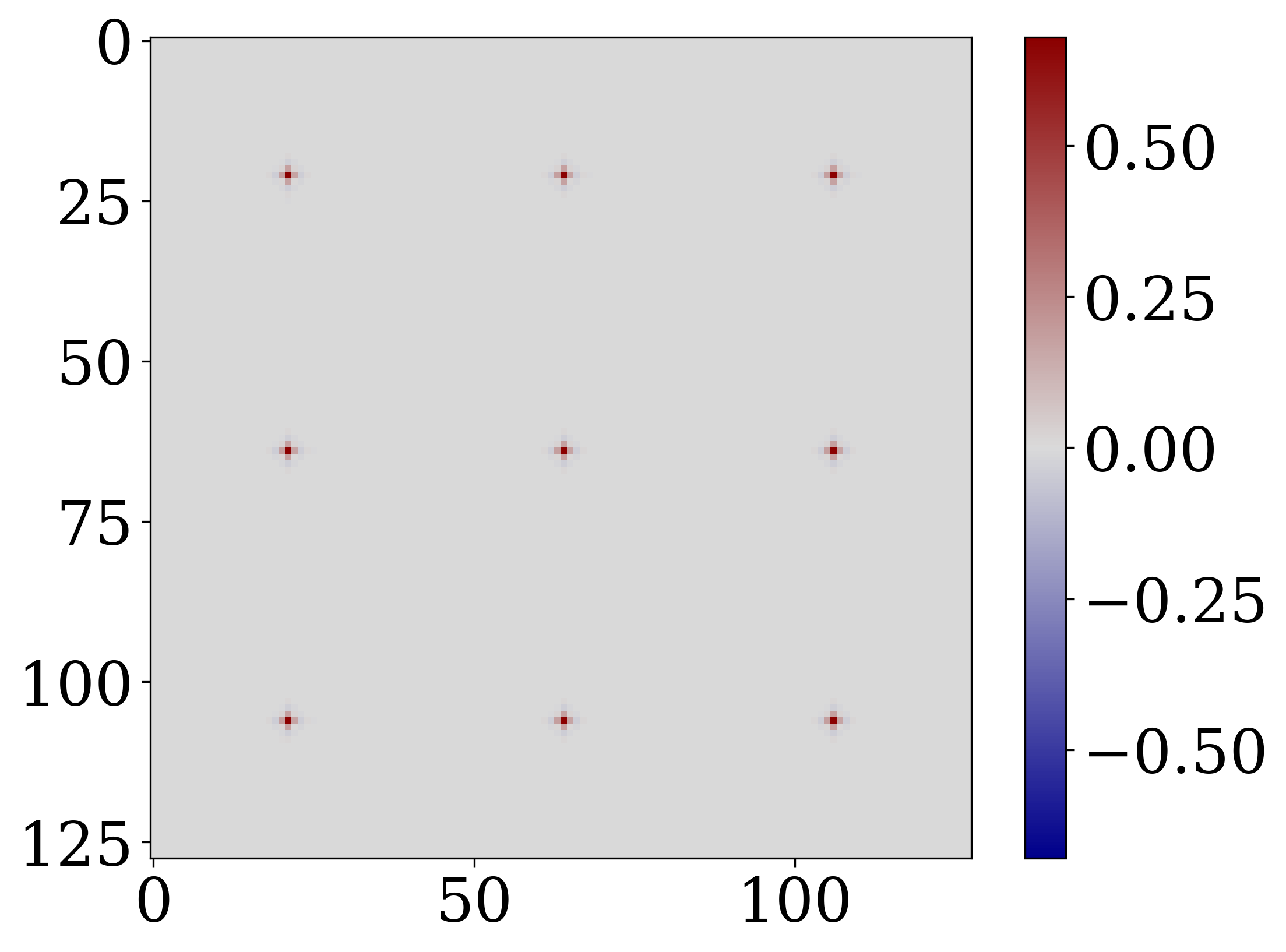}
		\end{subfigure}
		&
		\begin{subfigure}{0.47\linewidth}
			\includegraphics[width=\linewidth]{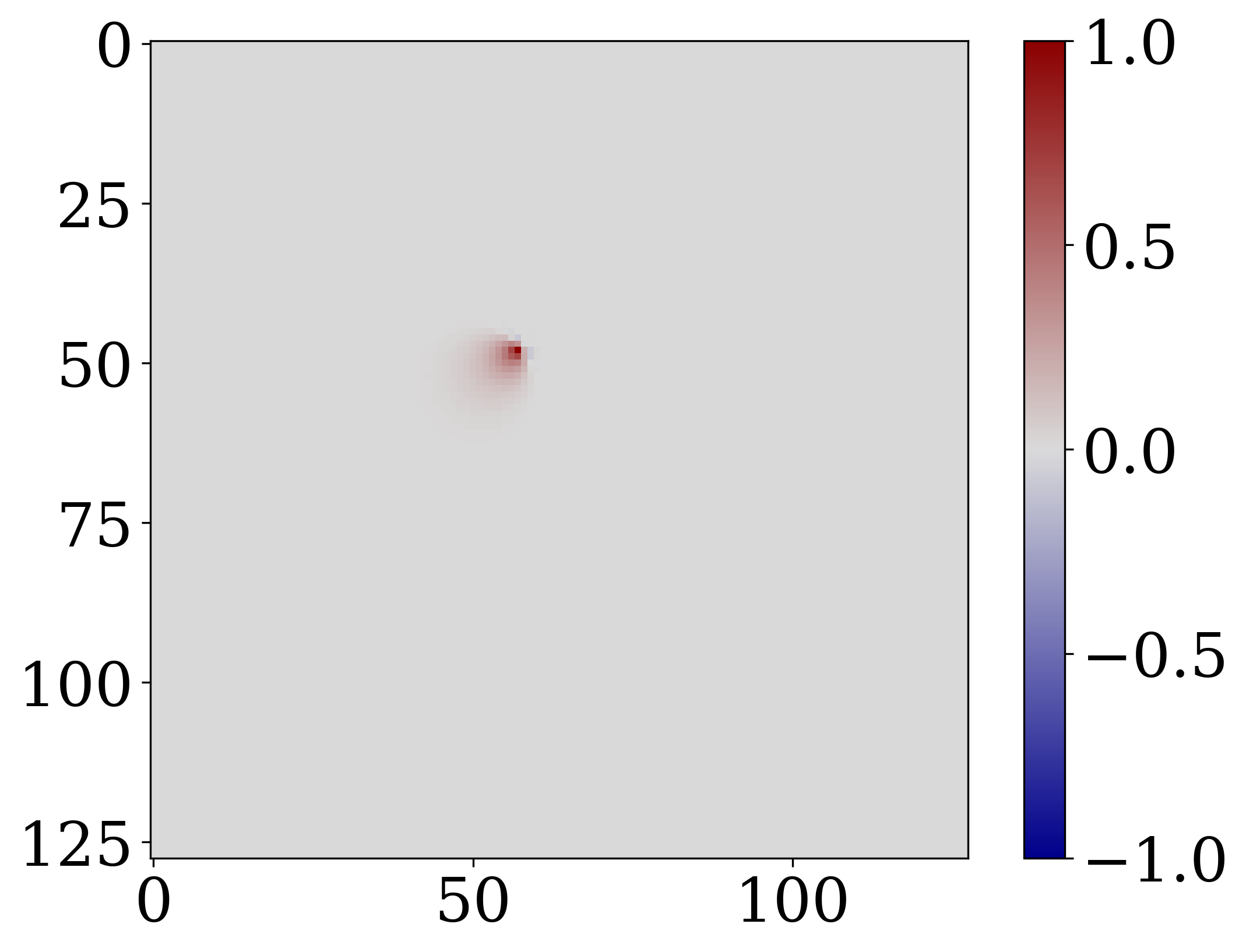}
		\end{subfigure}
		\\

		\raisebox{\dimexpr+1.5\height+0.02\linewidth\relax}{%
			\rotatebox{90}{\footnotesize NIFTy}%
		}
		&
		\begin{subfigure}{0.47\linewidth}
			\includegraphics[width=\linewidth]{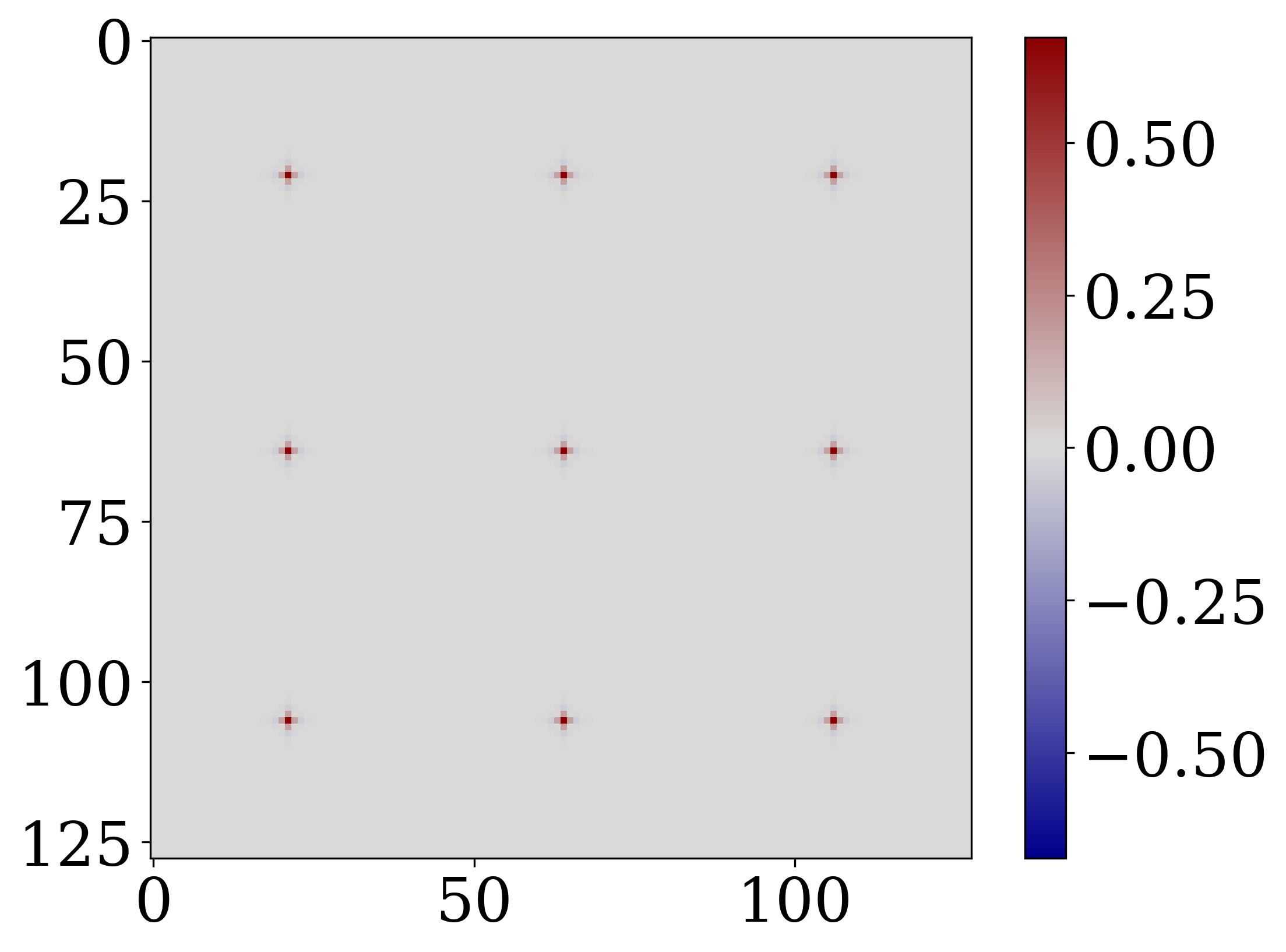}
		\end{subfigure}
		&
		\begin{subfigure}{0.47\linewidth}
			\includegraphics[width=\linewidth]{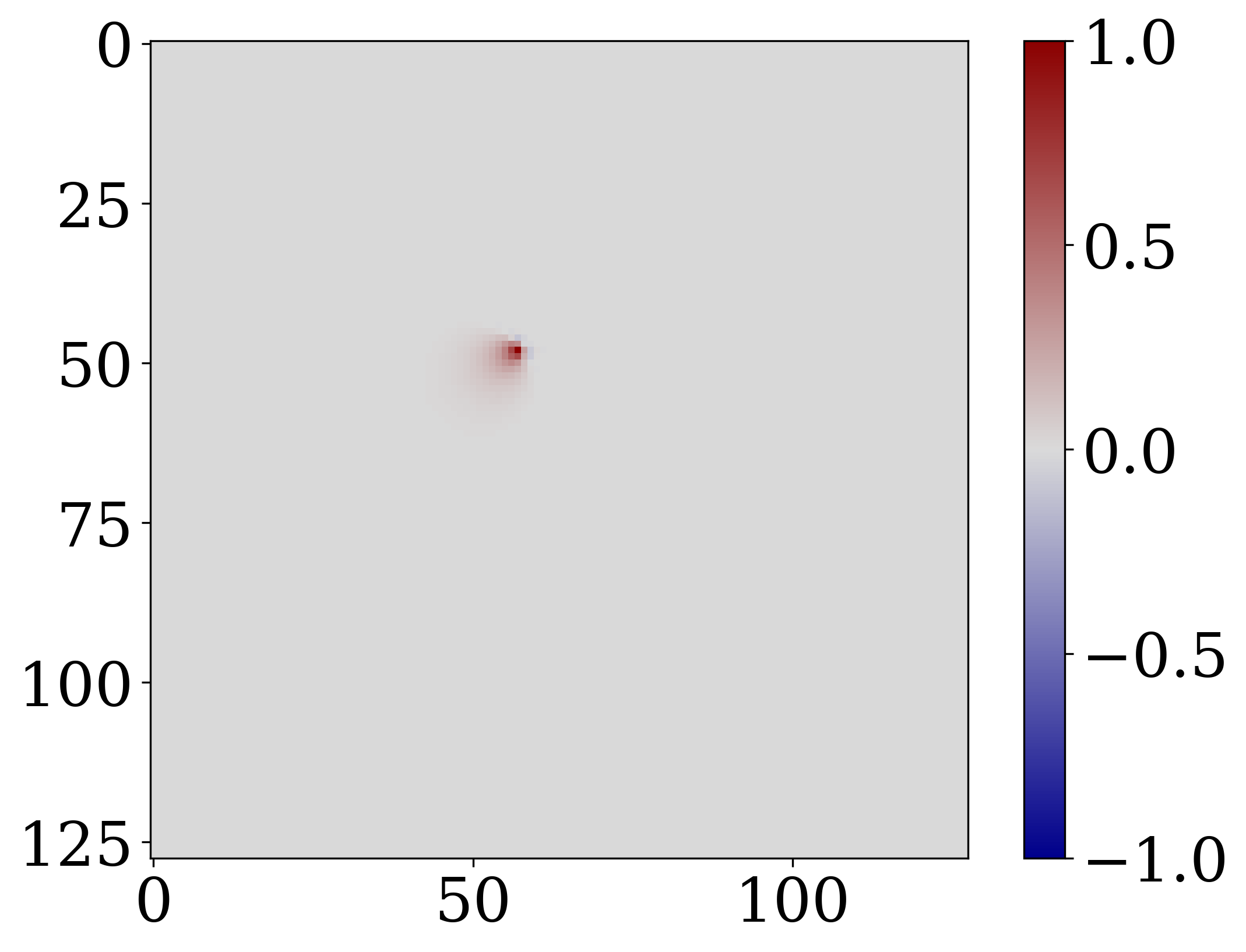}
		\end{subfigure}
		\\

		\raisebox{\dimexpr+0.9\height+0.02\linewidth\relax}{%
			\rotatebox{90}{\footnotesize Residuals}%
		}
		&
		\begin{subfigure}[t]{0.47\linewidth}
			\includegraphics[width=\linewidth]{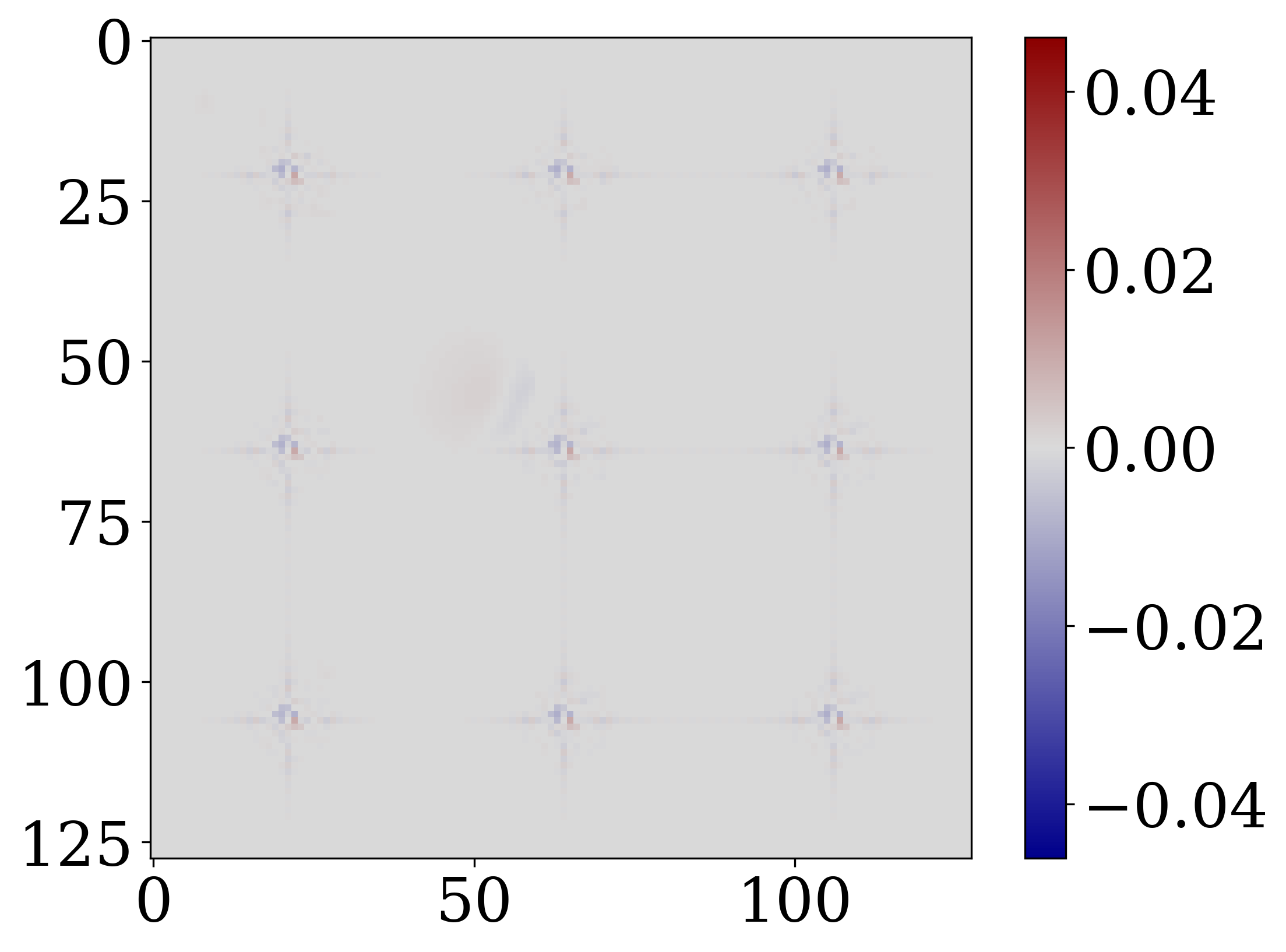}
		\end{subfigure}	
		&
		\begin{subfigure}[t]{0.47\linewidth}
			\includegraphics[width=0.98\linewidth]{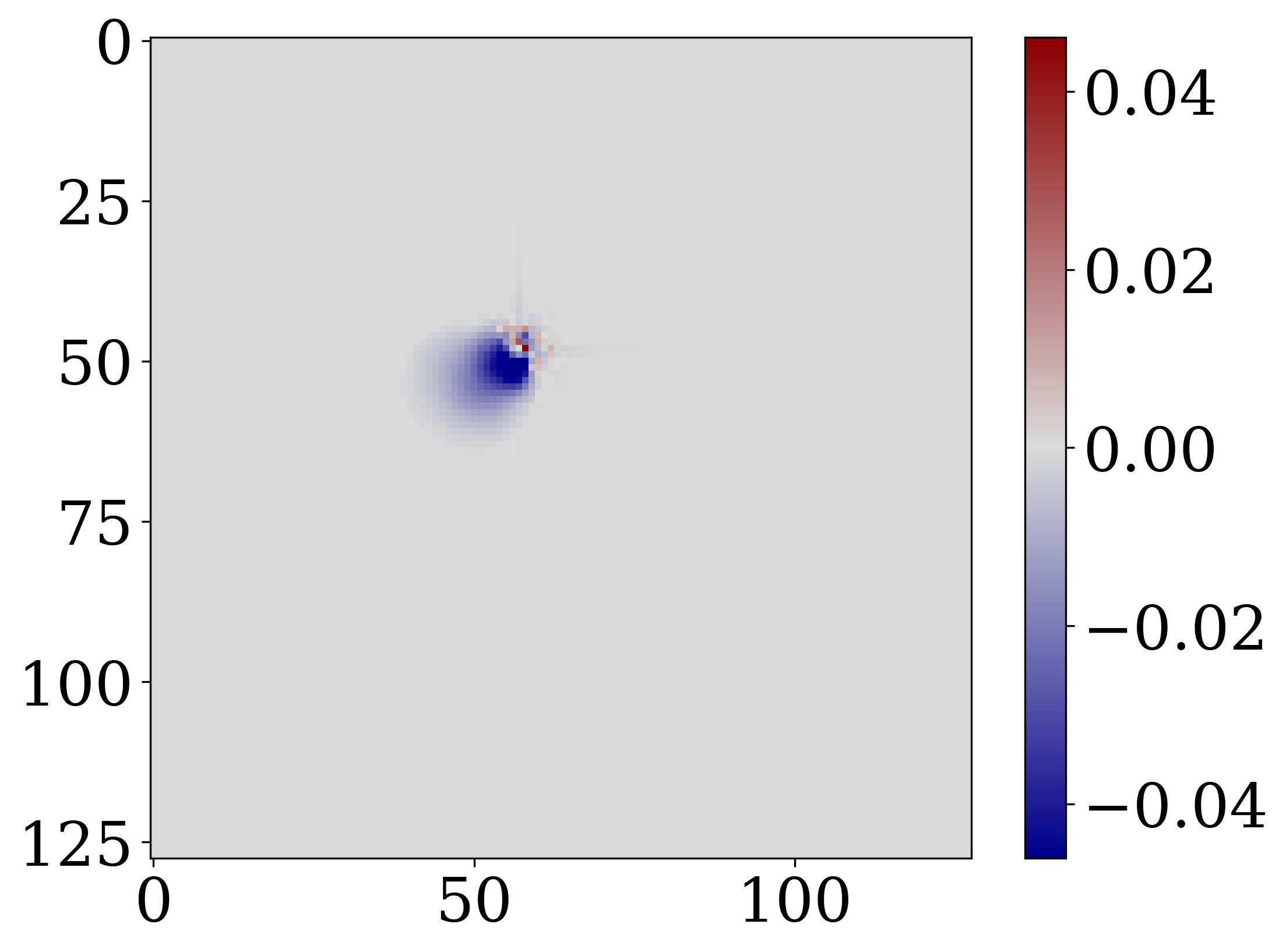}
		\end{subfigure}

	\end{tabular}
	\caption{
		Posterior correlation maps associated with nine spatially distributed reference pixels and one reference pixel inside a masked region, comparing the model and NIFTy estimates and their residuals.
	}
	\label{fig:mask_random_Uncertainty_correlation_maps}
\end{figure}

Following Subsection~\ref{subsec:Covariance_estimation}, we evaluate the learned posterior covariance operator by computing covariance maps $c_i=De_i$ and normalising them to obtain pixel-wise correlation coefficients.

\Cref{fig:mask_random_Uncertainty_correlation_maps} compares posterior correlation maps obtained from nine spatially distributed reference pixels and an additional randomly selected reference pixel located inside a masked region.
The model closely reproduces the posterior correlation patterns obtained with NIFTy, with small deviations primarily near masked regions.
The metrics in \Cref{tab:mask_random_Uncertainty_evaluation_metrics} are averaged over all 100 test samples with independently sampled masks.
For the nine distributed reference pixels, the model achieves a model-to-NIFTy PSNR of $(71.2\pm0.2)$ dB, compared with $(64.3\pm0.3)$ dB for the reference pixel inside a masked region.
This indicates reduced approximation accuracy for the masked reference pixel, although agreement with NIFTy remains high.

\begin{figure}[t]
	\centering
	\begin{subfigure}{0.49\linewidth}
		\makebox[\linewidth][l]{%
			\hspace*{0.45\linewidth}%
			\makebox[0pt][c]{\footnotesize Model}%
		}
		\includegraphics[width=\linewidth]{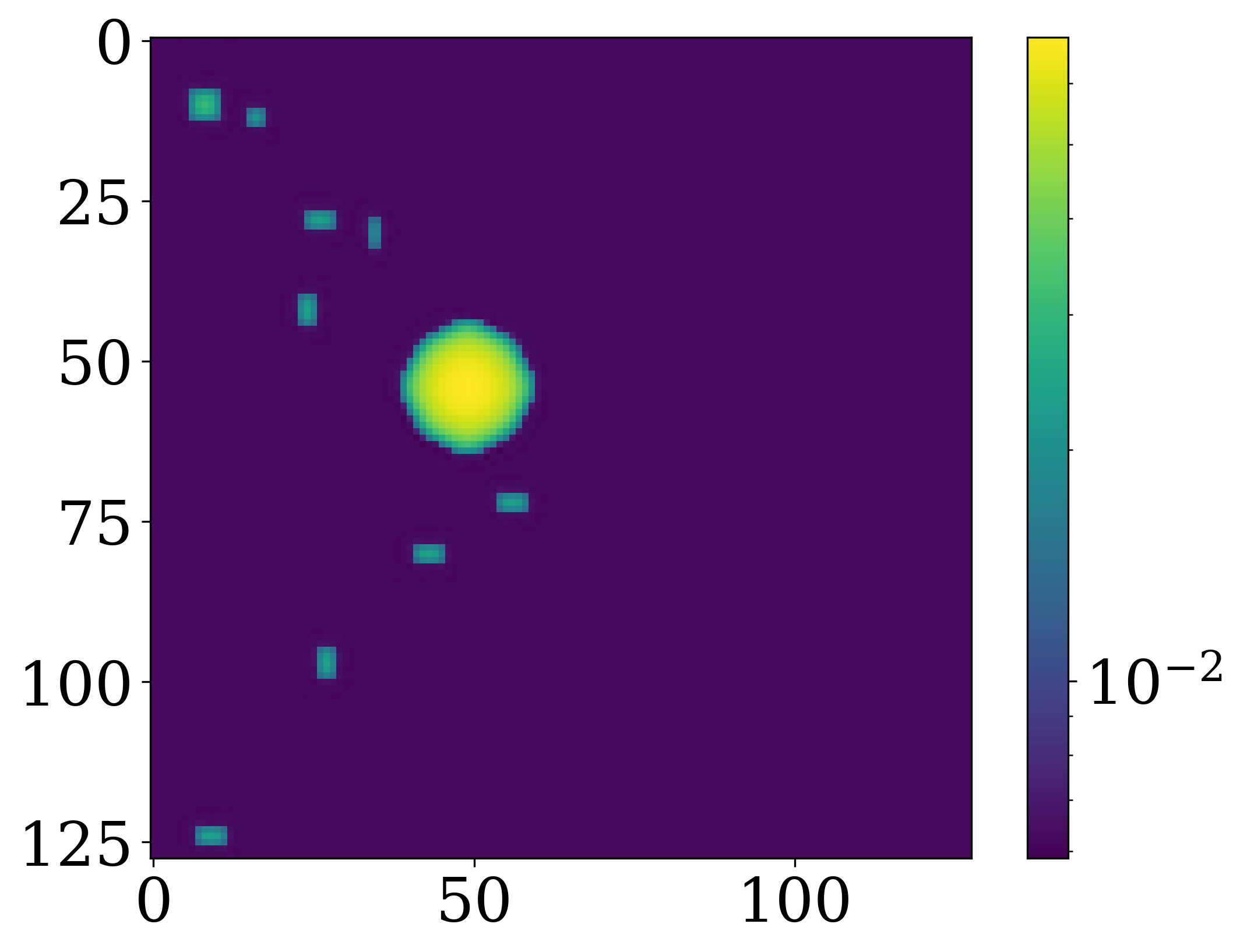}
		\label{subfig:mask_random_std_model}
	\end{subfigure}
	\hfill
	\begin{subfigure}{0.49\linewidth}
		\makebox[\linewidth][l]{%
			\hspace*{0.45\linewidth}%
			\makebox[0pt][c]{\footnotesize NIFTy}%
		}
		\includegraphics[width=\linewidth]{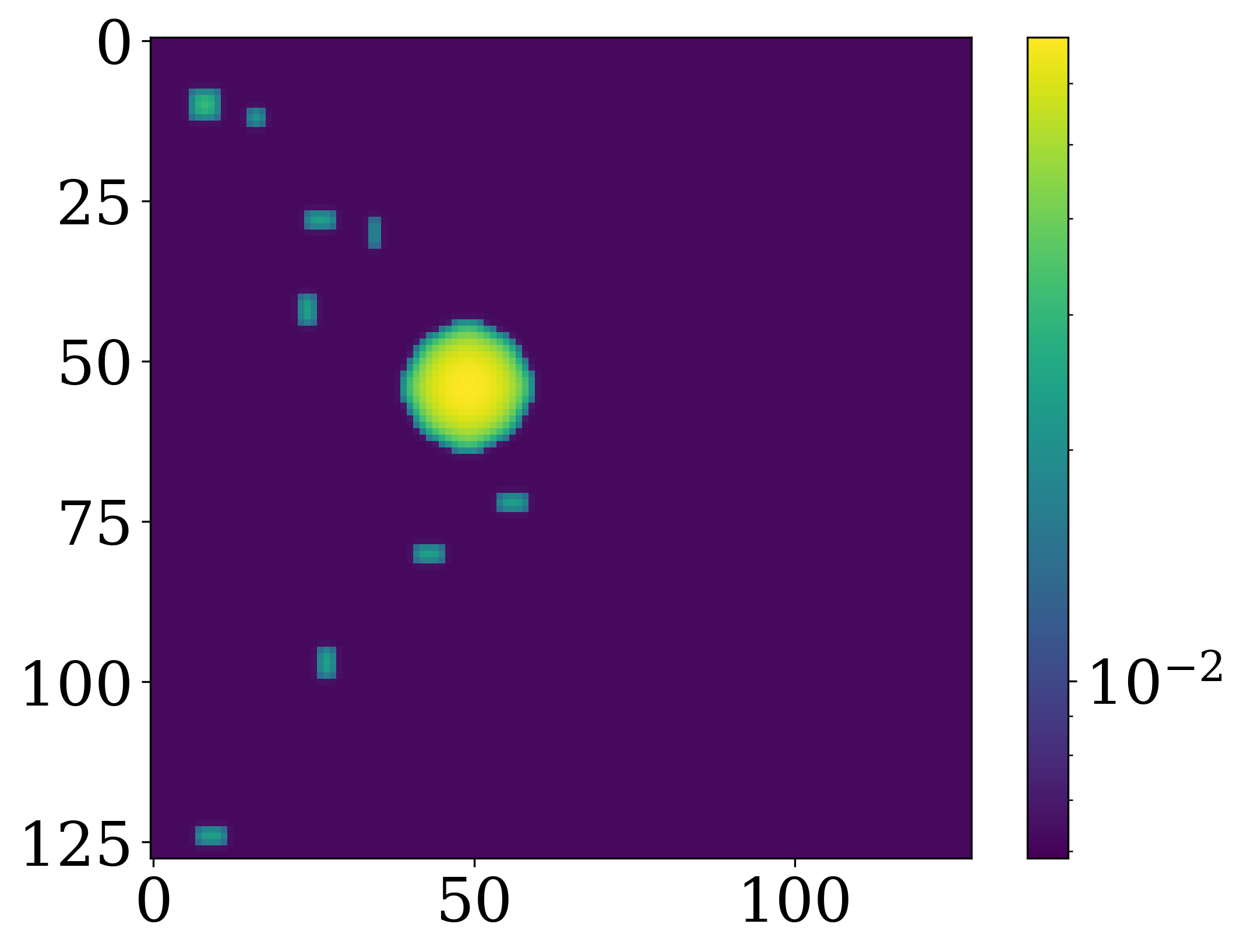}
		\label{subfig:mask_random_std_NIFTy}
	\end{subfigure}
	
	\par
	\vspace{-8pt}
	
	\begin{subfigure}{0.49\linewidth}
		\makebox[\linewidth][l]{%
			\hspace*{0.45\linewidth}%
			\makebox[0pt][c]{\footnotesize Model-to-NIFTy Residual}%
		}
		\includegraphics[width=\linewidth]{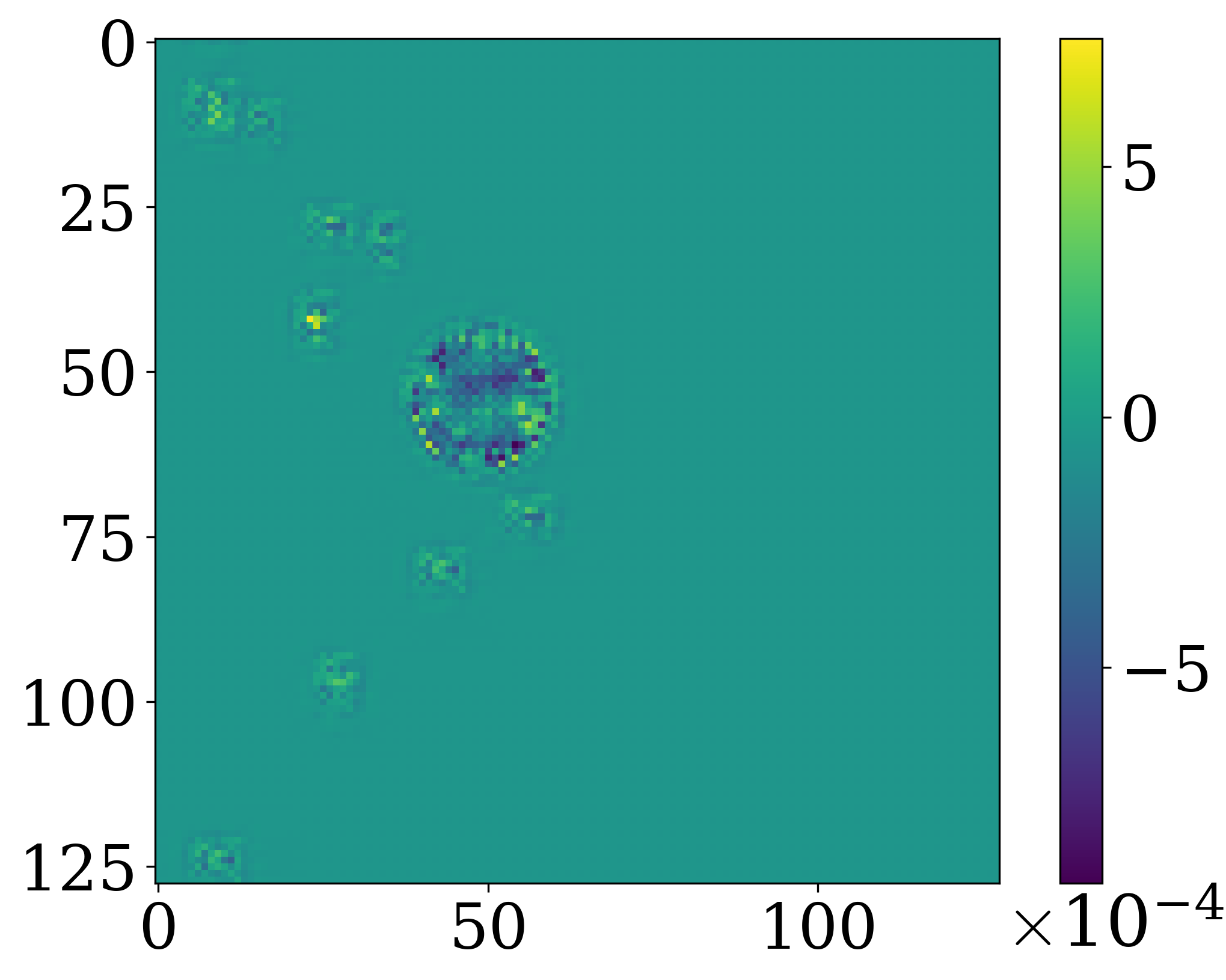}
		\label{subfig:mask_random_std_residual}
	\end{subfigure}
	\caption{Comparison of posterior pixel-wise standard deviation estimates from the model and NIFTy, including their residual, for the test sample shown in \Cref{fig:mask_random_WF_reconstruction_example}.
	}
	\label{fig:mask_random_Uncertainty_std}
\end{figure}

In contrast to the fixed convolutional response considered in \Cref{subsec:Covariance_estimation}, the pixel-wise posterior standard deviation $\sigma_i=\sqrt{D_{ii}}$ varies spatially with the mask configuration.
\Cref{fig:mask_random_Uncertainty_std} shows the estimates for the same test sample used in the Wiener filtering experiment. 
The posterior standard deviation increases in masked regions (where direct observations are unavailable), particularly in the central region, as highlighted by the logarithmic scale.
The model closely matches NIFTy, with small residual artefacts near mask boundaries and within masked regions.
Across the full test set, the standard deviation maps achieve a model-to-NIFTy PSNR of $(49.1\pm0.9)$ dB and SSIM of $0.99972\pm0.00004$.
We additionally evaluate covariance-vector products using Gaussian random vectors, following \Cref{subsec:Covariance_estimation}.
The model achieves a mean relative error of $(4.7\pm0.4)\%$ for covariance-vector products compared with NIFTy, using the metric defined in \eqref{eq:mean_relative_error_formula}.

For the same test sample as before, single-vector inference achieves speed-ups of $(228\pm3)$ with both methods running on GPU and $(116.2\pm0.7)$ with NIFTy running on CPU and the model on GPU. 
Batched evaluation over the full test set further increases the throughput speed-up to $(550\pm30)$. Again, these measurements exclude the per-mask setup time for NIFTy.

\paragraph{Additional Experiments}
Preliminary experiments suggest that the model generalises to previously unseen mask configurations covering up to $50\%$ of the image, maintaining PSNR values above $30$ dB compared to NIFTy's reconstruction.
Further experiments are needed to determine whether including more aggressive masking configurations during training improves generalisation.
In an additional fixed-mask experiment, the two-pathed architecture outperformed a simpler linear U-Net baseline, although the latter still achieved adequate results.

%% file: sec/supplementary_C.tex

\section{Optimality of the Bayesian Posterior Losses}
\label{sec:app_viable_losses}

We show that, in the linear-Gaussian setting, the expectation of the log-posterior \eqref{eq:loss_posterior} and covariance loss \eqref{eq:loss_covariance} are uniquely minimised by the Wiener filter reconstruction and the posterior covariance–vector action, respectively, without requiring precomputed training targets. We first consider fixed response operators and then extend the results to amortised inference with varying responses. 
\paragraph{Fixed response operator.}
We consider the linear Gaussian measurement model $d=Rs+n$, where $s\in\mathbb{R}^n$ denotes the signal, $d,n\in\mathbb{R}^m$ observations and additive Gaussian noise, respectively, and $R\in\mathbb{R}^{m\times n}$ the response operator, as introduced in \Cref{sec:theory}.
The covariance matrices of the signal and noise $ S, N$ are assumed to be positive-definite and symmetric.
Let $f_\theta \colon \mathbb{R}^m\rightarrow \mathbb{R}^n$ denote a neural network with parameters $\theta$, producing the reconstruction $y=f_\theta(d)$.
For a fixed response $R$, we define the expectation of the posterior loss over the data distribution  as
\begin{equation}
	\mathcal{J}_R(f_\theta)
	=
	\mathbb{E}_{d}
	\left[
	\mathcal{L}_R(f_\theta(d),d)
	\right],
\end{equation}
where the sample-wise posterior loss is
\begin{align}\label{eq:posterior_loss_linear}
	\mathcal{L}_R(y,d)
	=
	\frac12(Ry-d)^\top N^{-1}(Ry-d)
	+\frac12 y^\top S^{-1}y.
\end{align}
We show that the expected posterior loss $\mathcal{J}_R$ is uniquely minimised by
\begin{equation}\label{eq:WF_proof_result}
	f_\theta(d)= F_Wd
	\quad\text{almost surely},
\end{equation}
where $F_W$ denotes the Wiener-filter operator \eqref{eq:Wiener_Filter}.
A simplified version of this result was previously obtained in~\cite{Munchmeyer_2019} for the identity response operator $R = \mathbbm{1}$.

\begin{proof}
	Expanding the posterior loss \eqref{eq:posterior_loss_linear} yields
	\begin{align}
		\mathcal{L}_R(y,d)
		&= \frac12 y^\top A y
		-y^\top R^\top N^{-1}d
		+\frac12 d^\top N^{-1}d, 
	\end{align}
	with the symmetric precision of the posterior covariance $A$ defined by
	\begin{equation}\label{eq:proof_intermediate_A}
		A=R^\top N^{-1}R+S^{-1}.
	\end{equation}
	Completing the square gives
	\begin{align}\label{eq:posterior_loss_completed_square}
		\mathcal{L}_R(y,d)
		&=
		\frac12(y-F_Wd)^\top A(y-F_Wd)
		+c(d),
	\end{align}
	with a remainder term $c(d)$ independent of $y$.
	Noting that $A$ is positive-definite since $S$ and $N$ are so, the quadratic term is non-negative and vanishes if and only if	$y=F_Wd$. Hence, for every fixed $d$,
	the posterior loss is uniquely minimised by the Wiener filter reconstruction.	
	
	Substituting $y=f_\theta(d)$ or $y = f_W(d) = F_Wd$ into \eqref{eq:posterior_loss_completed_square}, defining the reconstruction error $\Delta_\theta(d) = f_\theta(d)-F_Wd$, and taking the expectation over the data distribution yields
	\begin{align}
		\mathcal{J}_R(f_\theta)
		-\mathcal{J}_R(f_W)
		=
		\frac12\mathbb{E}_{d}
		\left[
		\Delta^\top_\theta(d)
		A\Delta_\theta(d)
		\right]
		\geq0.
	\end{align}
	As $\Delta^\top_\theta(d) A\Delta_\theta(d)$ is non-negative, its expectation vanishes if and only if $\Delta^\top_\theta(d) A\Delta_\theta(d) = 0$ almost surely. By the positive-definiteness of $A$, this is equivalent to \eqref{eq:WF_proof_result}.
\end{proof}

\paragraph{Extension to amortised inference.}

The preceding result assumes a fixed response operator. In amortised inference, the response varies between samples, such as for different spatial masks or convolution kernels. Rather than training separate networks for individual responses, a single network learns a reconstruction mapping conditioned on the respective response operator, with shared parameters across all samples.

To formalise this setting, let $R\sim p_R$
denote a random linear response operator, sampled independently of the signal and noise. Each sample is generated according to $d=Rs+n$ with $R$ remaining fixed within that sample. 
The network is conditioned on both the observation and the response, $y=f_\theta(d,R)$.
Similarly as above, we define the expectation of the posterior loss over the joint distribution of responses and observations as
\begin{align}\label{eq:amortised_objective}
	\mathcal{J}_{\mathrm{am}}(f_\theta)
	&=
	\mathbb{E}_{d,R}
	\left[
	\mathcal{L}_R(f_\theta(d,R),d)
	\right].
\end{align}
We prove that the unique minimiser of $\mathcal{J}_\mathrm{am}$ is
\begin{align}
	f_\theta(d,R)=F_W(R)d \quad \text{almost surely}
\end{align}
under the joint distribution of $(R,d)$.

\begin{proof}
	Using \eqref{eq:posterior_loss_completed_square} with $F_W$ replaced by $F_W(R)$ as in \eqref{eq:Wiener_Filter} and $A(R)$ from \eqref{eq:proof_intermediate_A} we arrive at
	\begin{align}
		&\mathcal{J}_{\mathrm{am}}(f_\theta)
		-\mathcal{J}_{\mathrm{am}}(f_W) \nonumber \\
		&=
		\frac12\mathbb{E}_{R,d}
		\left[
		\Delta_\theta(d,R)^\top
		A(R)\Delta_\theta(d,R)
		\right]
		\geq0
	\end{align}
	with reconstruction error $\Delta_\theta(d,R) = f_\theta(d,R)-F_W(R)d$.
	By an analogous argument, as before, the integrand vanishes if and only if $\Delta_\theta(d,R)=0$.
\end{proof}

\paragraph{Posterior covariance-vector action.}

We derive a similar result for the posterior covariance loss $\mathcal{L}_{\mathrm{Cov},R}$ \eqref{eq:loss_covariance}, where the network $f^\mathrm{Cov}_\theta$ approximates the covariance–vector action $D(R)v$, with $D(R)=A^{-1}(R)$.
We directly consider amortised inference with $R\sim p_R$ and independent input vectors $v\sim p_v$, further defined in \Cref{sec:data}.
Similarly as for the log-posterior loss, the expectation of the covariance loss over the joint distribution of responses and observations is defined as
\begin{equation}
	\mathcal{J}_{\mathrm{Cov}}(f_\theta)
	=
	\mathbb{E}_{R,v}
	\left[
	\mathcal{L}_{\mathrm{Cov},R}
	(v,f^\mathrm{Cov}_\theta(v,R))
	\right].
\end{equation}
We then have that the expected posterior loss $\mathcal{J}_\mathrm{Cov}$ is uniquely minimised by
\begin{equation}
	f^\mathrm{Cov}_\theta(v,R)= D(R)v
	\quad\text{almost surely}.
\end{equation}

\begin{figure}[b]
	\centering
	\begin{subfigure}{\linewidth}
		\includegraphics[width=\linewidth]{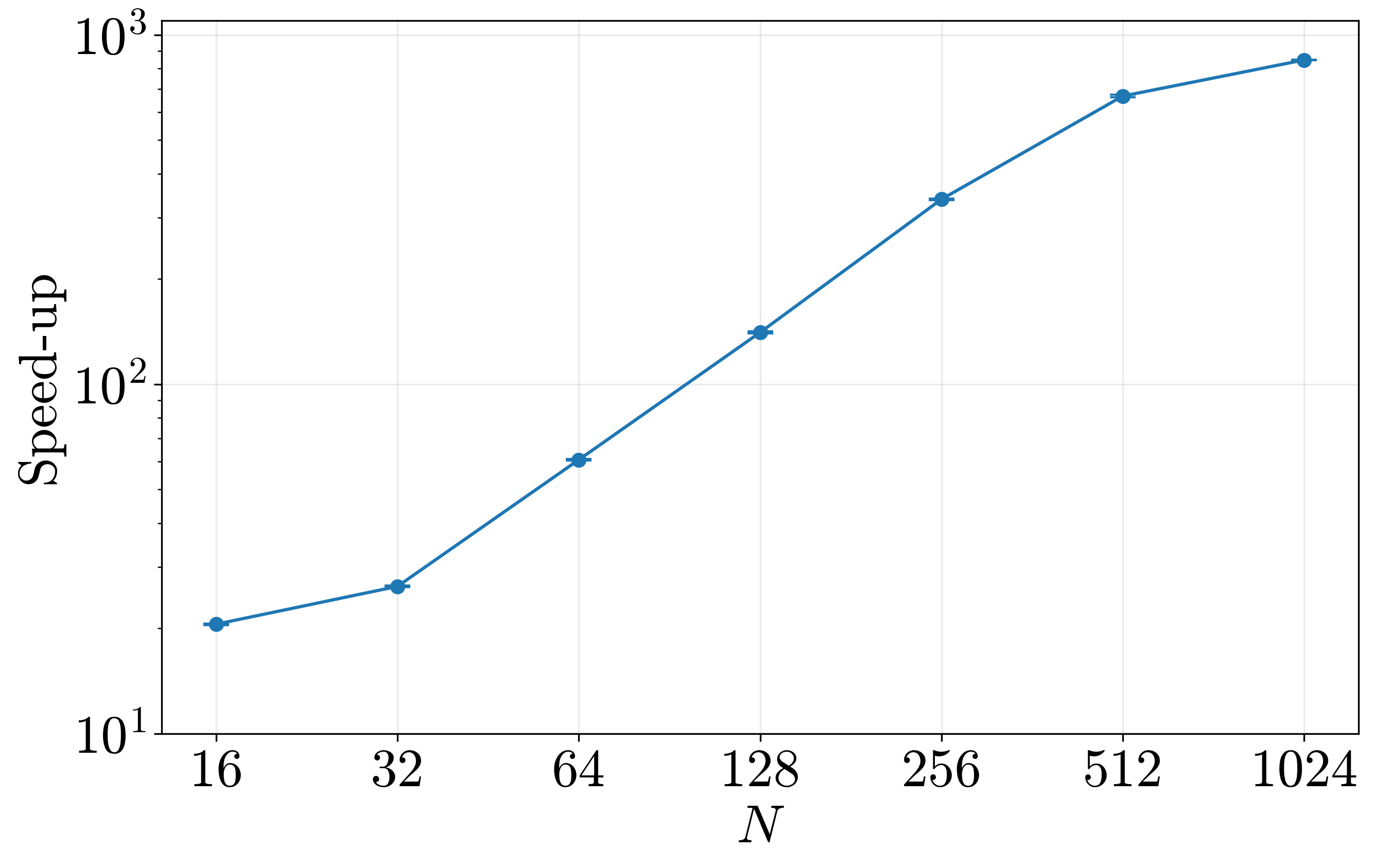}
		\caption{Wiener filtering speed-up.}
		\label{subfig:convolution_WF_speed_up}
	\end{subfigure}
	
	\par
	\smallskip
	
	\begin{subfigure}{\linewidth}
		\includegraphics[width=\linewidth]{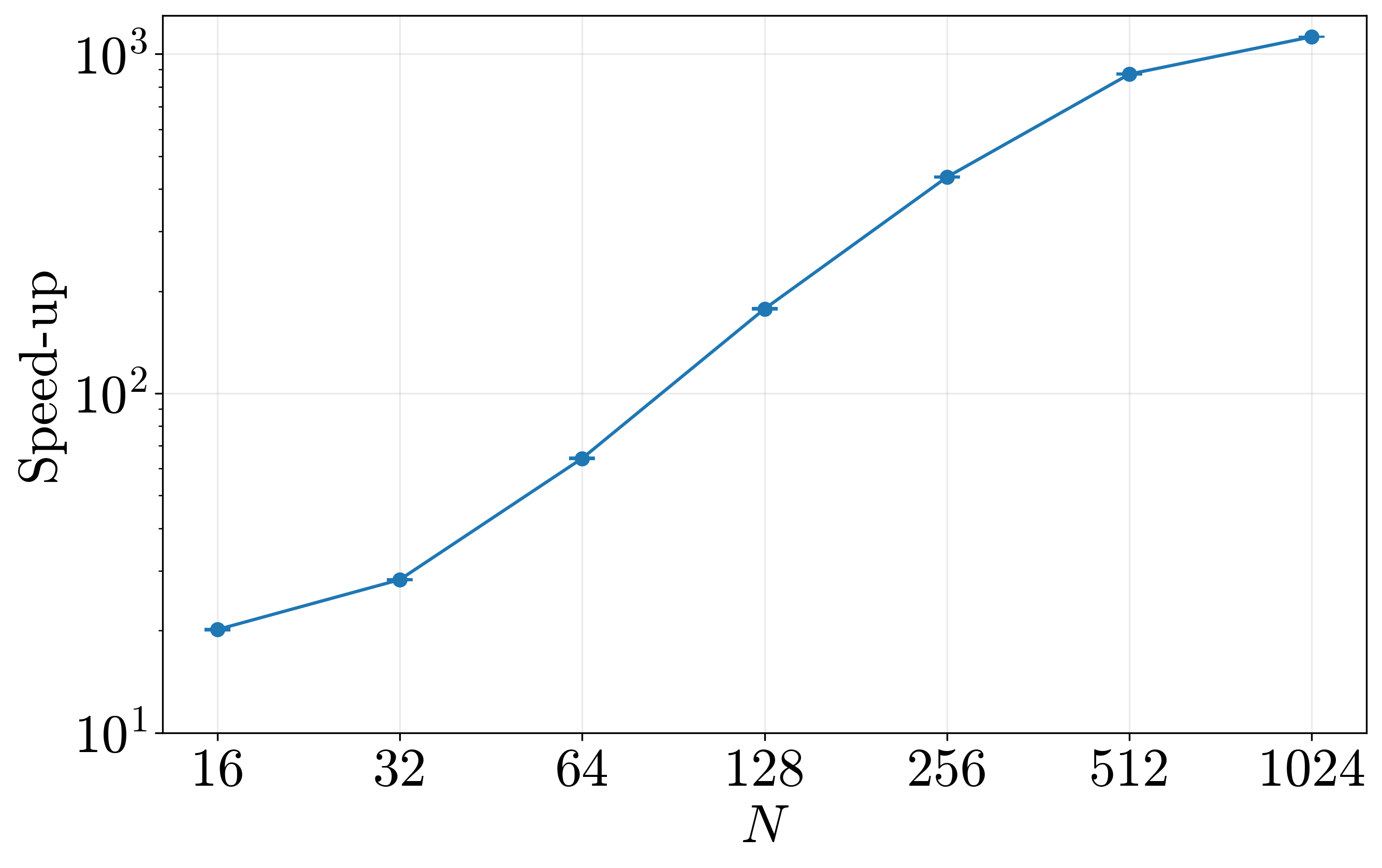}
		\caption{Posterior covariance-vector product speed-up.}
		\label{subfig:convolution_Uncertainty_speed_up}
	\end{subfigure}
	\caption{GPU inference speed-up relative to NIFTy CG across image resolutions for the convolutional response experiment: (a) Wiener filtering (\Cref{subsec:experiment_WF}) and (b) posterior covariance-vector products (\Cref{subsec:Covariance_estimation}). Timing statistics are based on 100 repeated evaluations of a randomly selected test sample.}
	\label{fig:speed_up_results}
\end{figure}

\begin{proof}
	In the same manner as before, completing the square yields
	\begin{align}\label{eq:covariance_loss_completed_square}
		\mathcal{L}_{\mathrm{Cov},R}(v,y)
		&=
		\frac12
		(y-D(R)v)^\top D^{-1}(R)
		(y-D(R)v)
		\nonumber\\
		&\quad
		-\frac12 v^\top D(R)v,
	\end{align}
	where the quadratic term is non-negative due to the postive definiteness of $D^{-1}$ and vanishes if and only if $y=D(R)v$.
	Hence, for every fixed pair $(v,R)$, the covariance loss is uniquely minimised by the corresponding covariance-vector action.
	
	Substituting $y=f^\mathrm{Cov}_\theta(v,R)$ or $y = f_D(v,R) = D(R)v$ into \eqref{eq:covariance_loss_completed_square}, defining the approximation error $	\Delta_\theta(v,R)
	= f^\mathrm{Cov}_\theta(v,R)-D(R)v$, and taking the expectation over the joint distribution of $(R,v)$ yields
	\begin{align}
		&\mathcal{J}_{\mathrm{Cov}}(f^\mathrm{Cov}_\theta)
		-\mathcal{J}_{\mathrm{Cov}}(f_D)
		\nonumber\\
		&=
		\frac12\mathbb{E}_{R,v}
		\left[
		\Delta_\theta(v,R)^\top
		D^{-1}(R)\Delta_\theta(v,R)
		\right]
		\geq 0.
	\end{align}
	Arguing as above, this concludes the proof.
\end{proof}
The fixed-response case follows directly by taking $p_R=\delta_{R_0}$, yielding the unique minimiser $f^\mathrm{Cov}_\theta(v)=D(R_0)v$ almost surely.

These results assume finite expectation values of the respective losses and establish uniqueness in function space, without guaranteeing exact representability by a finite network or convergence during training.

%% file: sec/supplementary_D.tex
\section{Additional Computational Performance Results}
\label{sec:speed_up_analysis}

To complement the absolute GPU runtime comparisons in \Cref{subsec:experiment_WF,subsec:Covariance_estimation}, \Cref{fig:speed_up_results} presents the corresponding speed-up factors across image resolutions for Wiener filtering and posterior covariance-vector products. Speed-up is defined as the ratio of the NIFTy CG runtime to the model inference time.

These results provide a complementary view of the relative computational efficiency of the proposed approach across resolutions and inference tasks.